\pdfoutput=1
\documentclass[12pt,letterpaper]{article}
\usepackage[T1]{fontenc}
\usepackage[utf8]{inputenc}

\usepackage[height=8.85in,width=6.45in]{geometry}
\usepackage{etoolbox,tocloft}
\usepackage[skip=1em plus 0.2em minus 0.1em]{parskip}
\normalsize
\BeforeBeginEnvironment{proof}{\par\vspace{-1\baselineskip}}
\AfterEndEnvironment  {proof}{\par\vspace{-1.5\baselineskip}}

\usepackage{times}

\usepackage{amsmath,amssymb,mathtools,amsthm}
\allowdisplaybreaks

\usepackage[svgnames]{xcolor}
\usepackage{graphicx,tikz,wrapfig,needspace}
\usepackage{array,booktabs}
\usepackage[font=small]{caption}
\usepackage{enumitem}
\usepackage[many]{tcolorbox}

\usepackage{titlesec,titletoc,setspace,footmisc}
\usepackage{natbib}
\usepackage[
  colorlinks,
  citecolor=DarkGreen,
  linkcolor=FireBrick,
  urlcolor=FireBrick,
  linktocpage,
  unicode
]{hyperref}
\usepackage[nameinlink,capitalize,noabbrev]{cleveref}
\crefformat{equation}{(#2#1#3)}

\usepackage{microtype}

\setlist[itemize,enumerate]{
  parsep=\parskip,
  itemsep=\dimexpr .3em - \parskip\relax plus 2pt,
  topsep=\dimexpr 6pt - \parskip\relax plus 1pt minus 1pt,
  partopsep=0pt,
  listparindent=\parindent
}

\usepackage{pgfplots,subcaption}
\usetikzlibrary{arrows.meta,calc}

\def\half{{\frac{1}{2}}}

\let\hat\widehat

\numberwithin{equation}{section}

\newlength{\legacytheoremtopsep}
\newcommand{\localtheoremlistskips}{%
  \setlength{\topsep}{\legacytheoremtopsep}%
  \setlength{\partopsep}{\topsep}%
}
\makeatletter
\newcommand{\template@registermathspacing}[1]{%
  \AddToHook{env/#1/before}[template-local-spacing]{%
    \edef\template@outerlistdepth{\number\@listdepth}%
  }%
  \DeclareHookRule{env/#1/before}{template-local-spacing}{before}{tcolorbox}%
  \AtBeginEnvironment{#1}{%
    \ifnum\template@outerlistdepth=0\relax
      \localtheoremlistskips
    \fi
  }%
}
\forcsvlist{\template@registermathspacing}{theorem,lemma,corollary,proposition,definition,assumption,remark,problem,property,hypothesis,fact,example,question,proof}
\makeatother
\makeatletter
\newcommand{\template@titlelistskips}{%
  \ifdefstring{\template@parentenv}{titlepage}{\localtheoremlistskips}{}%
}
\BeforeBeginEnvironment{center}{\let\template@parentenv\@currenvir}
\AtBeginEnvironment{center}{\template@titlelistskips}
\BeforeBeginEnvironment{flushright}{\let\template@parentenv\@currenvir}
\AtBeginEnvironment{flushright}{\template@titlelistskips}
\makeatother

\newtheoremstyle{theoremstyle}
  {.5\baselineskip}
  {.5\baselineskip}
  {}
  {}
  {\bfseries}
  {.}
  {1em}
  {}
\theoremstyle{theoremstyle}
\newtheorem{theorem}{Theorem}[section]
\newtheorem{lemma}{Lemma}[section]
\newtheorem{proposition}[theorem]{Proposition}
\newtheorem{corollary}{Corollary}[theorem]
\newtheorem{definition}{Definition}[section]

\newtheorem{remark}{Remark}[section]

\newtheorem{example}{Example}

\tcbset{theorembox/.style={
  breakable,
  colback=black!10,
  colframe=white,
  width=\dimexpr\linewidth+10pt\relax,
  enlarge left by=-5pt,
  enlarge right by=-5pt,
  boxsep=5pt,
  boxrule=0pt,
  left=0pt,right=0pt,top=0pt,bottom=0pt,
  sharp corners,
  before skip=0.5\baselineskip,
  after skip=0.5\baselineskip,
  fonttitle=\bfseries,
  coltitle=black
}}
\tcolorboxenvironment{theorem}{theorembox}
\tcolorboxenvironment{proposition}{theorembox}
\tcolorboxenvironment{lemma}{theorembox}
\tcolorboxenvironment{corollary}{theorembox}
\tcolorboxenvironment{definition}{theorembox}
\tcolorboxenvironment{assumption}{theorembox}
\tcolorboxenvironment{hypothesis}{theorembox}
\tcolorboxenvironment{fact}{theorembox}
\tcolorboxenvironment{example}{theorembox}
\tcolorboxenvironment{question}{theorembox}
\tcolorboxenvironment{remark}{
  blanker,
  breakable,
  before skip=.8\baselineskip,
  after skip=.8\baselineskip
}

\crefname{theorem}{Theorem}{Theorems}
\crefname{proposition}{Proposition}{Propositions}
\crefname{lemma}{Lemma}{Lemmas}
\crefname{corollary}{Corollary}{Corollaries}
\crefname{definition}{Definition}{Definitions}
\crefname{assumption}{Assumption}{Assumptions}
\crefname{remark}{Remark}{Remarks}
\crefname{problem}{Problem}{Problems}
\crefname{property}{Property}{Properties}
\crefname{hypothesis}{Hypothesis}{Hypotheses}
\crefname{fact}{Fact}{Facts}
\crefname{example}{Example}{Examples}
\crefname{question}{Question}{Questions}

\newcommand*{\annot}[1]{\tag*{\footnotesize{\textcolor{black!50}{\big(#1\big)}}}}

\makeatletter
\let\save@mathaccent\mathaccent
\newcommand*\if@single[3]{%
    \setbox0\hbox{${\mathaccent"0362{#1}}^H$}%
    \setbox2\hbox{${\mathaccent"0362{\kern0pt#1}}^H$}%
    \ifdim\ht0=\ht2 #3\else #2\fi
}
\newcommand*\rel@kern[1]{\kern#1\dimexpr\macc@kerna}
\newcommand*\widebar[1]{\@ifnextchar^{{\wide@bar{#1}{0}}}{\wide@bar{#1}{1}}}
\newcommand*\wide@bar[2]{\if@single{#1}{\wide@bar@{#1}{#2}{1}}{\wide@bar@{#1}{#2}{2}}}
\newcommand*\wide@bar@[3]{%
    \begingroup
    \def\mathaccent##1##2{%
        \let\mathaccent\save@mathaccent
        \if#32 \let\macc@nucleus\first@char \fi
        \setbox\z@\hbox{$\macc@style{\macc@nucleus}_{}$}%
        \setbox\tw@\hbox{$\macc@style{\macc@nucleus}{}_{}$}%
        \dimen@\wd\tw@
        \advance\dimen@-\wd\z@
        \divide\dimen@ 3
        \@tempdima\wd\tw@
        \advance\@tempdima-\scriptspace
        \divide\@tempdima 10
        \advance\dimen@-\@tempdima
        \ifdim\dimen@>\z@ \dimen@0pt\fi
        \rel@kern{0.6}\kern-\dimen@
        \if#31
        \overline{\rel@kern{-0.6}\kern\dimen@\macc@nucleus\rel@kern{0.4}\kern\dimen@}%
        \advance\dimen@0.4\dimexpr\macc@kerna
        \let\final@kern#2%
        \ifdim\dimen@<\z@ \let\final@kern1\fi
        \if\final@kern1 \kern-\dimen@\fi
        \else
        \overline{\rel@kern{-0.6}\kern\dimen@#1}%
        \fi
    }%
    \macc@depth\@ne
    \let\math@bgroup\@empty \let\math@egroup\macc@set@skewchar
    \mathsurround\z@ \frozen@everymath{\mathgroup\macc@group\relax}%
    \macc@set@skewchar\relax
    \let\mathaccentV\macc@nested@a
    \if#31
    \macc@nested@a\relax111{#1}%
    \else
    \def\gobble@till@marker##1\endmarker{}%
    \futurelet\first@char\gobble@till@marker#1\endmarker
    \ifcat\noexpand\first@char A\else
    \def\first@char{}%
    \fi
    \macc@nested@a\relax111{\first@char}%
    \fi
    \endgroup
    }
\makeatother
\let\bar\widebar

\usepackage{paper_metadata}
\newcommand{\SuperscalingPaperTitle}{When Does Data Mixing Superscale?}
\PaperTitle{\SuperscalingPaperTitle}

\PaperAffiliation{northwestern_cs}{%
  Center for Foundation Models and Generative AI, Northwestern University\\
  Department of Computer Science, Northwestern University}
\PaperAffiliation{vanderbilt}{%
  Department of Computer Science, College of Connected Computing, Vanderbilt University}
\PaperAffiliation{ntu_physics}{Department of Physics, National Taiwan University}
\PaperAffiliation{nyu}{Courant Institute School of Mathematics, Computing, and Data Science, New York University}
\PaperAffiliation{northwestern_statistics}{Department of Statistics and Data Science, Northwestern University}

\PaperAuthor[affiliations={ntu_physics},
  email={ivanchen931023@gmail.com}]{Tzu-Bin Chen}
\PaperAuthor[affiliations={nyu},email={jag9997@nyu.edu}]{Judah Goldfeder}
\PaperAuthor[affiliations={northwestern_cs},email={smj@u.northwestern.edu}]{Maojiang Su}
\PaperAuthor[affiliations={northwestern_cs,northwestern_statistics},
  email={hanliu@northwestern.edu}]{Han Liu}
\PaperAuthor[affiliations={northwestern_cs,vanderbilt},
  email={jhu@u.northwestern.edu}]{Jerry Yao-Chieh Hu}
\PaperTitleNote{Code is available at https://github.com/ivansatz/superscaling}

\hypersetup{
  pdftitle={\SuperscalingPaperTitle},
  pdfauthor={Tzu-Bin Chen, Judah Goldfeder, Maojiang Su, Han Liu, Jerry Yao-Chieh Hu},
  pdfsubject={Superscaling}
}

\pgfplotsset{compat=1.18}

\begin{document}
\pagenumbering{roman}
\begin{titlepage}

\begin{flushright}
Last Update: December 13, 2026
\end{flushright}

\vskip 2.5em
\begin{center}

{
\LARGE \bfseries
\begin{spacing}{1.15}
\PrintPaperTitle
\end{spacing}
}

\vskip 1em
\PrintPaperAuthors

\vskip 1em
\PrintPaperAffiliations
\PrintPaperNotes

\end{center}

\noindent
We study when and how data mixing saves data budget, i.e., \textit{superscaling} - less mixed data gives a better learning limit than single-source data.
We characterize the gains and limits of superscaling through Gaussian linear regression.
(i) We show sources with identical standalone learning curves give different mixing gains when their task-relevant information overlaps differently.
(ii) We show poor source combinations slow averaged learning under random acquisition, despite faster learning for almost every fixed set. Adding independent sources removes this slowdown, while even optimal reallocation of existing sources does not.
(iii) We show even zero-density gaps in complementarity prevent the optimal mixed minimax scaling, and establish sharp conditions for attaining it.
We extend all these results to self-supervised learning.
Numerical experiments corroborate our theory.

\vfill

\end{titlepage}
\pagenumbering{arabic}

{
\setlength{\parskip}{0pt}
\setcounter{tocdepth}{2}
\tableofcontents
}
\setcounter{footnote}{0}

\section{Introduction}
\label{sec:intro}
We study when combining datasets saves the sample budget for learning and characterize how complementarity improves the fundamental limits of learning.
We call this \emph{superscaling}: less mixed-source data gives a better learning limit than single-source data.
We consider mixing data sources with identical standalone learning curves but distinct task-relevant information.
We thus isolate mixing gains from standalone learning rates by leveraging complementarity across sources.

This stylized setting provides an analytic framework for studying fundamental questions about data mixing:
What determines a source's utility beyond its standalone learning limit?
When does acquiring a new source improve learning beyond reallocating samples among existing sources?
When does source selection without task-relevant information provide enough complementarity to attain the optimal learning rate?
How do information gaps of mixed source limit learning rates?

As scientific foundation models draw on diverse experimental and computational datasets, these questions motivate the study of how source complementarity affects learning rates.
Current models learn from genomic and protein sequences \citep{dallatorre2025nucleotide,lin2023evolutionary}, single-cell measurements \citep{theodoris2023transfer,cui2024scgpt,hao2024large}, atomistic calculations \citep{batatia2025foundation}, and fluid-dynamics and Earth-system datasets \citep{herde2024poseidon,bodnar2025foundation}.
Individual datasets offer limited coverage of scientific conditions.
Broader coverage requires experimental or computational resources \citep{zou2026dataefficient,bodnar2025foundation}.
These constraints make source selection and mixing central to learning under a limited sample budget.

Existing theories characterize how sample allocation across sources affects learning rates \citep{hashimoto2021scaling,jain2024surrogate,medvedev2026shift}.
Bayes analyses relate learning curves to prior spectra and correlations across tasks \citep{sollich2002learning,chai2009generalization,ashton2012multitask}.
Minimax analyses establish mixing gains through source coverage, observation information, and relative sample growth \citep{pathak2022new,pathak2024noisy,zhou2025synergistic,xiang2026synergistic,wu2026mixtures}.
These results explain how learning curves depend on the task prior, sample allocation, mixing with known task-relevant information, and the relative growth of sample sizes.
Yet they leave open
(i) whether identical standalone learning curves imply identical mixing gains?
(ii) whether mixing yields gains beyond optimal reallocation?
(iii) when source acquisition without task-relevant information improves learning? and
(iv) how shared information gaps limit gains on the hardest task even under optimal learning and allocation?

To combat these, we characterize learning curves along the total sample budget $n$.
First, we study Bayes-optimal gains of mixing under a fixed task prior.
We establish the limits of optimal sample reallocation among existing sources.
We also characterize Bayes learning curves under source acquisition with and without task-relevant information.
Next, we study minimax gains of mixing for the hardest task.
We establish sharp conditions on sparsity and severity of shared information gaps for attaining the optimal mixed minimax scaling.
Finally, we extend our results to self-supervised learning and corroborate all results through numerical experiments.

\textbf{Contributions.}
Our main contributions are:
\begin{itemize}
\item \textbf{Complementarity Mixing beyond Identical Standalone Learning Limits.}
We show that mixing sources with identical standalone learning curves yields different superscaling gains regardless of sample allocation.
Specifically, mixing sources with aligned information retains the standalone scaling, while mixing a source pair with misaligned information attains the optimal scaling.
We thus identify complementarity, rather than reallocation, as the mechanism for attaining the optimal scaling.

\item \textbf{Additional Source Acquisition Improves Learning beyond Optimal Reallocation.}
Even though almost every fixed source pair attains the optimal scaling, we show that rare pairs with weak complementarity slow source-averaged learning under source selection without knowing task-relevant information.
We then show that adding independent sources removes this slowdown, while even optimal reallocation of existing sources does not.
We thus show that the probability of acquiring sources with poor complementarity determines the extent of superscaling, and identify two ways to attain the optimal scaling: selecting complementary sources or adding new independent sources.

\item \textbf{Sharp Limits on Worst-Task Learning from Sparse Information Gaps.}
We study whether misaligned pairs with shared information gaps retain optimal scaling.
We thus characterize minimax learning curves to establish superscaling guarantees for the hardest tasks.
We show that complete complementarity ensures superscaling and attains the optimal mixed minimax scaling.
We then establish sharp conditions on sparsity and severity of shared information gaps for attaining it.
We thus identify that even zero-density information gaps prevent the optimal mixed minimax scaling when the gaps are severe enough.

\item \textbf{Extension: Self-Supervised Learning (SSL).}
We also show all above results hold for self-supervised learning  (\cref{sec:selfsupervised}).
Importantly, the gains from source complementarity and the limitations from information gaps persist in SSL.

\end{itemize}

These results clarify when sample reallocation improves learning and when further gains require source acquisition.
They also show why broad data coverage does not guarantee fast learning on the hardest task.
For scientific foundation-model pretraining, we offer insights into selecting and mixing datasets to improve learning under limited sample budgets.

\textbf{Organization.}
\cref{sec:setting} introduces our settings and defines superscaling. \cref{sec:bayes} characterizes Bayes learning curves and the limits of source reallocation.
\cref{sec:minimax} characterizes worst-task learning under sparse information gaps.
\cref{sec:selfsupervised} extends our analysis to self-supervised binary next-symbol prediction.
\cref{sec:experiment} presents numerical validations.

\textbf{Notations.}
We write $\mathbb N=\{1,2,\ldots\}$.
We use $\langle\cdot,\cdot\rangle$ and $\|\cdot\|_2$ for the inner product and norm on Euclidean spaces and $\ell^2$.
For a positive semidefinite operator $Q$, we write $\|v\|_Q^2:=\langle v,Qv\rangle$.
We denote the $2\times2$ identity matrix by $I_2$ and rotation through angle $\phi$ by $R_\phi$.
We write $f\lesssim h$ if $f\le Ch$ for a constant $C>0$ independent of the sample budget $n$, and $f\asymp h$ if $f\lesssim h$ and $h\lesssim f$.
We omit subscripts indicating the dependence of scaling constants on $\lesssim$ and $\asymp$.
Unless we state otherwise, these scaling constants depend on the fixed problem parameters in the comparison.

\section{Related Work}
\label{sec:related_work}

\paragraph{Filling Information Gaps Beats Optimal Allocation.}
Prior work examines how sample allocation across sources shapes risk, but leaves open when a new source beats the optimal allocation at a fixed sample budget.
Reallocation leaves the scaling exponent unchanged when the task set or source coverage is fixed - affecting only the leading excess-risk constant for regular M-estimators \citep{hashimoto2021scaling} or the prefactor for finite power-law tasks \citep{medvedev2026shift}, or trading off bias and variance across real and surrogate data \citep{jain2024surrogate}.
By contrast, allocation yields exponent improvements in a memorization model with a growing task collection \citep{medvedev2026shift} and sample-complexity gains through adaptive sampling under a worst-performing domain \citep{haghtalab2022ondemand}.
Our theory gives a unified interpretation of both regimes: scaling exponents stay unchanged without new task-relevant information to fill information gaps, and improve when a new source supplies it.

\paragraph{Characterization of Source Complementarity with Identical Standalone Bayes Curves.}
Prior work links Bayes exponents to task prior spectra while leaving open how incomplete source information and mixing complementarity shape learning curves.
In Gaussian process settings, \citet{sollich2002learning} show that prior spectra govern asymptotic exponents rather than specifying the full finite-sample curve, \citet{chai2009generalization} find that auxiliary tasks account for only part of a target task, and \citet{ashton2012multitask} show that shared task structures shift constants rather than exponents.
In our setting, we fix standalone Bayes curves alongside the task prior and test distribution, showing how sample distributions and their complementarity compensate for the information gaps and shape mixed Bayes curves and exponents rather than prior spectra alone.
We further study random source acquisition without task-relevant information and characterize how probability of shared information gaps determines the source-averaged Bayes learning curve.

\paragraph{Sharp Characterization of Minimax Rates under Shared Information Gaps.}
Prior work characterizes how observation information and data mixing affect minimax rates, yet leaves open how the sparsity and severity of shared information gaps constrain optimal scaling at a fixed total budget.
For how available observations and weak directions constrain estimation, \citet{pathak2022new} link minimax rates to source coverage, \citet{hall2007nonparametric} show derivative observations reduce effective dimension, \citet{mourtada2022exact} tie prediction risk to small sample-covariance eigenvalues, and \citet{pathak2024noisy} derive sharp minimax bounds under ellipsoidal constraints.
For how source mixing yields gains, \citet{zhou2025synergistic,zamolodtchikov2026minimax} characterize improvements over single sources in nonparametric regression, \citet{xiang2026synergistic} study sources linked by a known operator, and \citet{wu2026mixtures}, closest to our setting, analyze general source covariances and derive scaling exponents for aligned power-law spectra in terms of their spectral decay rates and relative sample growth.
Instead of varying sample growth or assuming aligned spectra, we fix the total budget and characterize how gap sparsity and severity limit mixing gains even under optimal learning and allocation.

\section{A Linear Model with Identical Standalone Learning Curves}
\label{sec:setting}
In this section, we construct single-source learning curves in linear prediction to characterize superscaling.
Under a fixed task prior, we learn a task-specified linear function from samples with incomplete task-relevant information and obtain Bayes learning curves.
To isolate the effect of source complementarity, we establish identical standalone learning curves across sources.
We thus characterize superscaling by comparing single-source and mixed-source learning curves.

\subsection{Problem Setup}
\label{sec:predictor}
We construct our learning model by defining a linear target, a task and its prior, source distributions, and a learning procedure.
We begin with the linear target.

\textbf{Linear Target.}
Let $\mathcal H:=\ell^2(\mathbb N;\mathbb R^2)$ be a Hilbert space of square-summable sequences of two-dimensional blocks.
Let $\theta=(\theta_j)_{j\ge1}\in\mathcal H$ be the task and $x=(x_j)_{j\ge1}\in\mathcal H$ be the input.
We define our linear target as $f_\theta(x)$:
\begin{align}
f_\theta(x):=\langle\theta,x\rangle_{\mathcal H} =\sum_{j\ge1}\theta_j^\top x_j,
\quad \theta,x\in\mathcal H.
\label{eqn:linear_target}
\end{align}
$f_\theta(x)$ is the ground-truth function specified by a task $\theta$.
Our goal is to learn $f_\theta(x)$.

$\theta$ determines our prediction target.
So we next specify $\theta$ through its prior distribution $\Pi$.

\textbf{Task and Its Prior.}
To specify $\theta$ in \eqref{eqn:linear_target}, we define a task prior $\Pi$ with rotational symmetry within each block to exclude the effects of prior's asymmetry on learning curves.
Fix $s>1$ and $L>0$, and draw independent $u_j\in\mathbb R^2$ from density $p(u_j):=\frac{3}{\pi}(1-\|u_j\|^2)^2 \mathbf 1_{\{\|u_j\|\le1\}}$.
We define the task $\theta$ and its prior $\Pi$ by
\begin{align}
\theta\sim\Pi,
\quad \theta_j:=\tau_j u_j,
\quad \tau_j^2:=\frac{L^2j^{-s}}{\sum_{r\ge1}r^{-s}}.
\label{eqn:task_prior}
\end{align}
Here, drawing the $u_j$ i.i.d. from $p(u_j)$ implies the rotational symmetry of the task prior $\Pi$.
So $\Pi$ has full directional support within each block.
Since $\tau_j^2$ sets the scale of the prior covariance in block $j$, we call $\tau_j^2$ the task uncertainty in block $j$.
The bounds $\|\theta_j\|_2^2 \le \tau_j^2$ and $\sum_j \tau_j^2 \le L^2$ imply $\theta \in \mathcal{H}$.

To study source complementarity, we draw a task from a prior with full directional coverage within each block and use samples with incomplete task-relevant information to learn the corresponding linear target.
So we next specify the sample distribution of each source.

\textbf{Geometry of Source Distributions.}
In contrast to standard learning problems, we consider the estimation of a task under a prior with rotational symmetry through data sources with rotational asymmetry.
This provides a clean setting for understanding the data complementarity problem.

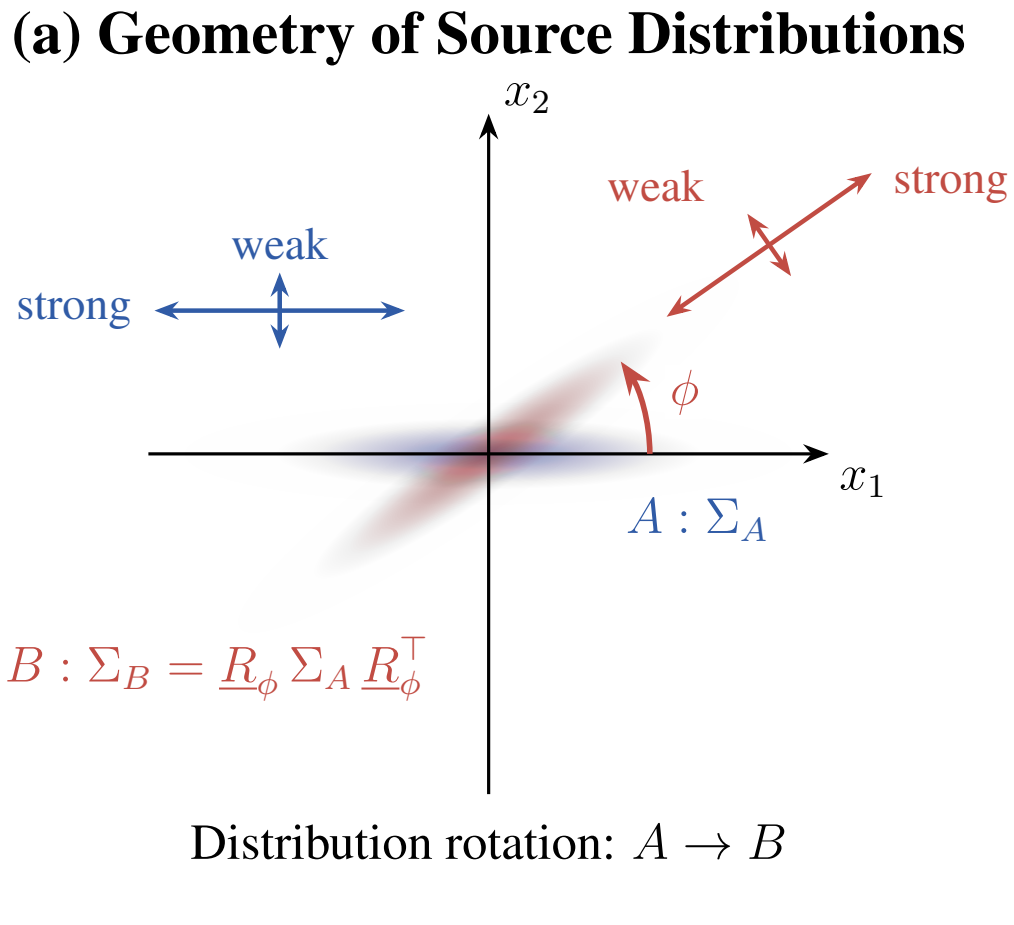
\begin{figure}[t]
\centering
\begingroup
\definecolor{mixblue}{RGB}{48,91,166}
\definecolor{mixred}{RGB}{193,76,67}
\pgfmathsetmacro{\figurescale}{0.67*\linewidth/(13.9cm)}
\pgfmathsetmacro{\figurehalfwidth}{6.95/0.67}
\noindent
\begin{tikzpicture}[
  scale=\figurescale,transform shape,
  font=\normalsize, >=Stealth,
  ax/.style={draw=black,line width=.6pt,
    -{Stealth[length=1.7mm]}},
  principal/.style={line width=.85pt,
    {Stealth[length=1.6mm]}-{Stealth[length=1.6mm]}},
  directionlabel/.style={font=\small,inner sep=1pt},
  title/.style={font=\bfseries\large,align=center},
  sub/.style={text=black,align=center}
]
\path[use as bounding box]
  ({4.2-\figurehalfwidth},-3.95)
  rectangle ({4.2+\figurehalfwidth},3.85);
\newcommand{\gaussiancloud}[5]{%
  \begin{scope}[rotate=#1]
    \foreach \layer in {96,95,...,1}{%
      \pgfmathsetmacro{\rr}{\layer/96}%
      \pgfmathsetmacro{\outerdensity}{ifthenelse(\layer==96,0,#5*exp(-4.5*((\layer+1)/96)^2))}%
      \pgfmathsetmacro{\density}{#5*exp(-4.5*\rr^2)}%
      \pgfmathsetmacro{\layeralpha}{(\density-\outerdensity)/(1-\outerdensity)}%
      \fill[#2,opacity=\layeralpha]
        (0,0) ellipse[x radius={#3*\rr},y radius={#4*\rr}];
    }%
  \end{scope}%
}
\newcommand{\gaussianaxes}{%
  \draw[ax] (-2.85,0)--(2.85,0);
  \draw[ax] (0,-2.85)--(0,2.85);
  \node[anchor=north west,inner sep=2pt] at (2.86,-.04) {$x_1$};
  \node[anchor=south west,inner sep=2pt] at (.05,2.78) {$x_2$};
}

\begin{scope}
  \node[title] at (0,3.48) {(a) Geometry of Source Distributions};
  \gaussiancloud{0}{mixblue}{2.55}{.43}{.546}
  \gaussiancloud{35}{mixred}{2.55}{.43}{.546}
  \gaussianaxes
  \node[text=mixblue] at (1.75,-.55) {$A:\Sigma_A$};
  \node[text=mixred,anchor=east] at (-.35,-1.80)
    {$B:\Sigma_B=\underline{R}_{\phi}\,\Sigma_A\,
      \underline{R}_{\phi}^{\top}$};
  \begin{scope}[shift={(-1.75,1.20)}]
    \draw[principal,mixblue] (-1.05,0)--(1.05,0);
    \draw[principal,mixblue] (0,-.32)--(0,.32);
  \end{scope}
  \node[directionlabel,text=mixblue,anchor=east] at (-2.95,1.20)
    {strong};
  \node[directionlabel,text=mixblue] at (-1.75,1.76)
    {weak};
  \begin{scope}[shift={(2.35,1.75)},rotate=35]
    \draw[principal,mixred] (-1.05,0)--(1.05,0);
    \draw[principal,mixred] (0,-.32)--(0,.32);
  \end{scope}
  \node[directionlabel,text=mixred,anchor=west] at (3.35,2.25)
    {strong};
  \node[directionlabel,text=mixred] at (1.40,2.25)
    {weak};
  \draw[mixred,line width=1.05pt,-{Stealth[length=2.2mm]}]
    (1.35,0) arc[start angle=0,end angle=35,radius=1.35];
  \node[text=mixred,fill=white,inner sep=1pt]
    at ({1.72*cos(17.5)},{1.72*sin(17.5)}) {$\phi$};
  \node[sub] at (0,-3.25) {Distribution rotation: $A\to B$};
\end{scope}

\begin{scope}[xshift=8.4cm]
  \node[title] at (0,3.48) {(b) Test and Source Distributions};
  \gaussiancloud{0}{mixred}{2.45}{2.45}{.32}
  \gaussiancloud{0}{mixblue}{2.15}{.43}{.58}
  \gaussianaxes
  \node[text=mixred,anchor=south west] at (1.05,1.35) {Test};
  \node[text=mixblue,anchor=south] at (-1.25,.49) {Source};
  \node[align=center] at (0,-3.25)
    {\textcolor{mixred}{Test}: strong in all directions};
  \node[align=center] at (0,-3.70)
    {\textcolor{mixblue}{Source}: strong in $x_1$, weak in $x_2$};
\end{scope}
\end{tikzpicture}
\par
\endgroup
\caption{\textbf{Geometry of Source Distributions and Comparison of Test and Source Distributions.}
(a) We obtain source $B$ by rotating source $A$ through angle $\phi$.
Long and short double-headed arrows indicate strong and weak directions, respectively.
(b) The test distribution is strong in both directions, and the source distribution has one strong and one weak direction.}
\label{fig:source_orientations_source_test}
\end{figure}

To be concrete, we define the geometry of source distributions as follows:

\begin{definition}[Geometry of Source Distributions]
\label{def_source_geometry}
Consider a finite source collection $\mathcal S=\{S_1,\ldots,S_k\}$ with $k\ge1$ and $S_1=A$.
Draw source orientations $\Phi:=(\phi_1,\ldots,\phi_k)$ independently of $\theta$
from an arbitrary joint distribution on $\{0\}\times[0,\frac{\pi}{2}]^{k-1}$, fixed for all $n$.
Given $\Phi$, source $S_\ell$ draws $x\sim N(0,\Sigma_{S_\ell}(\phi_\ell))$ for $\ell\in[k]$, with
\begin{align}
\Sigma_{S_\ell}(j;\phi_\ell)
&:=R_{\phi_\ell}\Sigma_A(j)R_{\phi_\ell}^\top,
\qquad
\Sigma_{S_\ell}(\phi_\ell) :=\bigoplus_{j\ge1}\Sigma_{S_\ell}(j;\phi_\ell).
\label{eqn:rotated_source_covariance}
\end{align}
where
\begin{align}
\Sigma_A(j) &:=
\begin{pmatrix}
w_j&0\\
0&b_j
\end{pmatrix},
\qquad
R_\alpha:=
\begin{pmatrix}
\cos\alpha&-\sin\alpha\\
\sin\alpha&\cos\alpha
\end{pmatrix},
\quad
\alpha\in[0,\frac{\pi}{2}],
\label{eqn:source_a}
\end{align}
with $w_j:=j^{-p}$ and $b_j:=j^{-q}$ for $q>p>1$.
We write $\Sigma_A:=\bigoplus_{j\ge1}\Sigma_A(j)$ and
$\underline R_\alpha:=\bigoplus_{j\ge1}R_\alpha$.
So each source uses the same angle across all blocks.
We illustrate this geometry in \cref{fig:source_orientations_source_test} (a).
\end{definition}

We construct the source distributions in \cref{def_source_geometry} to have the following properties:
\begin{itemize}
    \item Two eigen-directions of different task-relevant information strengths: one strong direction with eigenvalue $(w_j)_{j\ge1}$ and one weak direction with eigenvalue $(b_j)_{j\ge1}$.

    \item The relative strength of the two directions, i.e., $b_j/w_j=j^{-(q-p)}$, vanishes as $j$ grows.
    This illustrates the power-law information gap between the two directions.

    \item Rotating source $A$ with angle $\alpha$ gives all other source distributions.
    The rotation only changes the orientation of eigenvectors, not the eigenvalues.
    So the strong-weak information strengths remain unchanged.

\end{itemize}
By rotating the source distributions, we isolate the effect of directional complementarity across sources.

\begin{remark}[A Directional Model of Batch Effects]
\label{rem_batch_direction}
This stylized setup models directional differences between experimental batches in scientific foundation model pretraining.
Zero-shot evaluations of scGPT \citep{cui2024scgpt} show residual batch effects in cell embeddings on some benchmarks \citep{kedzierska2025zeroshot}.
These findings motivate studying how batch combinations affect learning.
We represent each batch by a Gaussian source:
Gaussian sampling models variation within a batch, covariance anisotropy models unequal information across directions, and covariance rotations model differences in orientation across batches.
This setup isolates how complementarity across batches shapes learning curves.
\end{remark}

With the target, task prior, and source distributions in place, we now construct the learning procedure and evaluate the resulting estimator.
We specify the sample generation, sample allocation, estimator, and evaluation as follows:

\begin{itemize}
\item \textbf{Sample Generation.}
We consider the Gaussian response model, source $S \in \mathcal S$ with corresponding orientation $\phi$ generates
\begin{align*}
x\sim N(0,\Sigma_S(\phi)),
\quad
y=f_\theta(x)+\varepsilon,
\quad
\varepsilon\sim N(0,1).
\end{align*}
The noise is independent of the input $x$ and task $\theta$.
Conditional on $\theta$ and $\Phi$, all sample pairs
are independent.

\item \textbf{Sample Allocation.}
For a total budget of $n$ sample pairs, we allocate $n\pi_S$ sample pairs to each source $S\in\mathcal S$, where $\pi_S>0$ and $\sum_{S\in\mathcal S}\pi_S=1$.
The allocation $\pi:=(\pi_S)_{S\in\mathcal S}$ does not depend on $n$ or $\Phi$.
We assume $n\pi_S$ is an integer for every $S\in\mathcal S$.
Uniform allocation uses $\pi_S=\frac{1}{|\mathcal S|}$.

\item \textbf{Estimator.}
We define the sample-pair set $\mathcal D^\pi_n$ and the estimator $\hat\theta$ by
\begin{align*}
\mathcal D^\pi_n :=\{(x_{S,i},y_{S,i}):S\in\mathcal S,\ 1\le i\le n\pi_S\},
\quad
\hat\theta:=\mathrm{Alg}(\mathcal D^\pi_n)\in\mathcal H.
\end{align*}
Then, the estimator $\hat\theta$ defines the learned predictor
\begin{align*}
f_{\hat\theta}(x) &:=\langle\hat\theta,x\rangle_{\mathcal H} =\sum_{j\ge1}\hat\theta_j^\top x_j.
\end{align*}

\item \textbf{Evaluation.}
We evaluate the learned predictor under a common distribution of test samples with the same blockwise rotational symmetry as the task prior.
Draw $x_{\mathrm{test}}\sim N(0,Q)$ independently of $\theta$ and $\mathcal D_n^\pi$, where $Q:=\bigoplus_{j\ge1}w_jI_2$.
This assigns the strong-direction strength $w_j$ to both directions in block $j$.
For a task $\theta$ and a $\mathcal D_n^\pi$, set $e:=\hat\theta-\theta$.
The mean squared prediction error over test samples is
\begin{align}
\mathbb E_{x_{\mathrm{test}}} \left[
(f_{\hat\theta}(x_{\mathrm{test}}) -f_\theta(x_{\mathrm{test}}))^2 \right] =\|e\|_Q^2 :=\langle e,Qe\rangle_{\mathcal H} =\sum_{j\ge1}w_j\|e_j\|_2^2.
\label{eqn:test_weighted_error}
\end{align}
We call $w_j$ the test weight of block $j$ since it weights the squared estimation error $\|e_j\|_2^2$ in the total prediction error.
We compare the test and source distributions in \cref{fig:source_orientations_source_test} (b).
\end{itemize}

Together, these constructions specify how we generate, allocate, and use samples from sources for learning.

\subsection{Source-Conditional and Source-Averaged Bayes Learning Curves}
The preceding evaluation measures prediction error for a fixed task and sample-pair set.
We now assess the predictive value of source samples through the Bayes learning limit: the best task-averaged prediction error at each sample budget.
We obtain this limit by averaging prediction error over the task prior and the corresponding sample-pair sets, then minimizing over learners.

For a fixed source combination with known task-relevant source information, we study the source-conditional Bayes learning curve.
To study source selection without task-relevant information, we average these conditional Bayes learning curves over the distribution of source combinations and obtain the source-averaged Bayes learning curve.
We define these as follows:

\begin{definition}[Source-Conditional and Source-Averaged Bayes Learning Curves]
\label{def_bayes_risk}
For a source collection $\mathcal S$ with orientations $\Phi$ and allocation $\pi$, define the source-conditional Bayes risk by
\begin{align}
B_{\mathcal S,\pi}^{\mathrm G}(n\mid\Phi)
&:=\inf_{\mathrm{Alg}} \mathbb E_{\theta\sim\Pi} \mathbb E_{\mathcal D_n^\pi\mid\theta,\Phi} \left[\|\hat\theta-\theta\|_Q^2\right].
\label{eqn:bayes_risk}
\end{align}
Here, $\hat\theta:=\mathrm{Alg}(\mathcal D_n^\pi)$, and the infimum ranges over all learning algorithms for the given source orientations $\Phi$.
Averaging over $\Phi$ gives the source-averaged Bayes risk
\begin{align}
\bar B_{\mathcal S,\pi}^{\mathrm G}(n)
&:=\mathbb E_\Phi \left[B_{\mathcal S,\pi}^{\mathrm G}(n\mid\Phi)\right].
\label{eqn:source_averaged_risk}
\end{align}
The superscript $\mathrm G$ denotes Gaussian responses.
For a single source, we omit $\pi$ because its sampling proportion is one.
\end{definition}

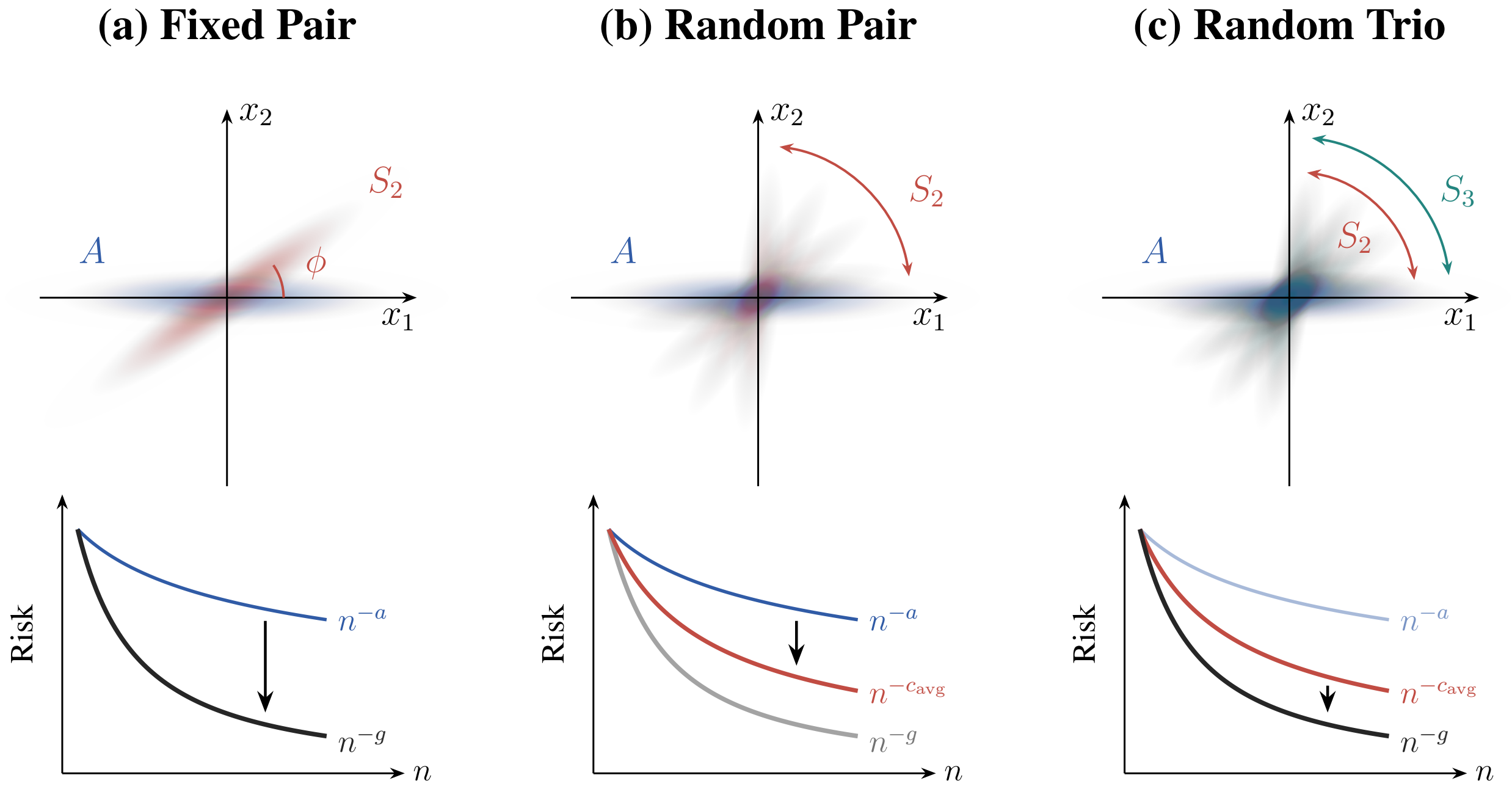
\begin{figure}[t]
\centering
\begingroup
\definecolor{mixblue}{RGB}{48,91,166}
\definecolor{mixred}{RGB}{193,76,67}
\definecolor{mixteal}{RGB}{35,133,127}
\resizebox{\textwidth}{!}{%
\begin{tikzpicture}[
  font=\normalsize, >=Stealth,
  ax/.style={draw=black,line width=.6pt,-{Stealth[length=1.7mm]}},
  base/.style={draw=mixblue,solid,line width=1.1pt},
  avg/.style={draw=mixred,solid,line width=1.4pt},
  opt/.style={solid,line width=1.5pt},
  risk plot/.style={
    scale around={.88:(2.8,3.70)},yshift=0.00cm,yscale=1.30,
    every node/.append style={scale=.88}
  },
  reference/.style={draw opacity=.42,text opacity=.65},
  title/.style={font=\bfseries\large,align=center},
  rate/.style={anchor=west,fill=white,inner sep=2pt}
]

\newcommand{\mixellipse}[3]{%
  \begin{scope}[shift={(2.8,6.65)},rotate=#1]
    \foreach \layer in {72,71,...,1}{%
      \pgfmathsetmacro{\rr}{\layer/72}%
      \pgfmathsetmacro{\outerdensity}{ifthenelse(\layer==72,0,4.2*#3*exp(-4.5*((\layer+1)/72)^2))}%
      \pgfmathsetmacro{\density}{4.2*#3*exp(-4.5*\rr^2)}%
      \pgfmathsetmacro{\layeralpha}{(\density-\outerdensity)/(1-\outerdensity)}%
      \fill[#2,opacity=\layeralpha]
        (0,0) ellipse[x radius={2.55*\rr},y radius={.43*\rr}];
    }%
  \end{scope}%
}
\newcommand{\mixframe}{%
  \draw[ax] (.65,6.65)--(4.98,6.65);
  \draw[ax] (2.8,4.485)--(2.8,8.815);
  \node[anchor=north east,inner sep=2pt] at (5.05,6.6) {$x_1$};
  \node[anchor=west,inner sep=2pt] at (2.86,8.75) {$x_2$};
}
\newcommand{\mixaxes}{%
  \draw[ax] (.65,.65)--(5.12,.65);
  \draw[ax] (.65,.65)--(.65,3.45) coordinate[midway] (riskMidpoint);
  \node[anchor=west] at (5.08,.65) {$n$};
  \coordinate (riskLabelColumn) at (.12,0);
  \node[rotate=90] at (riskLabelColumn |- riskMidpoint) {Risk};
}

\newcommand{\mixbaseline}{%
  \draw[base] plot[domain=0:3.25,samples=80]
    ({.85+\x},{.65+2.45/(1+\x)^.32});
  \node[rate,text=mixblue] at (4.17,2.21) {$n^{-a}$};
}
\newcommand{\mixaverage}{%
  \draw[avg] plot[domain=0:3.25,samples=80]
    ({.85+\x},{.65+2.45/(1+\x)^.75});
  \node[rate,text=mixred] at (4.17,1.48) {$n^{-c_{\mathrm{avg}}}$};
}
\newcommand{\mixoptimal}[1]{%
  \draw[opt,draw=#1] plot[domain=0:3.25,samples=80]
    ({.85+\x},{.65+2.45/(1+\x)^1.30});
  \node[rate,text=#1] at (4.17,.99) {$n^{-g}$};
}

\begin{scope}
  \node[title] at (2.8,9.75) {(a) Fixed Pair};
  \mixellipse{0}{mixblue}{.13}
  \mixellipse{35}{mixred}{.13}
  \node[text=mixblue,anchor=south] at (1.25,6.9) {$A$};
  \node[text=mixred,anchor=south west] at (4.27,7.65) {$S_2$};
  \mixframe
  \draw[mixred,line width=.8pt] (3.45,6.65)
    arc[start angle=0,end angle=35,radius=.65];
  \node[text=mixred] at (3.82,7.05) {$\phi$};
  \begin{scope}[risk plot]
    \mixaxes\mixbaseline\mixoptimal{black!85}
    \draw[->,black,line width=.9pt] (3.3,2.18)--(3.3,1.26);
  \end{scope}
\end{scope}

\begin{scope}[xshift=6.1cm]
  \node[title] at (2.8,9.75) {(b) Random Pair};
  \foreach \ang in {12,36,60,84}{\mixellipse{\ang}{mixred}{.065}}
  \mixellipse{0}{mixblue}{.13}
  \mixframe
  \node[text=mixblue,anchor=south] at (1.25,6.9) {$A$};
  \draw[mixred,line width=.8pt,{Stealth[length=1.6mm]}-{Stealth[length=1.6mm]}]
    ({2.8+1.75*cos(8)},{6.65+1.75*sin(8)})
    arc[start angle=8,end angle=82,radius=1.75];
  \node[text=mixred,anchor=south west] at (4.38,7.55) {$S_2$};
  \begin{scope}[risk plot]
    \mixaxes
    \begin{scope}[reference]
      \mixoptimal{black!85}
    \end{scope}
    \mixbaseline\mixaverage
    \draw[->,black,line width=.9pt] (3.3,2.18)--(3.3,1.73);
  \end{scope}
\end{scope}

\begin{scope}[xshift=12.2cm]
  \node[title] at (2.8,9.75) {(c) Random Trio};
  \foreach \ang in {12,36,60,84}{\mixellipse{\ang}{mixred}{.055}}
  \foreach \ang in {6,30,54,78}{\mixellipse{\ang}{mixteal}{.065}}
  \node[text=mixteal,anchor=south west] at (4.38,7.55) {$S_3$};
  \mixellipse{0}{mixblue}{.13}
  \mixframe
  \node[text=mixblue,anchor=south] at (1.25,6.9) {$A$};
  \draw[mixred,line width=.8pt,{Stealth[length=1.6mm]}-{Stealth[length=1.6mm]}]
    ({2.8+1.45*cos(8)},{6.65+1.45*sin(8)})
    arc[start angle=8,end angle=82,radius=1.45];
  \draw[mixteal,line width=.8pt,{Stealth[length=1.6mm]}-{Stealth[length=1.6mm]}]
    ({2.8+1.85*cos(8)},{6.65+1.85*sin(8)})
    arc[start angle=8,end angle=82,radius=1.85];
  \node[text=mixred,inner sep=1pt] at (3.55,7.34) {$S_2$};
  \begin{scope}[risk plot]
    \mixaxes
    \begin{scope}[reference]
      \mixbaseline
    \end{scope}
    \mixaverage\mixoptimal{black!85}
    \draw[->,black,line width=.9pt] (3.3,1.53)--(3.3,1.26);
  \end{scope}
\end{scope}
\end{tikzpicture}%
}
\endgroup
\caption{\textbf{Source Geometry and Schematic Bayes Learning Curves.}
The strong information orientation of source $A$ lies along the $x_1$-axis,
and its standalone Bayes risk scales as $n^{-a}$.
(a) For a pair with a fixed relative angle $\phi>0$,
the source-conditional Bayes risk scales as $n^{-g}$.
(b) For a pair with $\phi\sim\mathrm{Unif}[0,\frac{\pi}{2}]$,
the source-averaged Bayes risk scales as $n^{-c_{\mathrm{avg}}}$.
(c) Adding a third source with an independent uniform orientation
restores the optimal source-averaged rate $n^{-g}$.}
\label{fig:source_mixing_learning_curves}
\end{figure}

\cref{def_bayes_risk} defines two forms of Bayes learning curves:
\begin{itemize}
    \item \textbf{Fixed Source Orientations $\Phi$.}
    $B_{\mathcal S,\pi}^{\mathrm G}(n\mid\Phi)$ in \eqref{eqn:bayes_risk} gives the minimum task-averaged prediction risk over all learners at each sample budget for a fixed source combination.
    See the learning curves in \cref{fig:source_mixing_learning_curves} (a).

    \item \textbf{Random Source Orientations $\Phi$.}
    $\bar B_{\mathcal S,\pi}^{\mathrm G}(n)$ in \eqref{eqn:source_averaged_risk} averages these conditional Bayes learning limits over the orientation distribution%
    \footnote{For fixed $\Phi$, the source-averaged risk equals the source-conditional risk.}.
    See the learning curves in \cref{fig:source_mixing_learning_curves} (b) and (c).
\end{itemize}
We use these curves to characterize how source complementarity and orientation randomness shape Bayes learning curves.

Because the task prior and test distribution both have rotational symmetry, $B_{\mathcal S,\pi}^{\mathrm G}(n\mid\Phi)$ has rotational symmetry.
So all sources have identical Bayes learning curve under source rotation:
\begin{lemma}[Identical Standalone Bayes Learning Curve]
\label{lem:identical_standalone}
For every source $S\in \mathcal S$ with corresponding orientation $\phi$, and integer budget $n\ge1$,
\begin{align}
B_{\{S\}}^{\mathrm G}(n\mid\phi)
=B_{\{A\}}^{\mathrm G}(n\mid 0).
\label{eqn:standalone_equality}
\end{align}
\end{lemma}

\begin{proof}
See \cref{apdix:standalone_equality} for a detailed proof.
\end{proof}

\cref{lem:identical_standalone} shows that all sources in our construction have identical standalone Bayes learning curves.
This allows us to isolate the mixing gains from source complementarity.

\subsection{Equivalent Standalone Sample Budget and Superscaling}
\label{sec:scaling_criteria}

We now introduce superscaling through the \textit{equivalent standalone sample budget}.
For mixed-source learning with $n$ samples, this quantity gives the minimum number of standalone samples needed to attain the same or lower Bayes risk.
We define this budget and superscaling as follows:

\begin{definition}[Equivalent Standalone Sample Budget and Superscaling]
\label{def_equivalent_data}
For a source collection $\mathcal S$ with orientations\footnote{For fixed orientations, define $N_{\rm eq}(n):=\inf\{m\in\mathbb N:
B_{\{A\}}^{\mathrm G}(m\mid0) \le B_{\mathcal S,\pi}^{\mathrm G}(n\mid\Phi)\}$.} $\Phi$ and allocation $\pi$, define the equivalent standalone sample budget by
\begin{align}
N_{\rm eq}(n) := \inf\left\{
m\in\mathbb N: \bar B_{\{A\}}^{\mathrm G}(m)
\le \bar B_{\mathcal S,\pi}^{\mathrm G}(n) \right\},
\label{eqn:equivalent_samples}
\end{align}
with $\inf\varnothing:=\infty$.
Then mixing exhibits \emph{superscaling} if $ \lim_{n\to\infty}\frac{N_{\rm eq}(n)}{n}
=\infty. $
\end{definition}

The equivalent budget $N_{\rm eq}(n)$ gives the minimum standalone sample size to beat the Bayes risk of $n$ mixing samples.
For learning curves with power-law decay, write
\begin{align*}
\bar B_{\{A\}}^{\mathrm G}(m)
&\asymp m^{-a},
\qquad
\bar B_{\mathcal S,\pi}^{\mathrm G}(n)
\asymp n^{-c},
\qquad a,c>0,
\end{align*}
The equivalent budget then satisfies
\begin{align*}
N_{\rm eq}(n)
\asymp n^{\rho_*},
\qquad
\rho_*:=\frac{c}{a}.
\end{align*}
Thus superscaling occurs if and only if $\rho_*>1$.

For the minimax counterparts, we replace Bayes risks
with minimax risks in \cref{def_equivalent_data}.

\section{Learning-Curve Scaling from Source Mixing}
\label{sec:bayes}
Beyond showing that mixing sources with complementary information yields superscaling, we provide the following insights into how source mixing changes learning limit:
\begin{itemize}

    \item Optimal\footnote{Here, ``optimal'' refers to the lowest Bayes risk over possible source choices: individual sources for standalone learning, and source collections with their orientations for mixed-source learning.} standalone learning does not guarantee optimal mixed source learning (\cref{ex:two_source}).

    \item Additional source acquisition improves learning beyond optimal reallocation (\cref{ex:multi_source}).

    \item The probability of acquiring sources with poor complementarity determines the extent of superscaling. (\cref{thm:power_law_lower_tail}).

    \item Source selection based on task-relevant complementarity and additional source acquisition provide two ways to achieve optimal learning-curve scaling (\cref{ex:two_source,ex:multi_source}).

\end{itemize}
These insights also extend beyond our stylized Gaussian setting.
We establish the same learning-curve scaling for self-supervised learning in \cref{sec:selfsupervised} and demonstrate complementarity gains for nonlinear learners such as Transformers in \cref{sec:transformer_complementarity}.

\subsection{Reallocation Limits and Optimal Learning-Curve Scaling}
\label{sec:allocation}
We first analyze mixing with fixed source orientations and then extend the analysis to random orientations.
In \cref{lem:gaussian_profile}, we characterize source-conditional Bayes learning curves through the mixed-source information strengths.
For a source collection $\mathcal S$ with allocation $\pi$, we denote the eigenvalues of the mixed covariance $\sum_{S\in\mathcal S}\pi_S\Sigma_S(j;\Phi)$ by $\lambda_{j,1}(\Phi,\pi)$ and $\lambda_{j,2}(\Phi,\pi)$.
These eigenvalues represent the information strengths along the corresponding eigen-directions.

\begin{lemma}[Source-Conditional Bayes Learning-Curve Characterization]
\label{lem:gaussian_profile}
For a source collection $\mathcal S$ with fixed source orientations $\Phi$, and allocation $\pi$,
\begin{align}
B_{\mathcal S,\pi}^{\mathrm G}(n\mid\Phi)
\asymp
\sum_{j\ge1}\sum_{r=1}^2 \underbrace{w_j}_{\text{test covariance}}\min\{\underbrace{\tau_j^2}_{\text{task uncertainty}}, \underbrace{\frac{1}{n\lambda_{j,r}(\Phi,\pi)}}_{\text{estimation error}}\}.
\label{eqn:risk_mechanism}
\end{align}
\end{lemma}

\begin{proof}
See \cref{apdix:gaussian_profile} for a detailed proof.
\end{proof}

We interpret \eqref{eqn:risk_mechanism} through three quantities:
\begin{itemize}
    \item The test covariance eigenvalue $w_j$
    from \eqref{eqn:test_weighted_error} weights the squared estimation error in block $j$.

    \item The task uncertainty $\tau_j^2$
    from \eqref{eqn:task_prior} sets the error scale in block $j$ before observing samples.

    \item The estimation error scale $\frac{1}{n\lambda_{j,r}}$
    describes the uncertainty from estimating direction $r$ in block $j$ using $n$ samples.
\end{itemize}
Up to constants, the $r$-th eigen-direction in block $j$ contributes $w_j\min\{\tau_j^2,\frac{1}{n\lambda_{j,r}}\}$ to the Bayes risk.

\cref{lem:gaussian_profile} allows us to characterize the identical standalone learning curves from \cref{lem:identical_standalone}:
\begin{align}
B_{\{S\}}^{\mathrm G}(n\mid\phi)=B_{\{A\}}^{\mathrm G}(n \mid 0)
\asymp\sum_{j\ge1}
\min\{j^{-(p+s)},n^{-1}j^{q-p}\}
\asymp n^{-a},
\quad a:=\frac{p+s-1}{q+s}.
\label{eqn:standalone_rate}
\end{align}
\Cref{eqn:standalone_rate} shows that the standalone Bayes learning curves coincide across sources, allowing us to isolate gains from source complementarity.
\Cref{eqn:standalone_rate} also gives their identical scaling $n^{-a}$.
Since $a$ is the smallest scaling exponent in our Bayes analysis, mixing exhibits superscaling if and only if the mixed-source learning curve scales faster than $n^{-a}$.

\textbf{Limits of Sample Reallocation.}
We then use \cref{lem:gaussian_profile} to show that every allocation $\pi$ attains the same Bayes risk scaling as optimal allocation.

\begin{proposition}[Limits of Source Reallocation]
\label{prp:allocation_comparison}
For a source collection $\mathcal S$ with source orientation $\Phi$, let $\pi^{\star}$ be the optimal sample allocations with total budget $n$.
For every allocation $\pi$,
\begin{align}
B_{\mathcal S,\pi^{\star}}^{\mathrm G}(n\mid\Phi)
\asymp
B_{\mathcal S,\pi}^{\mathrm G}(n\mid\Phi).
\label{eqn:allocation_comparison}
\end{align}
\end{proposition}

\begin{proof}
See \cref{apdix:allocation_comparison} for a detailed proof.
\end{proof}

\Cref{prp:allocation_comparison} allows us to extend our exponent results from a specific allocation to every allocation, and even to the optimal one.
We thus identify that if the resulting exponent is below the optimum, improving it requires additional sources rather than reallocating existing sources.

\begin{remark}[Additional Source Acquisition beyond Optimal Reallocation]
\label{rem_reallocation_literature}
Prior work studies allocations and sample budgets within existing source collections \citep{hashimoto2021scaling,medvedev2026shift, zaytsev2017minimax,haghtalab2022ondemand}.
Our results distinguish the limits of sample reallocation from the gains of acquiring complementary sources:
\begin{itemize}
    \item \textbf{Limits of Sample Reallocation.}
    For a finite source collection, allocations preserve the source-conditional and source-averaged scaling (\cref{prp:allocation_comparison}).
    Changing allocation leaves the scaling unchanged.

    \item \textbf{Gains from Source Acquisition.}
    \Cref{ex:two_source,ex:multi_source} illustrate how additional sources improve the source-averaged scaling through source complementarity.
    Rotated MNIST experiments by \citet{he2024domain} show that source combinations affect prediction accuracy at a fixed sample budget.
\end{itemize}
\end{remark}

\textbf{Optimal Bayes Learning-Curve Scaling.}
By \cref{lem:gaussian_profile} and \cref{prp:allocation_comparison}, we now derive the optimal Bayes learning-curve scaling by constructing sources with complementary orientations.
Namely, these sources provide strong information along every task-relevant direction.

\begin{corollary}[Optimal Bayes Learning-Curve Scaling]
\label{cor:optimal_bayes_scaling}
For a source collection $\mathcal S$ with source orientations $\Phi$ and allocation $\pi$.
If the sources' strong information directions under $\Phi$ span $\mathbb R^2$ in each block, then
\begin{align}
B_{\mathcal S,\pi}^{\mathrm G}(n\mid\Phi)
\asymp n^{-g},
\qquad
g:=\frac{p+s-1}{p+s}.
\label{eqn:bayes_optimal_rate}
\end{align}
\end{corollary}

\begin{proof}
See \cref{apdix:optimal_bayes_scaling} for a detailed proof.
\end{proof}

In plain language, \Cref{cor:optimal_bayes_scaling} shows that mixing sources with complementary orientations attains the optimal Bayes learning-curve scaling $n^{-g}$.
This scaling depends on the strong information decay $p$ and task prior decay $s$, but not on the weak information decay $q$.
Thus, neither adding sources nor changing allocation yields further scaling gains.

\begin{remark}[Optimal Equivalent Sample-Budget Exponent]
\label{rem_bayes_equivalent_data}
Mixing sources with complementary orientations gives the optimal scaling exponent of the equivalent standalone sample budget:
\begin{align*}
\rho_{\max}^{\mathrm{Bayes}}
=\frac{g}{a}
=\frac{q+s}{p+s}>1.
\end{align*}
Thus, superscaling holds for every $q>p$.
\end{remark}

After studying the smallest and largest Bayes learning-curve exponents, $a$ and $g$, under any allocation $\pi$, we next consider how mixing multiple sources with fixed or random orientations changes the exponent between $a$ and $g$.

\subsection{Examples: Two-Source and Multi-Source Learning Curves}
\label{sec:examples}

We now compare fixed and random source orientations at each total sample budget $n$ under every allocation $\pi$.
We begin with two-source mixing and set $\delta:=q-p$, $B:=S_2$, and $\phi:=\phi_2$.
For random mixing, we draw each additional source orientation from $ \mathrm{Unif}[0,\frac{\pi}{2}]$ and discuss this construction in \cref{rem:random_source_orientations}.

\begin{example}[Two-Source Learning Curves]
\label{ex:two_source}
Every fixed $\phi\in(0,\frac{\pi}{2}]$ achieves the optimal scaling.
For $\phi\sim\mathrm{Unif}[0,\frac{\pi}{2}]$, the source-average Bayes learning curve has a smaller scaling exponent:
\begin{align}
B_{\{A,B\},\pi}^{\mathrm G}(n\mid\phi)
\asymp n^{-g},
\quad
\bar B_{\{A,B\},\pi}^{\mathrm G}(n)
\asymp n^{-c_{\rm avg}},
\quad
c_{\rm avg}:=\frac{p+s+\frac{\delta}{2}-1}{p+s+\delta}.
\label{eqn:two_source_rates}
\end{align}
\end{example}

\begin{proof}
See \cref{apdix:two_source} for a detailed proof.
\end{proof}

In \cref{ex:two_source}, we show that complementary information alone yields superscaling: aligned sources yield $n^{-a}$ scaling, whereas every fixed positive-angle pair attains the optimal $n^{-g}$ scaling.
This example gives three further insights:
\begin{itemize}
    \item \textbf{Optimal standalone learning does not guarantee optimal mixed-source learning.}
    All sources have identical standalone Bayes learning curves, yet aligned pairs attain scaling $n^{-a}$ and complementary pairs attain $n^{-g}$.
    Thus, selecting sources by standalone learning rates does not guarantee the optimal mixing scaling.

    \item \textbf{Mixing sources with unknown task-relevant information  slow source-averaged learning.}
    Under uniform source selection without task-relevant information, almost every fixed pair attains exponent $g$, but rare pairs with poor complementarity reduce the source-averaged scaling exponent to $c_{\mathrm{avg}}<g$.
    For fixed $p$ and $s$, increasing $\delta=q-p$ lowers $c_{\mathrm{avg}}$.

    \item \textbf{Source selection with task-relevant information recovers optimal scaling.}
    Selecting pairs with $\phi\ge\phi_0>0$ for a fixed $\phi_0$ excludes near-aligned pairs and restores the optimal $n^{-g}$ scaling of the source-averaged learning curve.
\end{itemize}

\begin{remark}[Random Source Orientations as a Model of Batch Bias Variation]
\label{rem:random_source_orientations}
We use the source-averaged Bayes learning curve to study mixing without prior knowledge of each source's task-relevant information.
In our random mixing examples, we let the orientation of each added source be uniform by construction.
Following the batch effects in \cref{rem_batch_direction}, we use this uniform randomness as a simple model of how poor complementarity arises along random directions in each experimental batch.
\end{remark}

\begin{remark}[Scaling Transition]
\label{rem:two_source_regimes}
For an allocation $\pi$ and a fixed orientation $\phi$, the sample-budget threshold of scaling transition satisfies
\begin{align}
n_{\mathrm c}(\phi)
\asymp \phi^{-\frac{2(p+s+\delta)}{\delta}}.
\label{eqn:two_source_threshold}
\end{align}
\begin{itemize}
    \item For $n\ll n_{\mathrm c}(\phi)$, the learning curve follows the standalone scaling $n^{-a}$.
    \item For $n\gg n_{\mathrm c}(\phi)$, the learning curve attains the optimal scaling $n^{-g}$.
\end{itemize}
The threshold $n_{\mathrm c}(\phi)$ quantifies the sample requirement for optimal scaling: smaller relative angles $\phi$ yield weaker complementarity and larger thresholds.
Under random source mixing with uniform orientation, near-aligned pairs remain in the standalone regime up to large sample budgets and lower the source-averaged scaling exponent to $c_{\mathrm{avg}}<g$.
\end{remark}

In \cref{ex:two_source}, we show that averaging over source orientations reduces the two-source scaling exponent.
In contrast, \cref{ex:multi_source} shows that adding independent sources with uniform orientations restores optimal source-averaged scaling for three or more sources.

\begin{example}[Multi-Source Learning Curves]
\label{ex:multi_source}
Consider $k\ge3$ sources with $\Phi=(0,\phi_2,\ldots,\phi_k)$.
Every  $\Phi$ with at least two distinct orientations achieves the optimal scaling.
For $\phi_2,\ldots,\phi_k
\overset{\text{i.i.d.}}{\sim}\ \mathrm{Unif}[0,\frac{\pi}{2}]$, the source-average Bayes learning curve also attains the optimal scaling:
\begin{align}
B_{\mathcal S,\pi}^{\mathrm G}(n\mid\Phi)
\asymp n^{-g},
\quad
\bar B_{\mathcal S,\pi}^{\mathrm G}(n)\asymp n^{-g}.
\label{eqn:multi_source_rates}
\end{align}
Thus, three sources suffice for attaining the optimal scaling.
\end{example}

\begin{proof}
See \cref{apdix:multi_source} for a detailed proof.
\end{proof}

Together, \cref{ex:two_source,ex:multi_source} yield two insights.
\begin{itemize}
    \item \textbf{Additional source acquisition restores the optimal source-averaged scaling.}
    Comparing $\bar B_{\{A,B\},\pi}^{\mathrm G}(n)$ in \cref{ex:two_source} with the three-source risk in \cref{ex:multi_source}, we show that adding a third source with an independent uniform orientation restores the optimal scaling $n^{-g}$.
    So we need more sources to improve complementarity when we mix sources without knowing their task-relevant information.

    \item \textbf{Additional source acquisition improves learning beyond optimal reallocation.}
    By \cref{prp:allocation_comparison}, every allocation between the two sources yields the same source-averaged exponent $c_{\mathrm{avg}}$.
    Thus, acquiring one or more additional sources improves the scaling beyond
    any reallocation among existing sources.
\end{itemize}

\begin{remark}[Comparison with Prior Work]
\label{rem_scaling_prior_work}
Our results differ from prior work in three ways.
\begin{itemize}
  \item \textbf{How source complementarity affects Bayes learning curves?}
  \citet{sollich2002learning} study how the task prior affects single-source Bayes learning curves.
  We fix the task prior and study multi-source Bayes learning curves for sources with identical standalone Bayes learning curves to isolate the effect of complementarity between their distributions.

  \item \textbf{How mixing sources without knowing their task-relevant
  information affects Bayes learning curves?}
  Prior work studies Bayes learning curves when combining data with knowing their task-relevant information \citep{chai2009generalization,ashton2012multitask}.
  We study a single task and average over possible source combinations to characterize mixing without knowing their task-relevant information.

  \item \textbf{Additional source acquisition beyond optimal reallocation?}
  See \cref{rem_reallocation_literature}.
\end{itemize}
\end{remark}

\subsection{General Characterization of Source-Averaged Bayes Learning Curves}
\label{sec:source_average_criterion}
In this section, we give a general characterization of \cref{ex:two_source,ex:multi_source} and extend the examples under uniform orientations to arbitrary orientation distributions.
We identify the criterion for optimal scaling and show that the probability of acquiring sources with poor complementarity shapes the source-averaged Bayes learning curve.

We first extract a complementarity factor $Z:=Z(\Phi,\pi)\in[0,\tfrac12]$ from the mixed information eigenvalues from \cref{lem:gaussian_profile}:
\begin{align}
\lambda_{j,+}(\Phi,\pi)\asymp w_j,
\qquad
\lambda_{j,-}(\Phi,\pi)=b_j+(w_j-b_j)Z.
\label{eqn:mixed_covariance_eigenvalues}
\end{align}
Here the factor $Z$ does not depend on $j$ because each source uses the same orientation across blocks.
At $Z=0$, mixing leaves the weak information strength at $b_j$.
Every fixed $Z>0$ raises this strength to order $w_j$.
With \cref{lem:gaussian_profile} and \eqref{eqn:mixed_covariance_eigenvalues}, we derive the conditional Bayes learning curve in \cref{apdix:conditional_complementarity_profile}:
\begin{align}
B_{\mathcal S,\pi}^{\mathrm G}(n\mid\Phi)
\asymp
\min\left\{n^{-a},(nZ)^{-g}\right\}.
\label{eqn:conditional_complementarity_profile}
\end{align}
We set $Z^{-g}=\infty$ at $Z=0$.
By balancing \eqref{eqn:conditional_complementarity_profile}, we identify a complementarity threshold $z_*(n):=n^{-\frac{g-a}{g}}$ at budget $n$ that separates the two scaling regimes:
\begin{itemize}
    \item Collections with $Z\le z_*(n)$ retain standalone scaling $n^{-a}$.
    \item Collections with $Z>z_*(n)$ follow the optimal scaling $n^{-g}$ with amplification $Z^{-g}$.
\end{itemize}
Averaging these contributions gives the following criterion of optimal scaling.

\begin{proposition}[Criterion for Optimal Bayes Scaling]
\label{prp:source_averaged_bayes_criterion}
For any distribution of $\Phi$,
\begin{align}
\bar B_{\mathcal S,\pi}^{\mathrm G}(n)
\asymp n^{-g}
\quad\Longleftrightarrow\quad
\mathbb E_\Phi[Z^{-g}]<\infty.
\label{eqn:source_average_optimal_criterion}
\end{align}
\end{proposition}

\begin{proof}
See \cref{apdix:source_average_criterion} for a detailed proof.
\end{proof}

\cref{prp:source_averaged_bayes_criterion} unifies the optimal scaling results in \cref{ex:two_source,ex:multi_source}.
We identify that every fixed $Z>0$ attains the optimal scaling $n^{-g}$ and source averaging preserves it if and only if the risk amplification $Z^{-g}$ has finite expectation.
Thus, acquiring almost surely misaligned pairs does not guarantee optimal scaling, whereas selection satisfying $Z\ge z_0>0$ with $\mathbb{E}_\Phi[Z^{-g}]\le z_0^{-g}$ does.

We next quantify the effect of poor complementarity through the lower tail of $Z$ in \cref{thm:power_law_lower_tail}.

\begin{theorem}[Source-Averaged Bayes Learning-Curve Characterization]
\label{thm:power_law_lower_tail}
Suppose
$\Pr(Z\le z)\asymp z^\alpha$ as $z\downarrow0$
for some $\alpha>0$.
Then
\begin{align}
\bar B_{\mathcal S,\pi}^{\mathrm G}(n)
\asymp
\begin{cases}
n^{-\left[a+\frac{\alpha(g-a)}{g}\right]},
& \alpha<g,\\
n^{-g}\log n,
& \alpha=g,\\
n^{-g},
& \alpha>g.
\end{cases}
\label{eqn:source_average_tail}
\end{align}
\end{theorem}

\begin{proof}
See \cref{apdix:power_law_lower_tail}
for a detailed proof.
\end{proof}

\cref{thm:power_law_lower_tail} gives a sharp condition for how the probability of acquiring sources with poor complementarity affects learning curves.
This condition explains the exponent slowdown and recovery in \cref{ex:two_source,ex:multi_source} via the lower-tail exponent $\alpha$ of complementarity factor's distribution.

\begin{remark}[Reduction to \cref{ex:two_source,ex:multi_source}]
\label{rem:uniform_orientation_rates}
Let $\phi_1=0$ and let $\phi_2,\ldots,\phi_k
\overset{\text{i.i.d.}}{\sim}\ \mathrm{Unif}[0,\frac{\pi}{2}]$.
Their $Z$ satisfies
$\Pr(Z\le z)\asymp z^{\frac{k-1}{2}}$ as $z\downarrow0$.
Since $\frac12<g=\frac{p+s-1}{p+s}<1$, we obtain:
\begin{itemize}
    \item \textbf{Two Sources.}
    We have $\alpha=\frac{1}{2}<g$, giving the source-averaged exponent $c_{\mathrm{avg}} =a+\frac{g-a}{2g}<g$.
    The probability of poor complementarity is large enough to lower the scaling exponent.

    \item \textbf{Three and More Sources.}
    We have $\alpha\ge1>g$, giving the optimal scaling $n^{-g}$.
    The probability of poor complementarity isn't large enough to lower the scaling exponent.
\end{itemize}
\end{remark}

Our experiments with a linear learner in \cref{sec:linear_complementarity} support the results and insights in \cref{sec:examples,sec:source_average_criterion}.
The experiments with a nonlinear Transformer in \cref{sec:transformer_complementarity} show consistent trends.

\section{Minimax Learning Curves under Sparse Information Gaps}
\label{sec:minimax}
In the previous section, we obtain the optimal scaling when mixing two misaligned sources.
Now we further study whether the information gaps between the two sources also guarantee optimal scaling.
We thus establish sharp minimax scaling for worst-task learning and characterize how sparse information gaps affect this scaling.
In particular, we show that even zero-density information gaps prevent the optimal minimax scaling when the gaps are severe, despite optimal learning and reallocation.

\subsection{Minimax Learning Curve and Optimal Minimax Scaling}
\label{sec:minimax_profile}

We consider two sources $\{A,B\}$ and allow their relative orientation to vary across blocks.
We also replace the task prior with a parameter ball to study the worst-task learning.

\paragraph{Source Orientations across Blocks.}
We retain source $A$ as in \cref{def_source_geometry} but assign source $B$ a block-dependent orientation sequence
$\varphi:=(\varphi_j)_{j\ge1}
\in[0,\frac{\pi}{2}]^{\mathbb N}$:
\begin{align}
\Sigma_B(j;\varphi_j)
:=R_{\varphi_j}\Sigma_A(j)R_{\varphi_j}^{\top},
\quad
\Sigma_B(\varphi)
:=\bigoplus_{j\ge1}\Sigma_B(j;\varphi_j).
\label{eqn:mm_source}
\end{align}
We keep $\varphi$ fixed as $n$ varies and use this extension to model sparse information gaps across blocks.

\paragraph{Minimax Risk.}
We move from task-averaged learning to worst-task guarantees over a prescribed task class.
We drop the task-prior assumption and restrict $\theta$ to the parameter ball
$\Theta_L:=\{\theta\in\mathcal H:
\|\theta\|_{\mathcal H}\le L\}$ and define
\begin{align}
R_{\mathcal S, \pi}^{\mathrm G}(n\mid\varphi) :=
\inf_{\mathrm{Alg}}
\sup_{\theta\in\Theta_L}
\mathbb E_{\mathcal D_n^\pi\mid\theta,\varphi}
\left[\|\hat\theta-\theta\|_Q^2\right].
\label{eqn:mm_risk}
\end{align}
For each learning algorithm $\mathrm{Alg}(\cdot)$ and allocation $\pi$ at a total budget $n$, we average prediction error over samples and take the supremum over tasks in $\Theta_L$.
We then take the infimum of this worst-task error over algorithms to obtain the minimax risk.

\paragraph{Minimax Learning-Curve Characterization.}

To simplify the analysis, we first show in \cref{lem:mm_allocation} that every allocation attains the same minimax scaling as optimal allocation.
We therefore use uniform allocation to characterize the minimax risk.

\begin{lemma}[Same Minimax Scaling under Reallocation]
\label{lem:mm_allocation}
For a source collection
$\mathcal S\in\{\{A\},\{B\},\{A,B\}\}$ and source $B$'s fixed orientation sequence $\varphi$, let $\pi^\star$ be an optimal sample allocation under a total budget of $n$.
For every allocation $\pi$,
\begin{align}
R_{\mathcal S,\pi^\star}^{\mathrm G}(n\mid\varphi)
\asymp
R_{\mathcal S,\pi}^{\mathrm G}(n\mid\varphi).
\label{eqn:mm_allocation_comparison}
\end{align}
\end{lemma}

\begin{proof}
See \cref{apdix:mm_allocation} for a detailed proof.
\end{proof}

By \cref{lem:mm_allocation}, we reduce the analysis of every allocation to uniform allocation.
We therefore use uniform allocation to define $V_{\mathcal S}(m\mid\varphi)$ the cumulative estimation difficulty of the first $m$ blocks for both standalone and mixed minimax:
\begin{align}
V_{\mathcal S}(m\mid\varphi)
&:=
\begin{cases}
\displaystyle\sum_{j=1}^m \frac{w_j}{b_j}
\asymp m^{q-p+1},
& \mathcal S\in\{\{A\},\{B\}\},\\[8pt]
\displaystyle\sum_{j=1}^m
\frac{w_j}{b_j+(w_j-b_j)\sin^2\!\left(\frac{\varphi_j}{2}\right)},
& \mathcal S=\{A,B\}.
\end{cases}
\label{eqn:mm_cumulative_difficulty}
\end{align}
We set $V_{\mathcal S}(0\mid\varphi):=0$.
The $j$th summand measures the estimation cost of block $j$:
\begin{itemize}
    \item \textbf{Numerator.}
    The test covariance eigenvalue  $w_j$ weights the estimation error for block $j$.

    \item \textbf{Denominator.}
    It represents the information strength from samples for estimation.
    It equals $b_j$ for either source alone and $b_j+(w_j-b_j)\sin^2\!\left(\frac{\varphi_j}{2}\right)$
    for their uniform mixture.
\end{itemize}
Thus, the cumulative estimation difficulty $V_{\mathcal S}(m\mid\varphi)$ increases as the weak-direction information decreases relative to $w_j$.

At total budget $n$, the estimation cost of the first $m$ blocks scales as $\frac{V_{\mathcal S}(m\mid\varphi)}{n}$.
Increasing $m$ reduces the worst-task error $L^2w_{m+1}$ from omitting blocks beyond $m$, but increases the estimation cost.
In the next lemma, we characterize the minimax risk by choosing $m$ to minimize the total error:

\begin{lemma}[Minimax Risk Characterization]
\label{lem:minimax_gaussian}
For a source collection $\mathcal S\in \{\{A\},\{B\},\{A,B\}\}$ with source $B$'s orientation sequence $\varphi$ and allocation $\pi$, the minimax risk satisfies
\begin{align}
R_{\mathcal S, \pi}^{\mathrm G}(n\mid\varphi)
\asymp
\inf_{m\in\{0,1,\ldots\}} \{ \underbrace{L^2(m+1)^{-p}}_{\text{worst-task truncation error}} +\underbrace{\frac{V_{\mathcal S}(m\mid\varphi)}{n}}_{\text{cumulative estimation cost}} \}.
\label{eqn:mm_risk_profile}
\end{align}
\end{lemma}

\begin{proof}
See \cref{apdix:minimax_gaussian} for a detailed proof.
\end{proof}

By \cref{lem:minimax_gaussian}, we characterize minimax risk through a trade-off between leaving blocks unlearned and estimating them.
We measure the worst-task error from omitting blocks beyond $m$ by $L^2w_{m+1}$ and the estimation cost of the first $m$ blocks by $\frac{V_{\mathcal S}(m\mid\varphi)}{n}$.
The matching lower bound shows that this minimax scaling is optimal over all learning algorithms.

By \eqref{eqn:mm_allocation_comparison}, changing allocation preserves minimax scaling within a source collection.
We therefore use the sharp minimax risk characterization to study how source complementarity affects this scaling.
We distinguish three cases:
\begin{itemize}
    \item Standalone minimax without source complementarity.
    \item Optimal or suboptimal mixed-source minimax with incomplete complementarity.
    \item Optimal mixed-source minimax with complete complementarity.
\end{itemize}
We first use \cref{lem:minimax_gaussian} to derive the standalone and optimal mixed-source minimax scaling.
For incomplete complementarity, we characterize when information gaps preserve or prevent the optimal mixed-source minimax scaling in
\cref{sec:minimax_sparse}.

\paragraph{Standalone Minimax Scaling
($\mathcal S\in\{\{A\},\{B\}\}$).}
We apply \cref{eqn:mm_risk_profile} to either source $A$ or $B$ alone:
\begin{align*}
R_{\mathcal S, \pi}^{\mathrm G}(n)
\asymp
\inf_{m\ge1}
\left\{L^2m^{-p}+\frac{m^{q-p+1}}{n}\right\}
\asymp n^{-a^\star},
\qquad
a^\star:=\frac{p}{q+1}.
\end{align*}
Balancing the truncation error and estimation cost gives $m\asymp n^{\frac{1}{q+1}}$.

\paragraph{Mixed-Source Minimax Scaling ($\mathcal S=\{A,B\}$).}
Since every source provides at most $w_j$ information along any direction, every orientation sequence satisfies $V_{\{A,B\}}(m\mid\varphi)\ge m$.
The orthogonal design $\varphi_\perp:=(\frac{\pi}{2})_{j\ge1}$ matches the scaling of this lower bound:
\begin{align*}
\lambda_{j,-}(\varphi_\perp) =\frac{w_j+b_j}{2},
\qquad
V_{\{A,B\}}(m\mid\varphi_\perp) =\sum_{j=1}^m\frac{2w_j}{w_j+b_j} \asymp m.
\end{align*}
We balance $L^2m^{-p}$ and $\frac{m}{n}$ to obtain $m\asymp n^{\frac{1}{p+1}}$ and hence
\begin{align}
R_{\{A,B\},\pi}^{\mathrm G}(n\mid\varphi_\perp)
&\asymp
\inf_{m\ge1} \left\{L^2m^{-p}+\frac{m}{n}\right\}\asymp n^{-g^\star},
\qquad
g^\star:=\frac{p}{p+1}.
\label{eqn:minimax_optimal_rate}
\end{align}
The bound $V_{\{A,B\}}(m\mid\varphi)\ge m$ and \cref{eqn:mm_risk_profile} rule out any larger exponent.
We therefore identify $g^\star$ as the optimal minimax learning-curve exponent over   $\varphi\in[0,\frac{\pi}{2}]^{\mathbb N}$.

\begin{remark}[Complete Complementarity Ensures Minimax Superscaling]
\label{rem_mm_information_geometry}
We improve the minimax scaling from $\frac{p}{q+1}$ to $\frac{p}{p+1}$ through complete complementarity.
The equivalent standalone sample budget satisfies $N_{\mathrm{eq}}(n)\asymp n^{\frac{q+1}{p+1}}$, so $\frac{N_{\mathrm{eq}}(n)}{n}\to\infty$ since $q>p$.
We thus establish superscaling under minimax risk.
Minimax risk optimizes over all learning algorithms, and \cref{lem:mm_allocation} shows that allocation preserves scaling within each source collection.
These gains therefore reflect a reduction in intrinsic statistical difficulty through source complementarity.
\end{remark}

After showing the optimal mixed minimax scaling, we characterize when source mixing attains it.

\begin{proposition}[Criterion for Optimal Minimax Scaling]
\label{prp:mm_optimal_scaling_criterion}
For every allocation $\pi$ and every $\varphi\in[0,\frac{\pi}{2}]^{\mathbb N}$,
\begin{align}
R_{\{A,B\},\pi}^{\mathrm G}(n\mid\varphi)
\asymp n^{-g^\star}
\iff
V_{\{A,B\}}(m\mid\varphi)=O(m).
\label{eqn:mm_optimal_criterion}
\end{align}
\end{proposition}

\begin{proof}
See \cref{apdix:mm_optimal_scaling_criterion} for a detailed proof.
\end{proof}

\Cref{prp:mm_optimal_scaling_criterion} shows that cumulative estimation difficulty determines whether worst-task learning attains the optimal scaling $n^{-g^\star}$.
We next use this criterion to establish sharp conditions on information gaps for preserving this scaling under incomplete complementarity.

\begin{remark}[Information Gaps and Optimal Learning-Curve Scaling]
\label{rem:bayes_minimax_criteria}
\Cref{prp:source_averaged_bayes_criterion,prp:mm_optimal_scaling_criterion} characterize optimal scaling through two kinds of information gaps.
For source-averaged Bayes learning, $\mathbb E_\Phi[Z^{-g}]<\infty$ controls the average risk amplification across source collections.
For worst-task learning, $V_{\{A,B\}}(m\mid\varphi)=O(m)$ controls the cumulative estimation difficulty across blocks.
\end{remark}

\subsection{How Sparse Information Gaps Limit Minimax Scaling}
\label{sec:minimax_sparse}
In this section, we study minimax scaling under incomplete source complementarity.
We establish sharp conditions for attaining optimal worst-task scaling despite sparse information gaps.

Consider a fixed orientation sequence
$\varphi:=(\varphi_j)_{j\ge1}
\in\{0,\frac{\pi}{2}\}^{\mathbb N}$:
\begin{itemize}
    \item At $\varphi_j=0$, the two sources align.
    \item At $\varphi_j=\frac{\pi}{2}$, the two sources
    provide complete complementarity.
\end{itemize}
Recall that $m$ denotes the cutoff: we estimate the first $m$ blocks and omit the remaining blocks.

To quantify the sparsity of information gaps, we define:
\begin{itemize}
    \item $\mathcal C:=\{j\ge1:\varphi_j=0\}$ is the set
    of information gaps.

    \item $\mathcal C_m:=\mathcal C\cap\{1,\ldots,m\}$
    contains the information gaps among the first $m$ blocks.

    \item $K_m:=|\mathcal C_m|$ counts these information gaps.

    \item $\alpha_m:=\frac{K_m}{m}$ is the fraction of
    information gaps among the first $m\ge1$ blocks
    and interprets as their sparsity.
\end{itemize}
We set $K_0:=0$ and recall $\delta:=q-p>0$.
Each information gap contributes $\frac{w_j}{b_j}=j^\delta$ to the cumulative estimation difficulty, so $\delta$ measures the severity of information gaps.
Thus,
\begin{align*}
V_{\{A,B\}}(m\mid\varphi)
&=\sum_{\substack{1\le j\le m\\j\notin\mathcal C}}
\frac{2w_j}{w_j+b_j}
+\sum_{j\in\mathcal C_m}\frac{w_j}{b_j}
\annot{By \cref{eqn:mm_cumulative_difficulty}}\\
&\asymp m-K_m+\sum_{j\in\mathcal C_m}j^\delta.
\annot{Since $1\le\frac{2w_j}{w_j+b_j}\le2$}
\end{align*}
We combine this expression with \cref{prp:mm_optimal_scaling_criterion} to obtain a necessary and sufficient condition for the optimal minimax scaling in \cref{thm:mm_sparsity_criterion}.

\begin{theorem}[Optimal Minimax Scaling with Information Gaps]
\label{thm:mm_sparsity_criterion}
For every allocation $\pi$, every $\varphi\in\{0,\frac{\pi}{2}\}^{\mathbb N}$, and a constant $c\in(0,1)$, define the number of information gaps with indices in $(cm,m]$ by
\begin{align}
\Delta_c(m):=K_m-K_{\lfloor cm\rfloor}.
\label{eqn:mm_local_deficiency_count}
\end{align}
Then
\begin{align}
R_{\{A,B\},\pi}^{\mathrm G}(n\mid\varphi)
\asymp n^{-g^\star}
\iff
\Delta_c(m)=O(m^{1-\delta}).
\label{eqn:mm_sharp_sparsity}
\end{align}
\end{theorem}

\begin{proof}
See \cref{apdix:mm_sparsity_criterion} for a detailed proof.
\end{proof}

For aligned or orthogonal blocks, \cref{thm:mm_sparsity_criterion} expresses the cumulative estimation difficulty criterion in \cref{prp:mm_optimal_scaling_criterion} through local gap counts:
\begin{align*}
R_{\{A,B\},\pi}^{\mathrm G}(n\mid\varphi)
\asymp n^{-g^\star}
\iff V_{\{A,B\}}(m\mid\varphi)=O(m)
\iff \Delta_c(m)=O(m^{1-\delta}).
\end{align*}
We obtain three regimes of severity:
\begin{itemize}
    \item \textbf{Mild Gaps ($0<\delta<1$).}
    The optimal minimax scaling holds if and only if
    $\alpha_m=O(m^{-\delta})$.

    \item \textbf{Critical Gaps ($\delta=1$).}
    The optimal minimax scaling holds if and only if
    $\Delta_c(m)=O(1)$:
    a single constant bounds the number of gaps in every interval $(cm,m]$ for all $m\ge1$.

    \item \textbf{Severe Gaps ($\delta>1$).}
    The optimal minimax scaling holds if and only if $\mathcal C$ is finite.
    Since $m^{1-\delta}\to0$, the count condition forces $\Delta_c(m)=0$ for all sufficiently large $m$.
\end{itemize}
Since finite information gaps satisfy $\Delta_c(m)=0$ for all sufficiently large $m$ and therefore preserve optimal minimax scaling for every $\delta>0$, we next study infinitely many information gaps and characterize how their severity and sparsity across blocks affect minimax scaling.

We first study polynomial sparsity in the mild gap regime ($0<\delta<1$), with sparsity $\alpha_m\asymp m^{-\beta}$ for $\beta>0$.
We distinguish two boundary cases:
\begin{itemize}
    \item For $\beta>1$, $K_m\asymp m^{1-\beta}\to0$.
    This $K_m$ doesn't exist since the gap count is impossible to decrease as $m$ grows.

    \item For $\beta=1$, $K_m\asymp1$.
    This $K_m$ is finite and attains the optimal scaling $n^{-g^\star}$ for every $\delta>0$.
\end{itemize}
We therefore focus on $0<\beta<1$ for infinitely many information gaps and characterize their minimax scaling under $0<\delta<1$ in \cref{cor:mm_polynomial_sparsity}.

\begin{corollary}[Minimax Scaling under Polynomial Sparsity for Mild Gaps]
\label{cor:mm_polynomial_sparsity}
For every allocation $\pi$, suppose $\varphi \in\{0,\frac{\pi}{2}\}^{\mathbb N}$, $0<\delta<1$, and $\alpha_m\asymp m^{-\beta}$ for some $0<\beta<1$.
Then
\begin{align}
R_{\{A,B\},\pi}^{\mathrm G}(n\mid\varphi)
\asymp n^{-\frac{p}{p+1+(\delta-\beta)_+}},
\qquad (u)_+:=\max\{u,0\}.
\label{eqn:mm_polynomial_sparsity_rate}
\end{align}
The optimal minimax scaling $n^{-g^\star}$ holds if and only if $\beta\ge\delta$.
\end{corollary}

\begin{proof}
See \cref{apdix:mm_polynomial_sparsity} for a detailed proof.
\end{proof}

\Cref{cor:mm_polynomial_sparsity} makes the optimal scaling condition in the mild gap regime explicit through two cases:
\begin{itemize}
    \item For $\beta\ge\delta$, the sparsity decreases fast enough to satisfy $\alpha_m=O(m^{-\delta})$.
    Thus, $V_{\{A,B\}}(m\mid\varphi)=O(m)$, and we attain the optimal minimax scaling $n^{-g^\star}$.

    \item For $0<\beta<\delta$, the sparsity
    $\alpha_m\asymp m^{-\beta}$ tends to zero but fails to satisfy $\alpha_m=O(m^{-\delta})$.
    The cumulative estimation difficulty grows as $V_{\{A,B\}}(m\mid\varphi)\asymp m^{1+\delta-\beta}$, so the minimax exponent drops to $\frac{p}{p+1+\delta-\beta}<g^\star$.
\end{itemize}
Thus, zero-density information gaps do not guarantee optimal minimax scaling when the severity exponent $\delta$ exceeds the sparsity exponent $\beta$.

We next study infinitely many information gaps in the critical gap regime ($\delta=1$).
To distinguish between optimal minimax scaling and slower scaling, we consider gap indices $j_r=\lceil\exp(r^{\frac{1}{\gamma}})\rceil$  for $\gamma>0$.
This construction gives $K_m\asymp(\log m)^\gamma$ and $\alpha_m\asymp\frac{(\log m)^\gamma}{m}\to0$.
We characterize the resulting minimax scaling in
\cref{cor:mm_logarithmic_sparsity}.

\begin{corollary}[Minimax Scaling under Logarithmic Sparsity for Critical Gaps]
\label{cor:mm_logarithmic_sparsity}
For every allocation $\pi$, suppose $\delta=1$ and
$\varphi\in\{0,\frac{\pi}{2}\}^{\mathbb N}$ has gap set
\begin{align*}
\mathcal C
=\left\{
\left\lceil\exp(r^{\frac{1}{\gamma}})\right\rceil:
r\in\mathbb N
\right\}
\end{align*}
for some $\gamma>0$.
Then
\begin{align}
R_{\{A,B\},\pi}^{\mathrm G}(n\mid\varphi)
\asymp
n^{-g^\star}
(\log n)^{g^\star(\gamma-1)_+},
\label{eqn:mm_logarithmic_sparsity_rate}
\end{align}
where $(x)_+:=\max\{x,0\}$.
The optimal minimax scaling $n^{-g^\star}$ holds
if and only if $0<\gamma\le1$.
\end{corollary}

\begin{proof}
See \cref{apdix:mm_logarithmic_sparsity} for a detailed proof.
\end{proof}

\Cref{cor:mm_logarithmic_sparsity} makes the optimal scaling condition in the critical gap regime explicit through two cases:
\begin{itemize}
    \item For $0<\gamma\le1$, the gap indices grow at least at an exponential rate in $r$, giving $\Delta_c(m)=O(1)$.
    The cumulative estimation difficulty satisfies $V_{\{A,B\}}(m\mid\varphi)\asymp m$, so we attain the optimal $n^{-g^\star}$ scaling despite infinitely many gaps.

    \item For $\gamma>1$, the local gap count satisfies $\Delta_c(m)\asymp(\log m)^{\gamma-1}$, giving $V_{\{A,B\}}(m\mid\varphi)\asymp m(\log m)^{\gamma-1}$.
    The resulting logarithmic factor $(\log n)^{g^\star(\gamma-1)}$ prevents the optimal $n^{-g^\star}$ scaling.
\end{itemize}
Thus, critical gaps preserve the optimal exponent $g^\star$ for every $\gamma>0$, while the optimal scaling $n^{-g^\star}$ holds if and only if $0<\gamma\le1$.

We finally study infinitely many gaps in the severe gap regime ($\delta>1$) in \cref{cor:mm_recurring_deficiencies}.
We show that these gaps prevent optimal scaling, regardless of how fast their sparsity $\alpha_m$ tends to zero.
To characterize this limit, we set a fixed information level $n_jb_j\asymp1$ for the weak direction of each gap.
We thus obtain a sample budget scaling $n_j\asymp1/b_j$ for gap index $j$.

\begin{corollary}[Infinitely Many Severe Gaps Prevent Optimal Minimax Scaling]
\label{cor:mm_recurring_deficiencies}
For every allocation $\pi$, suppose $\varphi \in\{0,\frac{\pi}{2}\}^{\mathbb N}$, $\delta>1$, and $\mathcal C$ is infinite.
For each $j\in\mathcal C$, we need a sample budget scaling $n_j\asymp j^q$ to reach the information level $n_jb_j\asymp1$.
Then, as $j\to\infty$ along $\mathcal C$,
\begin{align}
R_{\{A,B\}, \pi}^{\mathrm G}(n_j\mid\varphi)
\gtrsim n_j^{-\frac{p}{q}}.
\label{eqn:mm_recurring_budget_bound}
\end{align}
Consequently,
\begin{align}
\liminf_{n\to\infty}
\frac{-\log R_{\{A,B\}, \pi}^{\mathrm G}(n\mid\varphi)}{\log n}
\le\frac pq<g^\star.
\label{eqn:mm_recurring_exponent}
\end{align}
So infinitely many severe gaps rule out the optimal minimax scaling, regardless of gap sparsity.
\end{corollary}

\begin{proof}
See \cref{apdix:mm_recurring_deficiencies} for a detailed proof.
\end{proof}

\Cref{cor:mm_recurring_deficiencies} shows that, for $\delta>1$, an infinite set of gaps prevents optimal minimax scaling, regardless of gap sparsity $\alpha_m$.
For each gap index $j$, the budget $n_j\asymp j^q$ gives a minimax lower bound with scaling $n_j^{-\frac{p}{q}}$.
Since $\frac{p}{q}<g^\star$, the worst-task risk exceeds the optimal $n_j^{-g^\star}$ scale by an unbounded factor along these budgets, even after optimizing over all learning algorithms.

Thus, we give a holistic characterization for when sparsity and severity of information gaps preserve or prevent the optimal minimax scaling under \cref{thm:mm_sparsity_criterion}.
We then make this distinction explicit through
\begin{itemize}
    \item \cref{cor:mm_polynomial_sparsity} for $0<\delta<1$,
    \item \cref{cor:mm_logarithmic_sparsity} for $\delta=1$, and

    \item \cref{cor:mm_recurring_deficiencies} for $\delta>1$.
\end{itemize}
We thus draw two insights:
\begin{itemize}
\item Gap severity determines the tolerance of gap counts while retaining the optimal learning.

\item For severe gaps, the optimal minimax rate holds if and only if there are finitely many gaps.
\end{itemize}
These insights clarify when filling information gaps requires new samples rather than better learning algorithms or sample reallocation.

\begin{remark}[Comparison with Prior Work]
\label{rem:minimax_prior_work}
Prior minimax analyses study source coverage under covariate shift \citep{pathak2022new,zhou2025synergistic,zamolodtchikov2026minimax}, known links across source and target functions \citep{xiang2026synergistic}, and information from derivative observations or random linear measurements \citep{hall2007nonparametric,mourtada2022exact,pathak2024noisy}.
Closest to our setting, \citet{wu2026mixtures} characterizes minimax risk under general source covariances and links scaling gains to relative sample growth across sources.
We instead characterize how shared information gaps limit minimax scaling.
We establish sharp conditions on gap sparsity and severity for attaining optimal scaling even under optimal algorithm and allocation.
\end{remark}

\section{Extension: Self-Supervised Binary Next-Symbol Prediction}
\label{sec:selfsupervised}
In this section, we examine whether the gains from source complementarity extend beyond Gaussian regression.
We study binary next-symbol prediction with a nonlinear response.
We show that both Bayes and minimax learning curves retain the same scaling as in Gaussian regression.
Thus, the gains from source complementarity and the limitations from information gaps persist in this self-supervised learning.

\subsection{Self-Supervised Binary Next-Symbol Prediction Model}
\label{sec:binary_model}
We follow the Gaussian learning setup and modify the response model, learned predictor, and evaluation loss as follows:

\begin{itemize}
\item \textbf{Sample Generation.}
Given a context $x$, each source generates a next symbol
$y\in\{0,1\}$ according to
\begin{align}
\Pr_\theta(y=1\mid x)
=p_\theta(x)
:=\sigma(f_\theta(x)),
\qquad
\sigma(u):=\frac{1}{1+e^{-u}}.
\label{eqn:binary_model}
\end{align}
We retain the notation $\mathcal D_n^\pi$ for the resulting sample-pair set.

\item \textbf{Estimator.}
We use $\mathcal D_n^\pi$ to obtain the estimator $\hat\theta$ and construct the learned predictor
\begin{align*}
p_{\hat\theta}(x):=\sigma(f_{\hat\theta}(x)).
\end{align*}

\item \textbf{Evaluation.}
We replace squared prediction error with excess conditional log loss:
\begin{align}
\ell_{\mathrm N}(\hat\theta,\theta) :=
\mathbb E_{x_{\mathrm{test}}}
[D_{\mathrm{KL}}\!\left(
\mathrm{Bernoulli}(p_\theta(x_{\mathrm{test}}))
\,\middle\|\,
\mathrm{Bernoulli}(p_{\hat\theta}(x_{\mathrm{test}}))
\right)].
\label{eqn:binary_loss}
\end{align}
\end{itemize}

We define the source-conditional Bayes risk $B_{\mathcal S,\pi}^{\mathrm N}(n\mid\Phi)$ and source-averaged Bayes risk $\bar B_{\mathcal S,\pi}^{\mathrm N}(n)$ as in \cref{def_bayes_risk}, using the binary sample-pair set $\mathcal D_n^\pi$ and loss $\ell_{\mathrm N}$.
The superscript $\mathrm N$ denotes next-symbol prediction.

\subsection{Bayes and Minimax Learning Curves}
\label{sec:binary_learning_curves}
We first show that Gaussian regression and binary next-symbol prediction have the same Bayes learning-curve scaling.

\begin{proposition}[Bayes Learning-Curve Equivalence]
\label{prp:binary_transfer}
For a source collection $\mathcal S$ with allocation $\pi$,
\begin{align}
B_{\mathcal S,\pi}^{\mathrm N}(n\mid\Phi)
\asymp B_{\mathcal S,\pi}^{\mathrm G}(n\mid\Phi), \qquad \bar B_{\mathcal S,\pi}^{\mathrm N}(n)
\asymp \bar B_{\mathcal S,\pi}^{\mathrm G}(n).
\label{eqn:binary_profile}
\end{align}
\end{proposition}

\begin{proof}
See \cref{apdix:binary_transfer} for a detailed proof.
\end{proof}

\Cref{prp:binary_transfer} shows that binary next-symbol prediction retains the following Gaussian Bayes scaling results and their insights:
\begin{itemize}
    \item The limits of source reallocation
    (\cref{prp:allocation_comparison}).

    \item The source-mixing insights of \cref{ex:two_source,ex:multi_source} on complementarity gains, source-averaged slowdown, and recovery of optimal scaling.

    \item The criterion for optimal source-averaged scaling under arbitrary orientation distributions (\cref{prp:source_averaged_bayes_criterion}) and the scaling under different extents of complementarity (\cref{thm:power_law_lower_tail}).
\end{itemize}

We next compare the two settings under the worst-task learning.
We retain the orientations across blocks $\varphi$
and parameter ball $\Theta_L$ from \cref{sec:minimax_profile}.
We define $R_{\mathcal S,\pi}^{\mathrm N}(n\mid\varphi)$ as in \eqref{eqn:mm_risk}, using $\mathcal D_n^\pi$ from \eqref{eqn:binary_model} and loss $\ell_{\mathrm N}$.
\Cref{prp:minimax_binary} establishes the same minimax scaling for the two settings.

\begin{proposition}[Minimax Learning-Curve Equivalence]
\label{prp:minimax_binary}
For $\mathcal S=\{A,B\}$ with allocation $\pi$,
\begin{align}
R_{\{A,B\},\pi}^{\mathrm N}(n\mid\varphi)
&\asymp R_{\{A,B\},\pi}^{\mathrm G}(n\mid\varphi).
\label{eqn:mm_binary_profile}
\end{align}
\end{proposition}

\begin{proof}
See \cref{apdix:minimax_binary} for a detailed proof.
\end{proof}

\Cref{prp:minimax_binary} shows that binary next-symbol prediction retains the following Gaussian minimax scaling results and their insights:
\begin{itemize}
    \item The characterization through cumulative estimation difficulty and the optimal $n^{-g^\star}$ scaling under complete complementarity (\cref{lem:minimax_gaussian}).

    \item The sharp conditions for optimal minimax scaling in \cref{thm:mm_sparsity_criterion,cor:mm_polynomial_sparsity,cor:mm_logarithmic_sparsity,cor:mm_recurring_deficiencies}, with insights into how gap sparsity and severity affect learning.
\end{itemize}
In self-supervised learning, data provide both the contexts and the prediction targets.
Even under the same next-symbol prediction rule, different context distributions provide different task-relevant information.
We show that the complementarity of task-relevant information across sources also shapes learning-curve scaling in this self-supervised setting.
This suggests selecting or acquiring new data for self-supervised pretraining based on how they provide information complementarity.

\section{Numerical Studies}
\label{sec:experiment}
\makeatletter
\providecommand{\ExperimentStartSpace}{}
\renewcommand{\ExperimentStartSpace}{}
\providecommand{\ExperimentWrapSpace}{}
\renewcommand{\ExperimentWrapSpace}{\Needspace{\WF@size}}
\@ifundefined{ExperimentFigureBottom}{%
  \newdimen\ExperimentFigureBottom
  \newcount\ExperimentFigurePage
  \let\ExperimentOriginalStartWrapping\WF@startwrapping
  \def\WF@startwrapping{%
    \ExperimentOriginalStartWrapping
    \global\ExperimentFigureBottom=\dimexpr\pagetotal+\WF@size\relax
    \global\ExperimentFigurePage=\c@page}%
}{}
\providecommand{\ExperimentWrapEnd}{}
\renewcommand{\ExperimentWrapEnd}{%
  \par\penalty\@M
  \ifnum\ExperimentFigurePage=\c@page
    \begingroup
      \@tempdima=\dimexpr\ExperimentFigureBottom-\pagetotal\relax
      \@tempdimb=\dimexpr\pagegoal-\pagetotal\relax
      \ifdim\@tempdima>\@tempdimb \@tempdima=\@tempdimb\fi
      \ifdim\@tempdima>\z@ \nobreak\vskip\@tempdima\fi
    \endgroup
  \fi
  \WFclear}
\makeatother
\setlength{\intextsep}{0pt}
\titlespacing*{\paragraph}{0pt}{5pt}{0.6em}

This section provides numerical results to support our theory.
We validate our predictions for
\begin{itemize}
    \item (i) mixing gains under identical standalone learning curves
    (\cref{sec:exp_A_fixed}),

    \item (ii) source-averaged learning under random orientations (\cref{sec:exp_A_random,sec:exp_A_tail}), and
    \item (iii) worst-task learning with information gaps (\cref{sec:exp_B_mild,sec:exp_B_critical,sec:exp_B_severe}) using synthetic data.
\end{itemize}

Moreover, we train a linear predictor and a single-head Transformer to test whether source complementarity improves training (\cref{sec:linear_complementarity,sec:transformer_complementarity}).
These results illustrate the gains of source complementarity in model training.
\Cref{app:gaussian-simulation} gives the details for all experiments.

\paragraph{Sample Generation.}
We set $p=2$ and $L=4$ throughout.
For the Bayes experiments, we set $s=2$ and $q=8$.
For the worst-task experiments, we consider $\theta\in\Theta_L$ and set $q=2.75$ for mild gaps, $q=3$ for critical gaps, and $q=8$ for severe gaps.
In both settings, we use uniform allocation $\pi_S=\frac{1}{|\mathcal S|}$ and draw $n\pi_S$ independent inputs $x\sim N(0,\Sigma_S)$ from each source $S$.
We generate responses $y=f_\theta(x)+\epsilon$ using the target in \eqref{eqn:linear_target} and independent noise $\epsilon\sim N(0,1)$.
We detail the sampling procedure for each source design in \cref{app:sim-designs}.

\paragraph{Risk Estimation.}
We evaluate both estimators using the test-weighted prediction error in \eqref{eqn:test_weighted_error}.
\begin{itemize}
    \item \textbf{Bayes Risk.}
    We use importance sampling with the task prior and Gaussian
    likelihood to approximate the posterior mean and its
    posterior expected error:
    \begin{align*}
        \hat\theta
        &=\mathbb E[\theta\mid\mathcal D_n^\pi,\Phi],
        \qquad
        \mathbb E[
        \|\hat\theta-\theta\|_Q^2
        \mid\mathcal D_n^\pi,\Phi].
    \end{align*}
    We test whether this estimator's Bayes risk follows the scaling in \cref{sec:bayes}.
    \Cref{app:sim-dimension,app:sim-statistics,app:sim-bayes} detail block truncation, sufficient-statistic sampling, and Bayes risk estimation.

    \item \textbf{Minimax Risk.} We evaluate an estimator that attains the sharp upper bound of \cref{eqn:mm_risk_profile}.
    Under uniform allocation, set $\bar{\Sigma}_j:=\half (\Sigma_A(j)+\Sigma_B(j))$.
    For a cutoff $m$, we estimate $\theta_j$ by
    \begin{align}
        \hat{\theta}_{j,m}
        &=
        \mathbf{1}_{\{j\le m\}}\bar{\Sigma}_j^{-1}
        \frac{1}{n}
        \sum_{S\in\{A,B\}}
        \sum_{i=1}^{\frac{n}{2}}
        x_{S,i,j}y_{S,i}.
    \label{eqn:cutoff_estimator}
    \end{align}
    We test whether this estimator's worst-task risk follows the minimax scaling in \cref{sec:minimax}.
    \Cref{app:sim-worst} details the cutoff choice and worst-task risk estimation.
\end{itemize}

\paragraph{Learning-Curve Analysis.}
All six Gaussian figures plot mean prediction risk against total sample budget $n$ on log--log axes.
\begin{itemize}
    \item \textbf{Exponent Estimation.}
    Over $10^9\le n\le10^{12}$, we divide observed risk by $(\log n)^h$ when theory predicts $n^{-c}(\log n)^h$ scaling, and estimate $c$ as the negative log--log slope (\cref{app:exponent-estimation}).

    \item \textbf{Uncertainty.}
    We omit $95\%$ confidence intervals for mean risk from the main figures and report their relative half-widths in \cref{app:sim-mc-precision}, alongside truncation and posterior-integration errors for Bayes risk.
\end{itemize}

\newpage
\ExperimentStartSpace
\subsection{Identical Standalone Risk and Different Mixing Gains}
\label{sec:exp_A_fixed}

\paragraph{Objective.}
For sources with identical standalone learning curves, we test whether aligned pairs retain the standalone learning exponent and misaligned pairs attain the optimal learning exponent.

\begin{wrapfigure}{r}{0.5\textwidth}
  \vspace{0pt}
  \centering
  \includegraphics[width=0.5\textwidth]{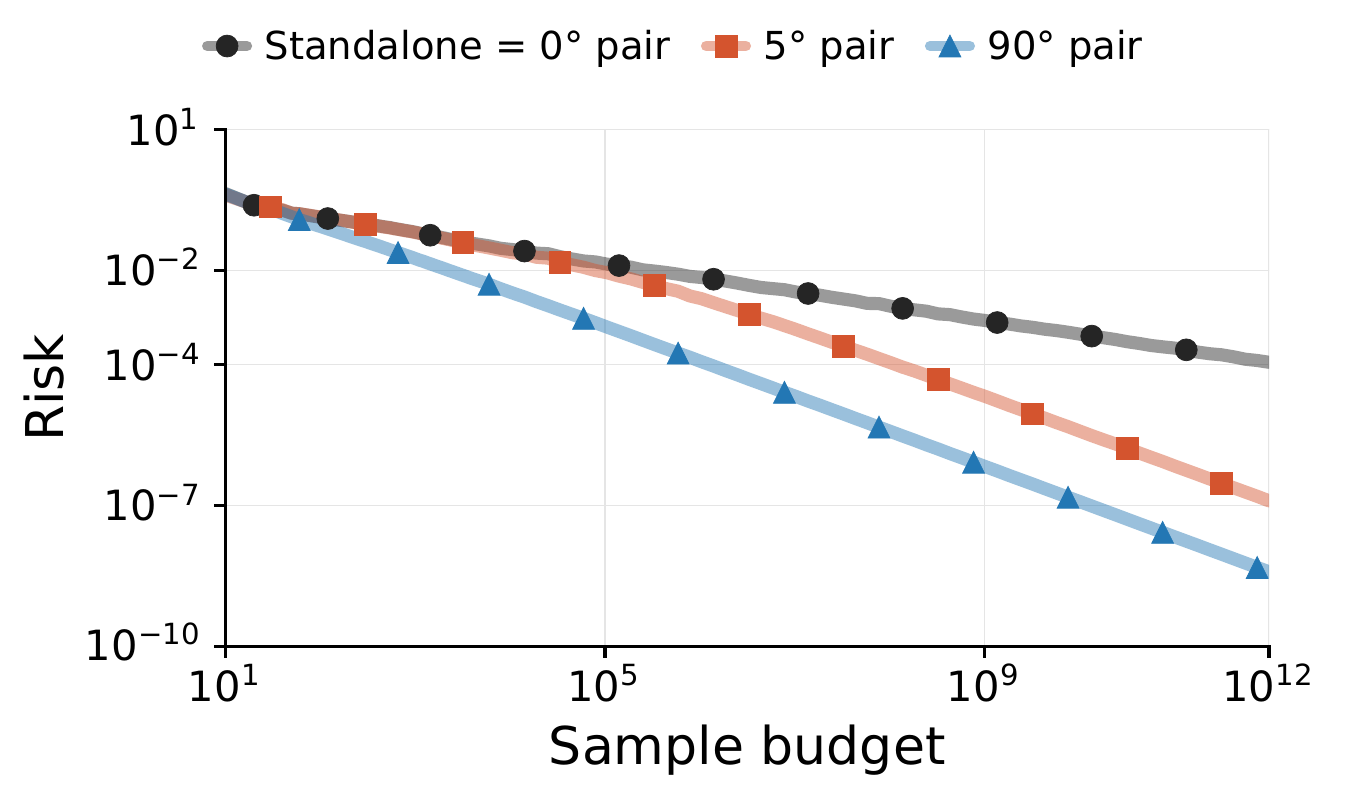}
  \vspace{-2em}
  \caption{\small\textbf{Standalone and Mixed-Source Learning Curves.} We plot Bayes risk against the total sample budget $n$ for one source and for two sources under uniform allocation.
  All sources have identical standalone learning curves.
  At $0^\circ$, mixing follows the standalone curve.
  At $5^\circ$, scaling becomes faster at larger budgets.
  At $90^\circ$, complete complementarity gives the fastest scaling.}
  \label{fig:exp-A-fixed}
\end{wrapfigure}
\ExperimentWrapSpace

\paragraph{Mixing Designs.}
We set the relative angle between $A$ and $B$ to $0^\circ$, $5^\circ$, or $90^\circ$ and compare each pair with $A$ alone at the same total sample budget.
At $0^\circ$, both sources draw from the same distribution.
At $90^\circ$, mixing provides strong information in both directions.
The $5^\circ$ pair tests the transition in \cref{rem:two_source_regimes}: a small misalignment delays the onset of optimal scaling.

\paragraph{Results.}
In \cref{fig:exp-A-fixed}, the aligned pair follows the standalone curve.
The estimated standalone exponent is $0.298$, close to $a=0.30$ in \eqref{eqn:standalone_rate}.
The orthogonal pair gives an exponent of $0.749$, close to $g=0.75$ in \eqref{eqn:bayes_optimal_rate}.
The $5^\circ$ pair follows the standalone trend at small sample budgets and shows faster risk decay as $n$ grows.
These results support the predicted scaling exponents and the transition in \cref{rem:two_source_regimes}.

\ExperimentWrapEnd

\ExperimentStartSpace
\subsection{Fixed and Random Mixing Bayes Learning Curve}
\label{sec:exp_A_random}

\paragraph{Objective.}
We test whether a random pair yields the source-averaged exponent $c_{\mathrm{avg}}<g$ and adding a third independent source restores the optimal exponent $g$ in \cref{ex:two_source,ex:multi_source}.

\begin{wrapfigure}{r}{0.5\textwidth}
  \vspace{0pt}
  \centering
  \includegraphics[width=0.5\textwidth]{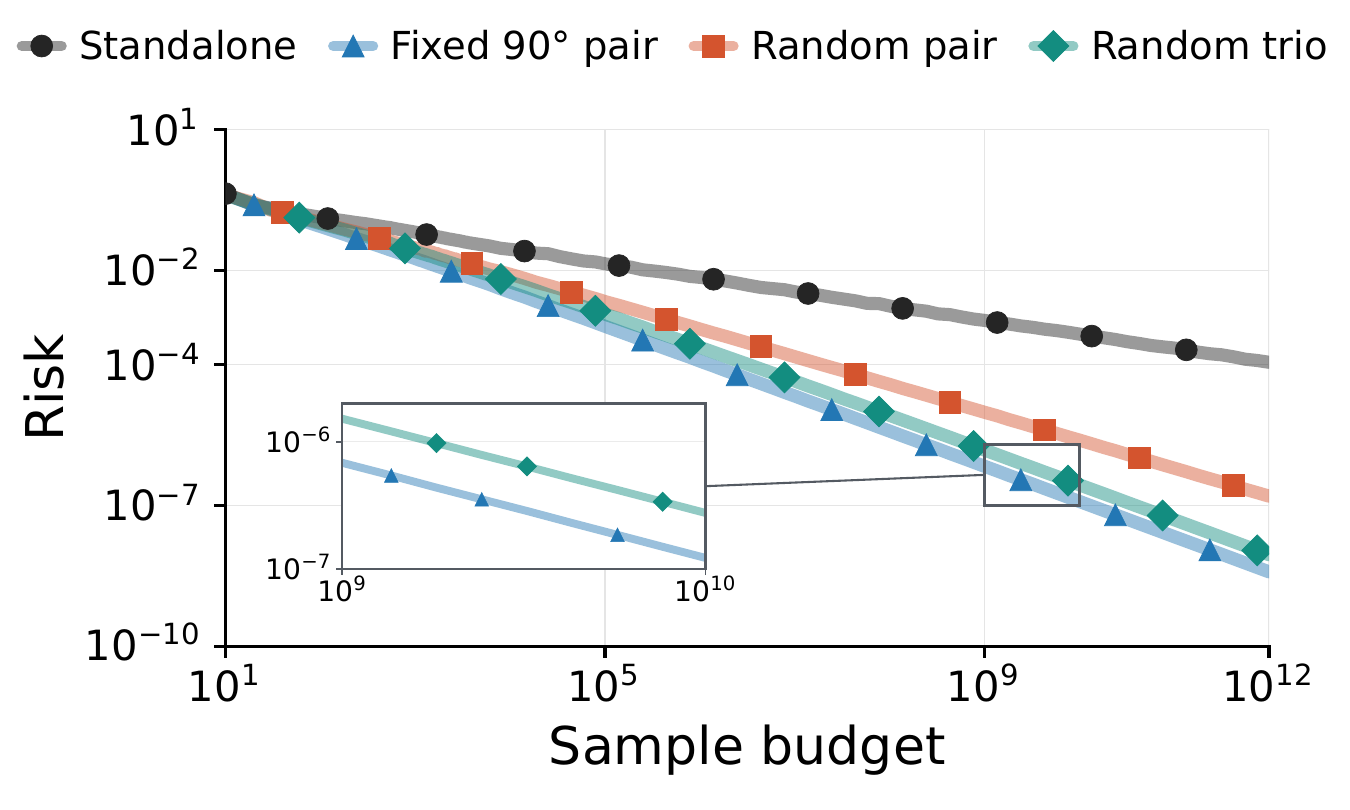}
  \vspace{-2em}
    \caption{\small\textbf{Fixed and Random Mixing Learning Curves.}
    We compare Bayes risk for one source, a fixed orthogonal pair, and random pairs or trios.
    Random pairs show slower source-averaged learning than the orthogonal pair, while a third independent source restores the optimal exponent.}
  \label{fig:exp-A-random}
\end{wrapfigure}
\ExperimentWrapSpace

\paragraph{Mixing Designs.}
We fix source $A$ at $0^\circ$.
For random pairs, we average risk over
$\phi_B\sim\mathrm{Unif}[0^\circ,90^\circ]$.
For random trios, we average risk over independent angles
$\phi_B,\phi_C\sim\mathrm{Unif}[0^\circ,90^\circ]$.
We include $A$ alone and the fixed orthogonal pair $(0^\circ,90^\circ)$ as baselines.

\paragraph{Results.}
In \cref{fig:exp-A-random}, the estimated exponent increases from $0.596$ for random pairs to $0.744$ for random trios, close to the predicted exponents of $0.60$ and $0.75$.
At large sample budgets, random trios and the fixed orthogonal pair have similar slopes, but random trios retain higher risk.
These results support our prediction that adding a third independent source restores the optimal source-averaged exponent $g=0.75$.

\ExperimentWrapEnd

\ExperimentStartSpace
\subsection{Source-Averaged Bayes Learning-Curve Characterization}
\label{sec:exp_A_tail}

\paragraph{Objective.}
We test the three scaling regimes in \cref{thm:power_law_lower_tail} by varying the probability of poor complementarity in a random two-source mixture.

\begin{wrapfigure}{r}{0.5\textwidth}
  \vspace{0pt}
  \centering
  \includegraphics[width=0.5\textwidth]{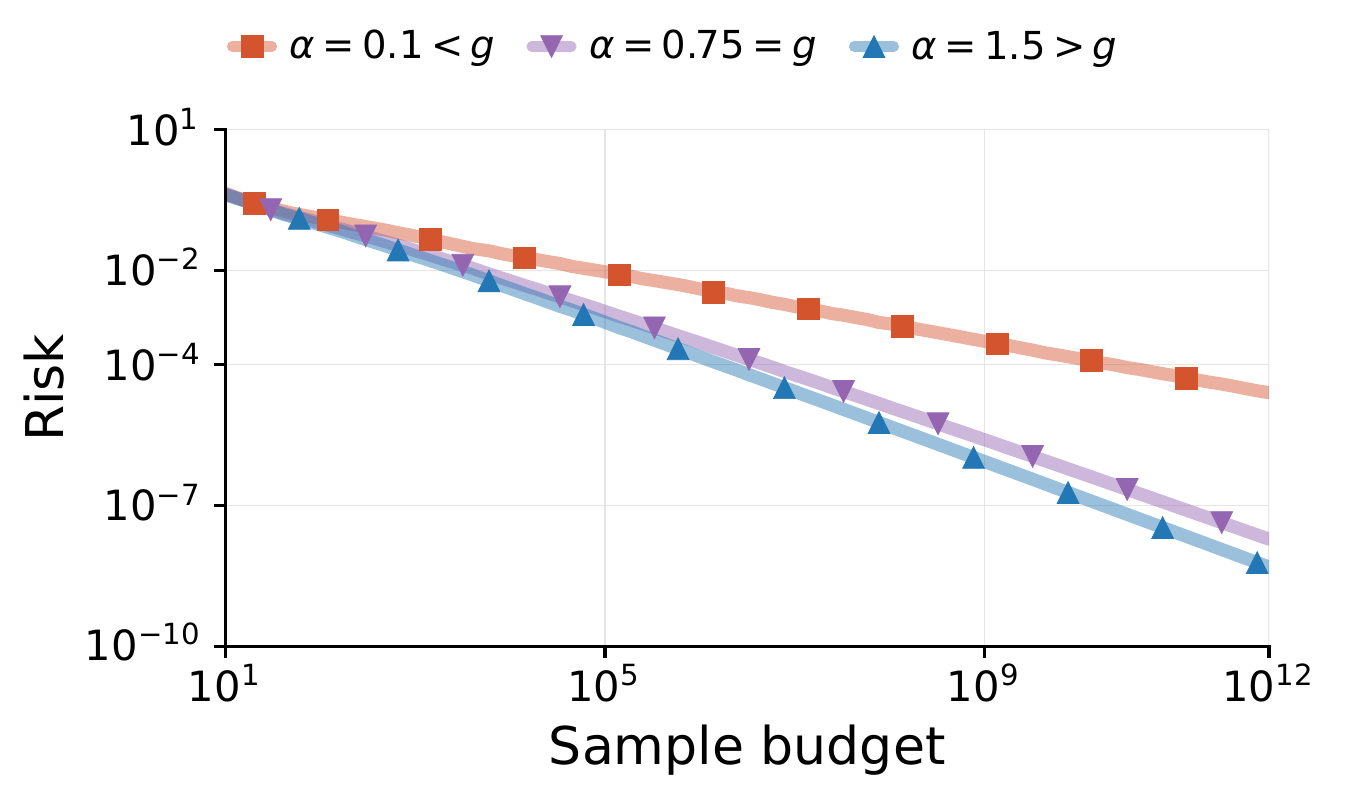}
  \vspace{-2em}
  \caption{\small\textbf{Source-Averaged Bayes Learning-Curve Characterization.}
  We plot source-averaged Bayes risk against the total sample  budget $n$ for two sources under uniform allocation.
  Smaller $\alpha$ increases the probability of near alignment, so $\alpha=0.1$ yields slower risk decay than $\alpha=1.5$.
  At $\alpha=g=0.75$, the observed learning curve is consistent with the predicted $n^{-g}\log n$ scaling.}
  \label{fig:exp-A-tail}
\end{wrapfigure}
\ExperimentWrapSpace

\paragraph{Mixing Designs.}
For a pair under uniform allocation, the complementarity factor in \cref{eqn:mixed_covariance_eigenvalues} is
$Z=\sin^2(\frac{\phi}{2})$, with $Z\asymp\phi^2$ near $\phi=0$.
We fix $A$ at angle $0$ and draw $B$'s angle as
$\phi=\frac{\pi}{2}U^{\frac{1}{2\alpha}}$, where $U\sim\mathrm{Unif}[0,1]$.
This gives $\Pr(Z\le z)\asymp z^\alpha$ as $z\downarrow0$.
We choose $\alpha\in\{0.1,0.75,1.5\}$ to test
$\alpha<g$, $\alpha=g$, and $\alpha>g$, with $g=0.75$.

\paragraph{Results.}
The estimated exponents in \cref{fig:exp-A-tail} support the three scaling regimes in \eqref{eqn:source_average_tail}.
At $\alpha=0.1<g$, we obtain an exponent of $0.364$, close to the predicted $0.36$.
At $\alpha=g=0.75$, theory predicts $n^{-g}\log n$ scaling.
After dividing the risk by $\log n$, we obtain an exponent of $0.748$, close to $g$.
At $\alpha=1.5>g$, the curve gives an exponent of $0.749$, consistent with the optimal $n^{-g}$ scaling.

\ExperimentWrapEnd

\ExperimentStartSpace
\subsection{Minimax Scaling under Mild Information Gaps}
\label{sec:exp_B_mild}

\paragraph{Objective.}
We vary the sparsity of mild information gaps to test when mixing attains the optimal minimax scaling, as \cref{cor:mm_polynomial_sparsity} predicts.

\begin{wrapfigure}{r}{0.5\textwidth}
  \vspace{0pt}
  \centering
  \includegraphics[width=0.5\textwidth]{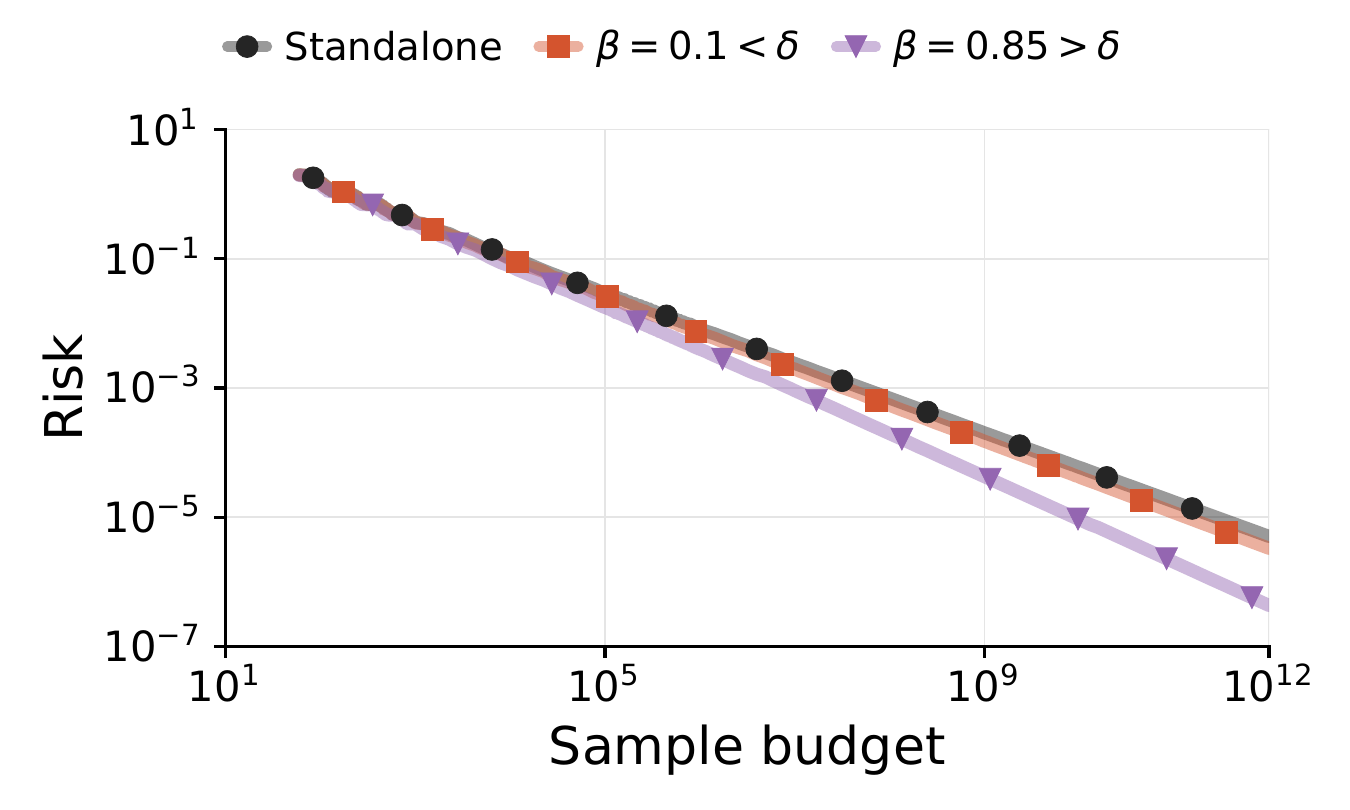}
  \vspace{-2em}
  \caption{\small\textbf{Mild Information Gaps.}
  We plot the worst-task learning curves of the estimator in \eqref{eqn:cutoff_estimator} for mild information gaps with $\delta=0.75$.
  Sparser gaps ($\beta=0.85$, purple) give an exponent close to the optimal $\frac{2}{3}$, while denser gaps
  ($\beta=0.1$, orange) yield a smaller exponent.}
  \label{fig:exp-B-mild}
\end{wrapfigure}
\ExperimentWrapSpace

\paragraph{Gap Designs.}
We fix $p=2$ and $q=2.75$, giving gap severity $\delta=q-p=0.75$.
We place gaps at block indices $j_r=\lceil r^{\frac{1}{1-\beta}}\rceil$ for $r=2,3,\ldots$.
We compare two designs across the sparsity threshold: denser gaps with $\beta=0.1<\delta$ and sparser gaps with $\beta=0.85>\delta$.

\paragraph{Results.}
In \cref{fig:exp-B-mild}, the estimated standalone exponent is $0.535$, close to the predicted $\frac{p}{q+1}=\frac{8}{15}$.
For $\beta=0.1<\delta$, the estimated exponent $0.553$ is close to the prediction $\frac{2}{3+\delta-\beta}\approx0.548$ in \eqref{eqn:mm_polynomial_sparsity_rate}.
For $\beta=0.85>\delta$, the estimated exponent $0.663$ is close to the optimal $\frac{2}{3}$.
The sparsity of gaps tends to zero in both designs, but only the sparser design attains the optimal minimax exponent.

\ExperimentWrapEnd

\ExperimentStartSpace
\subsection{Minimax Scaling under Critical Information Gaps}
\label{sec:exp_B_critical}

\paragraph{Objective.}
We vary the sparsity of critical information gaps to test when mixing incurs a logarithmic penalty while preserving the optimal minimax exponent, as \cref{cor:mm_logarithmic_sparsity} predicts.

\begin{wrapfigure}{r}{0.5\textwidth}
  \vspace{0pt}
  \centering
  \includegraphics[width=0.5\textwidth]{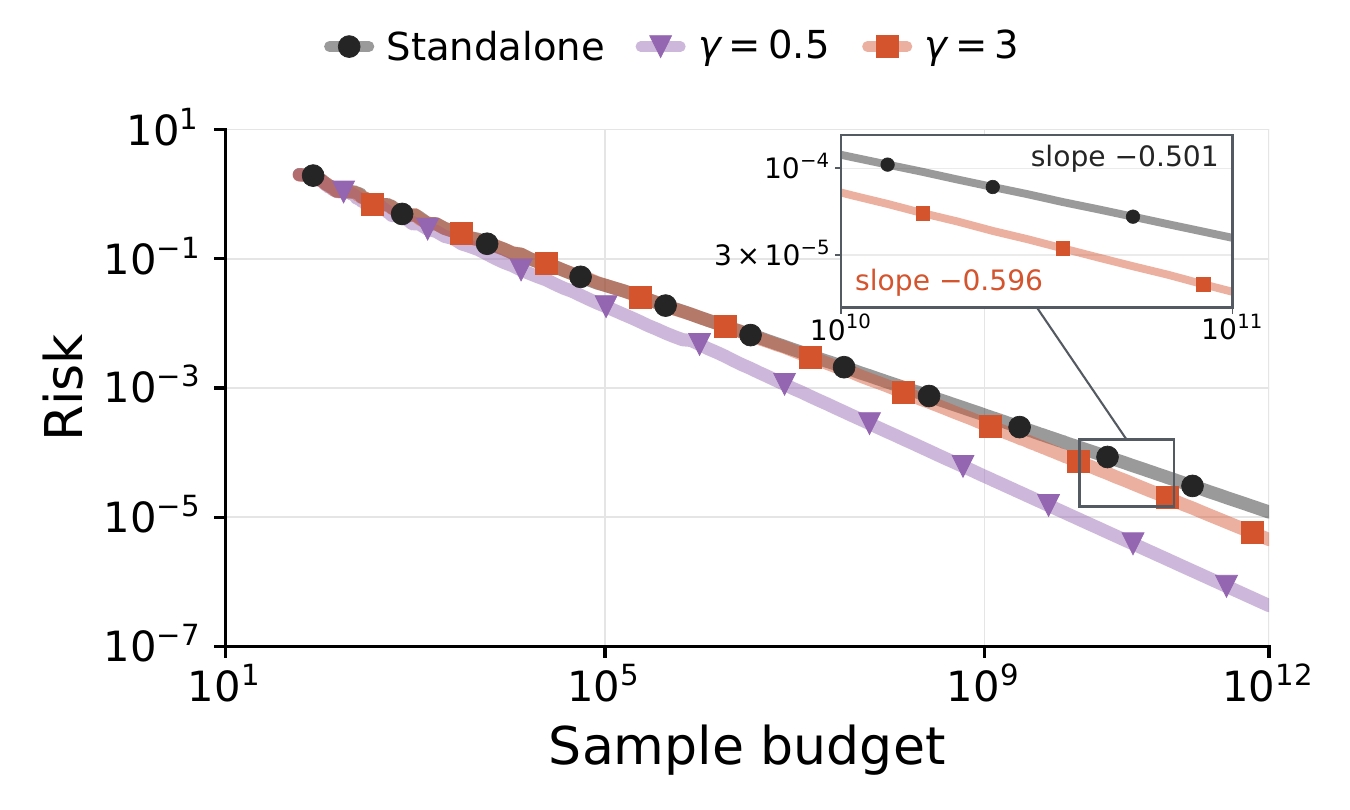}
  \vspace{-2em}
  \caption{\small\textbf{Critical Information Gaps.}
We plot the worst-task learning curves of the estimator in \eqref{eqn:cutoff_estimator} for critical information gaps with $\delta=1$.
Denser gaps ($\gamma=3$, orange) yield higher risk than sparser gaps ($\gamma=0.5$, purple), consistent with the predicted logarithmic factor $(\log n)^{\frac{4}{3}}$ for $\gamma=3$.}
  \label{fig:exp-B-critical}
\end{wrapfigure}
\ExperimentWrapSpace

\paragraph{Gap Designs.}
We fix $p=2$ and $q=3$, giving $\delta=q-p=1$.
We place gaps at the block indices $j_r=\lceil\exp(r^{\frac{1}{\gamma}})\rceil$ for $r=1,2,\ldots$.
We compare a sparser design with $\gamma=0.5$ and a denser design with $\gamma=3$.

\paragraph{Results.}
In \cref{fig:exp-B-critical}, the estimated standalone exponent is $0.501$, close to the predicted $\frac{p}{q+1}=\frac{1}{2}$.
For $\gamma=0.5$, the estimated exponent $0.668$ is close to the optimal $\frac{2}{3}$.
At large sample budgets, the denser design with $\gamma=3$ has higher risk than the sparser design.
After dividing its risk by $(\log n)^{\frac{4}{3}}$, we obtain an exponent of $0.652$, close to the optimal $\frac{2}{3}$.
Both designs retain the optimal exponent, but only the sparser design attains optimal scaling $n^{-\frac{2}{3}}$.

\ExperimentWrapEnd

\ExperimentStartSpace
\subsection{Minimax Scaling under Severe Information Gaps}
\label{sec:exp_B_severe}

\paragraph{Objective.}
We vary the sparsity of severe information gaps to test the limits of worst-task learning, as \cref{cor:mm_recurring_deficiencies} predicts.

\begin{wrapfigure}{r}{0.5\textwidth}
  \vspace{0pt}
  \centering
  \includegraphics[width=0.5\textwidth]{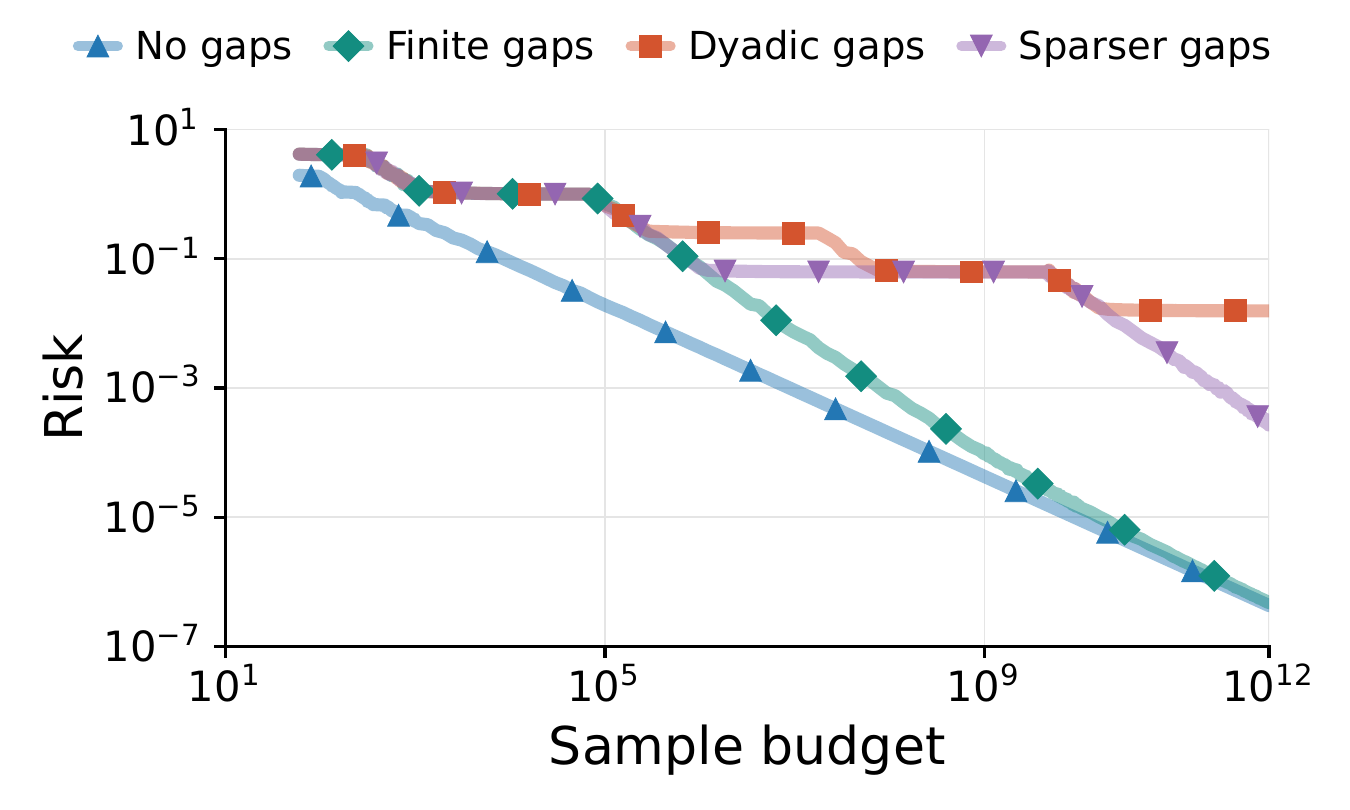}
  \vspace{-2em}
  \caption{\small\textbf{Severe Information Gaps.}
  We plot the worst-task learning curves of the estimator
  in \eqref{eqn:cutoff_estimator} for severe information gaps with $\delta=6$ under uniform allocation.
  The sparsity of gaps tends to zero in all four designs.
  For finite gaps, the risk curve approaches  the no-gap baseline at large sample budgets.
  Gaps at $2^r$ slow risk decay, while gaps at $2^{2^r}$  produce longer plateaus between drops in risk.}
  \label{fig:exp-B-severe}
\end{wrapfigure}
\ExperimentWrapSpace

\paragraph{Gap Designs.}
We set $\delta=q-p=6$ and compare four gap designs: no gaps, finite gaps, gaps at $2^r$ for $r=1,2,\ldots$, and gaps at $2^{2^r}$ for $r=0,1,\ldots$.
The sparsity of gaps tends to zero in all four designs.
The finite-gap design tests whether the risk recovers the no-gap scaling at large sample budgets.
For infinite-gap designs, $2^{2^r}$ is sparser than $2^r$

\paragraph{Results.}
In \cref{fig:exp-B-severe}, the no-gap curve has an estimated exponent of $0.667$, close to the optimal $\frac{2}{3}$.
For finite gaps, the curve approaches the no-gap baseline at large sample budgets.
Gaps at $2^r$ give an estimated exponent of $0.253$, close to the predicted $\frac{1}{4}$.
Gaps at $2^{2^r}$ produce longer risk plateaus.
For both infinite gap sets, the lower bound in \eqref{eqn:mm_recurring_budget_bound} rules out the optimal minimax scaling $n^{-\frac{2}{3}}$ despite zero gap density.

\ExperimentWrapEnd

\subsection{Source Complementarity in Training a Linear Model}
\label{sec:linear_complementarity}

\paragraph{Objective.}
We test whether the learning curves of a linear learner follow the trends from our Bayes theory and the posterior-mean experiments in \cref{fig:exp-A-fixed,fig:exp-A-random,fig:exp-A-tail}.

\paragraph{Sample Generation.}
We follow the sample-generation model of the Bayes experiments, draw tasks from the prior in \eqref{eqn:task_prior}, and use uniform allocation across sources.

\paragraph{Model Architecture.}
We use the affine predictor $\hat f(x)=b+\sum_{j=1}^{J}\beta_j^\top x_j$ and estimate its parameters by ridge regression.
\Cref{app:sim-linear} details the experimental procedure.

\paragraph{Risk Estimation.}
For ridge regression, we estimate test MSE by averaging
$(\hat f(x)-f_\theta(x))^2$ over test inputs and tasks,
including the fitted intercept in $\hat f$.
We estimate $95\%$ confidence intervals for the mean test MSE.
We compare the scaling exponents of the ridge and numerical Bayes curves in \cref{tab:linear-exponents}. \Cref{app:sim-linear} details the evaluation procedure.

\begin{figure*}[htbp]
    \centering
    \vspace{0.5cm}
    \includegraphics[width=\linewidth]{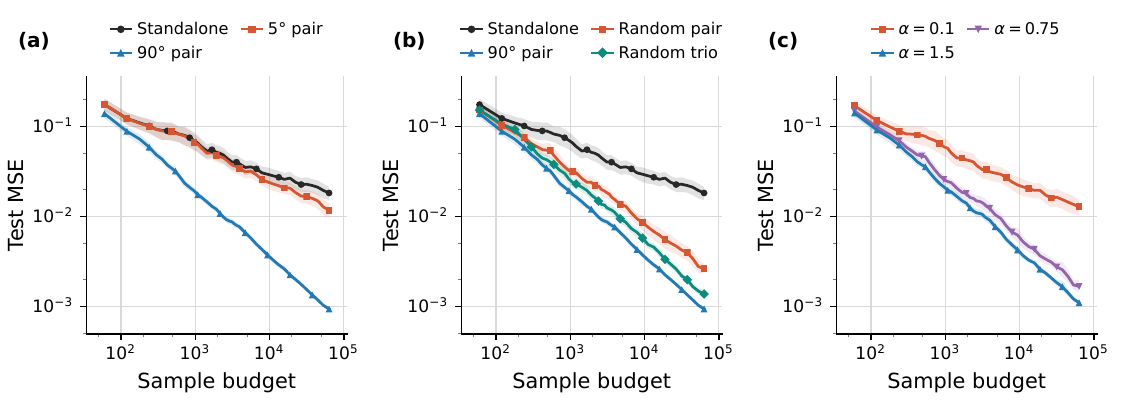}
    \caption{\textbf{Source Complementarity in Training a Linear Model.}
    We plot mean test MSE for ridge regression.
    (a) Standalone training and fixed pairs at $5^\circ$ and $90^\circ$.
    (b) Standalone training, the orthogonal pair, random pairs, and random trios.
    (c) Random pairs with different $\alpha$.
    Smaller $\alpha$ increases the probability of near alignment.
    All mixtures use uniform allocation.
    Shading shows $95\%$ confidence intervals for mean test MSE.}
    \label{fig:linear-source-mixing}
    \vspace{0.5cm}
\end{figure*}

\paragraph{Results.}
The trained linear model follows the main trends of the Bayes scaling and numerical Bayes experiments:
\begin{itemize}
    \item \textbf{Standalone and Fixed-Pair Training.}
    In \cref{fig:linear-source-mixing} (a), the orthogonal pair gives an estimated exponent of $0.740$, close to the predicted $0.750$ in \eqref{eqn:bayes_optimal_rate}.
    The $5^\circ$ pair gives a smaller exponent of $0.362$.
    A separate experiment with growing block counts over $10^9\le n\le10^{12}$ gives $0.747$ for ridge and $0.742$ for numerical Bayes, supporting the predicted transition to optimal scaling (\cref{rem:two_source_regimes,fig:linear-five-degree}).

    \item \textbf{Fixed and Random Source Mixing.} Theory predicts that adding a third independent uniform source raises the source-averaged exponent from $0.600$ to $0.750$ (\cref{ex:two_source,ex:multi_source}).
    In panel~(b), the estimated ridge exponent increases from $0.612$ to $0.772$, close to this prediction. The numerical Bayes exponent follows the same trend, increasing from $0.576$ to $0.679$ over this budget range.
    Both estimators thus show the predicted exponent gain from source acquisition.

    \item \textbf{Effect of Near Alignment on Ridge Learning Curves.}
    In panel~(c), increasing $\alpha$ from $0.1$ to $1.5$ reduces the probability of near alignment and raises the estimated exponent from $0.304$ to $0.707$.
    At $\alpha=0.75$, dividing the risk by $\log n$ gives estimated exponents of $0.774$ for ridge and $0.751$ for numerical Bayes, close to the predicted
    $0.750$ (\cref{thm:power_law_lower_tail}).
\end{itemize}
Together, these results show that the gains from source complementarity extend from Bayes learning limits to linear model training.

\subsection{Source Complementarity in Training a Single-Head Transformer}
\label{sec:transformer_complementarity}

\paragraph{Objective.}
We test whether complementary sources also lower test MSE when training a nonlinear single-head Transformer.

\paragraph{Sample Generation.}
We reuse the tasks, source designs, training samples, and test inputs from \cref{sec:linear_complementarity}.
All mixtures use uniform allocation.

\paragraph{Model Architecture.}
We map each input block to a token and use a learned query $u$ to combine the tokens through a single attention head:
\begin{align*}
    h_j = E x_j+e+r_j,
    \quad
    z_j = \frac{u^\top K h_j}{\sqrt{d}}, \quad
    a_j(x) = \frac{\exp(z_j)}
    {\sum_{\ell=1}^{J}\exp(z_\ell)},
    \quad
    \hat f(x) = b+v^\top\sum_{j=1}^{J}a_j(x)Vh_j.
\end{align*}
Here $r_j$ encodes block position.
The matrices $K,V$ define the key and value maps.
We train the model with AdamW.
\Cref{tab:transformer_settings} gives the training settings.

\paragraph{Risk Estimation.}
We evaluate the Transformer on the same test inputs as ridge regression
and average $(\hat f(x)-f_\theta(x))^2$ over test inputs and tasks.
We follow \cref{sec:linear_complementarity} to estimate $95\%$ confidence intervals for mean test MSE.

\begin{figure}[htbp]
    \centering
    \vspace{0.5cm}
    \includegraphics[width=\linewidth]{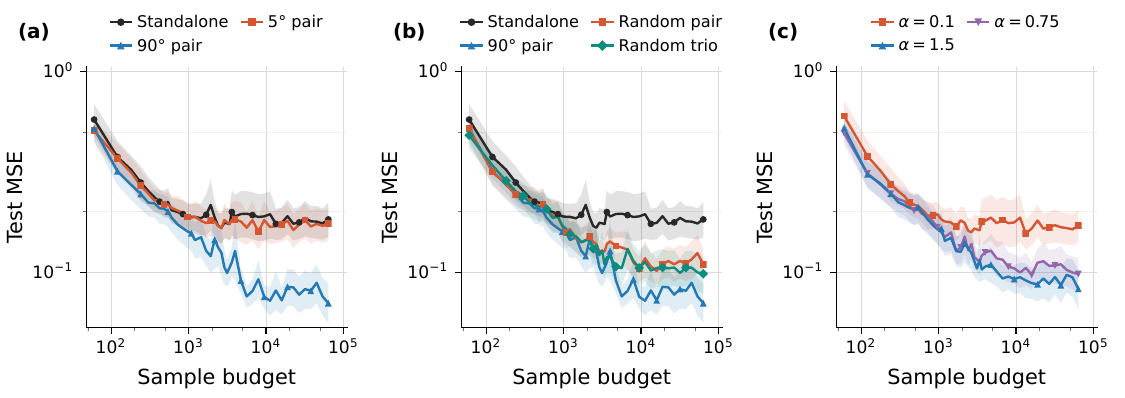}
    \caption{\textbf{Source Complementarity in Training a Single-Head Transformer.}
    We plot mean test MSE for a single-head transformer,
    (a) Standalone training and fixed pairs at $5^\circ$ and $90^\circ$.
    (b) Standalone training, the orthogonal pair, random pairs, and random trios.
    (c) Random pairs with different $\alpha$.
    Smaller $\alpha$ increases the probability of near alignment.
    All mixtures use uniform allocation.
    Shading shows $95\%$ confidence intervals for mean test MSE.}
    \label{fig:transformer-source-mixing}
    \vspace{0.5cm}
\end{figure}

\paragraph{Results.}
At the largest sample budget, the fixed orthogonal pair achieves the lowest mean test MSE among the tested designs.
\begin{itemize}
    \item \textbf{Standalone and Fixed-Pair Training.}
    In \cref{fig:transformer-source-mixing} (a), the orthogonal pair lowers mean test MSE relative to standalone training, while the $5^\circ$ pair shows little change.
    This pattern agrees with the predicted gains from complete complementarity.

    \item \textbf{Fixed and Random Source Mixing.}
    In panel~(b), the fixed orthogonal pair achieves lower mean test MSE than the random pair and trio.
    The random trio has lower mean test MSE than the random pair, consistent in direction with the predicted gain from independent source acquisition (\cref{ex:two_source,ex:multi_source}).

    \item \textbf{Effect of Near Alignment on Transformer Test MSE.}
    In panel~(c), smaller $\alpha$ increases the probability of near alignment and gives higher mean test MSE.
    This pattern agrees with the prediction that more likely poor complementarity slow source-averaged learning (\cref{thm:power_law_lower_tail}).
\end{itemize}
Together, these results show qualitative agreement with our theory when training a nonlinear single-head Transformer.

\section{Discussion and Conclusion}
\label{sec:discussion}
We study when mixing data sources saves sample budget from task-averaged to worst-task learning.
\begin{quote}
    With a fixed sample budget, what makes a new data source worth acquiring?
\end{quote}

We study this question in Gaussian linear regression, where we can vary source complementarity without changing the standalone learning curves.
A few insights are in order:
\begin{enumerate}
    \item \label{ins:mix-complementarity}
    Standalone learning curves do not determine mixing gains (\cref{sec:bayes}).
    In our example, mixing gives no gain if the two sources share the same gaps.
    If they fill each other's gaps, mixing attains the optimal Bayes rate (\cref{ex:two_source}).

    \item \label{ins:mix-reallocation}
    Can we make up for poor complementarity by reallocating samples?
    No.
    Reallocation can lower the risk at a given budget.
    But for a fixed set of sources, even the best allocation gives the same Bayes rate as uniform allocation (\cref{prp:allocation_comparison}).

    \item \label{ins:mix-acquisition}
    Can we attain the optimal rate by adding sources without knowing which ones complement each other?
    Yes.
    In our example, almost every randomly drawn pair does, yet the risk averaged over pairs decays more slowly.
    A third independent source makes poor complementarity rare enough to recover the optimal rate (\cref{ex:multi_source,thm:power_law_lower_tail}).

    \item \label{ins:mix-objective}
    Even after we fix the sources, Bayes risk still averages over tasks.
    Do the hardest tasks require complete complementarity?
    No.
    The optimal minimax rate can hold even with infinitely many shared information gaps.
    We characterize exactly how sparse these gaps must be for each level of severity (\cref{thm:mm_sparsity_criterion}).
    For severe gaps, the rate holds if and only if there are finitely many.
    A vanishing fraction alone does not suffice (\cref{cor:mm_recurring_deficiencies}).
\end{enumerate}
Additionally, we obtain the same Bayes and minimax rates for self-supervised binary next-symbol prediction (\cref{sec:selfsupervised}).
Our numerical experiments and ridge regression results support the predicted scaling trends.
Moreover, nonlinear Transformer experiments exhibit similar trend of qualitative complementarity gains (\cref{sec:experiment}).

\paragraph{Practical Implications.}
How do these 4 insights guide data mixing under a fixed sample budget?
We materialize them through 2 scenarios - pretraining a large language model (LLM) on scientific papers and a virtual cell foundation model on single-cell gene expression profiles:
\begin{itemize}
    \item[\ref{ins:mix-complementarity}.] \textbf{Evaluate New Sources through Their Complementarity.}
    Given two textbooks with similar standalone learning curves, we would favor the one that fills in the missing steps in the papers' derivations.
    Given two studies of the same cell types, we would favor the one that covers states rarely seen in our data.

    \item[\ref{ins:mix-reallocation}.] \textbf{Distinguish Reallocation from Source Acquisition.}
    Before adding a textbook or a new study, we would try sampling more from papers with detailed derivations or studies covering the underrepresented states.
    At the same budget, can the new mixture improve on the best reallocation we find?

    \item[\ref{ins:mix-acquisition}.] \textbf{Use Source Information to Guide Acquisition.}
    We can look for the missing steps in sample chapters and the underrepresented states in cell annotations.
    Without this information, we would try spreading the same budget across books by different authors or studies from different labs.
    Over repeated draws, how often does the validation loss exceed our target and by how much?

    \item[\ref{ins:mix-objective}.] \textbf{Fill Information Gaps According to the Learning Objective.}
    We would compare next-token loss across subjects or gene expression prediction error across cell states.
    A source that helps only the hardest subject or cell state may barely change the average loss.
    Yet it may be our first choice for reducing worst-case loss.
\end{itemize}

\paragraph{Limitations.}
Our work has two main limitations.
First, our theory assumes Gaussian inputs, prescribed source covariances, and linear targets or logits.
Extending these results to learned representations requires understanding how training alters task-relevant source information.
Second, our experiments rely on synthetic data and evaluate nonlinear training through a single-head Transformer.
While these Transformer experiments support qualitative complementarity gains, they do not establish exact asymptotic superscaling.
We leave extensions to broader source distributions and validation on deeper models, nonlinear targets, and real scientific datasets to future work.

\section*{AI Usage Disclosure}
We use large language models (LLMs) to improve the clarity, grammar, and conciseness of the manuscript, and exhaust relevant prior work.
We also use LLMs (Astra 6) to help conduct the experiments in \cref{sec:experiment}.
All technical content, proofs, and results are original contributions by the authors.
The authors take full responsibility for the paper's content and conclusions.

\newpage
\appendix
\label{sec:append}
\part*{Appendix}
{
\setlength{\parskip}{0pt}
\startcontents[sections]
\printcontents[sections]{ }{1}{}
}

\begingroup
\setlength{\jot}{9pt}
\setlength{\abovedisplayskip}{14pt plus 3pt minus 2pt}
\setlength{\belowdisplayskip}{14pt plus 3pt minus 2pt}
\setlength{\abovedisplayshortskip}{10pt plus 2pt minus 2pt}
\setlength{\belowdisplayshortskip}{10pt plus 2pt minus 2pt}

\clearpage

\section{Proofs of Main Text}
\label{sec:proofs}

For a fixed positive allocation $\pi$ on a finite nonempty source collection $\mathcal S$, let $\mathcal D^\pi_n$ denote the sample-pair set with $n\pi_S\in\mathbb N$ pairs from each source $S$.
We write $\mathcal D^{\mathrm{uniform}}_n$ for the case $\pi_S=\frac{1}{|\mathcal S|}$.
The asymptotic scaling constants in $\lesssim$, $\gtrsim$, and $\asymp$ are independent of the asymptotic variable, and we omit subscripts for all fixed parameters, including $p,q,s,L,|\mathcal S|$, and $\pi$.
We also suppress dependence on the fixed angle $\phi$ or orientations $\Phi$ in conditional Bayes bounds, the block orientation sequence $\varphi=(\varphi_j)_{j\ge1}$ in minimax bounds, and the distribution of $\Phi$ in source-averaged Bayes bounds.
Before averaging a conditional bound, we specify that its scaling constants are uniform over orientations so that they still hold under expectation.

\subsection{Proof of \texorpdfstring{\cref{lem:identical_standalone}}{Identical Standalone Bayes Learning Curve}}
\label{apdix:standalone_equality}
\vspace{0.3cm}
\begin{proof}
For a source $S$ with orientation $\phi$ and a budget $n\ge1$, we distinguish the $n$-pair source-$A$ data $\mathcal D_A$ from the source-$S$ data $\mathcal D_S$.
For a fixed task $\theta$, we rotate the inputs and keep the responses:
\begin{align*}
& ~ x_{S,t}:=\underline R_\phi x_{A,t}, \quad y_t=\langle\theta,x_{A,t}\rangle_{\mathcal H}+\varepsilon_t =\langle\underline R_\phi\theta,x_{S,t}\rangle_{\mathcal H}+\varepsilon_t,\\
& ~ \mathcal D_A:=\{(x_{A,t},y_t):1\le t\le n\}, \quad \mathcal D_S:=\{(x_{S,t},y_t):1\le t\le n\} =\underline R_\phi\mathcal D_A.
\end{align*}
Rotating the inputs in $\mathcal D_A$ gives the source-$S$ data distribution for task $\underline R_\phi\theta$.
Applying $\underline R_\phi^\top$ to the rotated inputs recovers $\mathcal D_A$.

We set $\theta':=\underline R_\phi\theta$ and write $\Pi_\phi$ for the distribution of $\theta'$ when $\theta\sim\Pi$.
The rotational symmetry of the prior gives $\Pi_\phi=\Pi$.
For any source-$A$ algorithm, we define
\begin{align}
\mathrm{Alg}_S(\mathcal D_S):=\underline R_\phi\mathrm{Alg}_A (\underline R_\phi^\top\mathcal D_S).\label{eqn:rotated_algorithm}
\end{align}
Each source-$S$ algorithm induces a source-$A$ algorithm via $\mathrm{Alg}_A(\mathcal D_A) =\underline R_\phi^\top\mathrm{Alg}_S (\underline R_\phi\mathcal D_A)$.
We now separate data rotation, parameter substitution, and prior symmetry:
\begin{align*}
B_{\{A\}}^{\mathrm G}(n\mid0)
&=\inf_{\mathrm{Alg}_A} \mathbb E_{\theta\sim\Pi} \Bigl[\mathbb E_{\mathcal D_A\mid\theta,0} \left[\|\mathrm{Alg}_A(\mathcal D_A)-\theta\|_Q^2\right]\Bigr]\\
&=\inf_{\mathrm{Alg}_A} \mathbb E_{\theta\sim\Pi} \Bigl[\mathbb E_{\mathcal D_A\mid\theta,0} \left[\|\mathrm{Alg}_A(\mathcal D_A)-\theta \|_{\underline R_\phi^\top Q\underline R_\phi}^2\right]\Bigr] \annot{By $\underline R_\phi^\top Q\underline R_\phi=Q$}\\
&=\inf_{\mathrm{Alg}_A} \mathbb E_{\theta\sim\Pi} \Bigl[\mathbb E_{\mathcal D_A\mid\theta,0} \left[\|\underline R_\phi\mathrm{Alg}_A(\mathcal D_A) -\underline R_\phi\theta\|_Q^2\right]\Bigr]\\
&=\inf_{\mathrm{Alg}_A} \mathbb E_{\theta\sim\Pi} \Bigl[\mathbb E_{\mathcal D_S\mid\underline R_\phi\theta,\phi} \left[\|\underline R_\phi\mathrm{Alg}_A(\underline R_\phi^\top\mathcal D_S) -\underline R_\phi\theta\|_Q^2\right]\Bigr]
\annot{By $\mathcal D_S=\underline R_\phi\mathcal D_A$}\\
&=\inf_{\mathrm{Alg}_A} \mathbb E_{\theta'\sim\Pi} \Bigl[\mathbb E_{\mathcal D_S\mid\theta',\phi} \left[\|\underline R_\phi\mathrm{Alg}_A(\underline R_\phi^\top\mathcal D_S) -\theta'\|_Q^2\right]\Bigr]
\annot{By $\theta'=\underline R_\phi\theta$ and $\Pi_\phi=\Pi$}\\
&=\inf_{\mathrm{Alg}_S} \mathbb E_{\theta'\sim\Pi} \Bigl[\mathbb E_{\mathcal D_S\mid\theta',\phi} \left[\|\mathrm{Alg}_S(\mathcal D_S)-\theta'\|_Q^2\right]\Bigr]
\annot{By \eqref{eqn:rotated_algorithm}}\\
&=B_{\{S\}}^{\mathrm G}(n\mid\phi).
\end{align*}
This completes the proof.
\end{proof}

\subsection{Proof of \texorpdfstring{\cref{lem:gaussian_profile}}{Source-Conditional Bayes Learning-Curve Characterization}}
\label{apdix:gaussian_profile}
\vspace{0.3cm}
\begin{proof}
For a source collection $\mathcal S$ with orientations $\Phi$, an allocation $\pi$, and a budget $n\ge1$, we condition all expectations on $\Phi$, and unsubscripted expectations average over $\theta\sim\Pi$ and $\mathcal D^\pi_n\mid\theta,\Phi$.

\paragraph{Spectral Decomposition.}
For $S\in\mathcal S$ and $1\le t\le n\pi_S$,
\begin{align*}
& ~ x_{S,t}\sim N(0,\Sigma_S(\Phi)), \quad y_{S,t}=\langle\theta,x_{S,t}\rangle_{\mathcal H}+\varepsilon_{S,t}, \quad  \varepsilon_{S,t}\sim N(0,1),\\
& ~ \mathcal D^\pi_n =\{(x_{S,t},y_{S,t}):S\in\mathcal S,\ 1\le t\le n\pi_S\}.
\end{align*}
The inputs and noise variables form an independent collection, independent of $\theta$.
The mixed covariance in block $j$ is
\begin{align*}
\sum_{S\in\mathcal S}\pi_S\Sigma_S(j;\Phi)
&=\sum_{\ell=1}^k\pi_{S_\ell} R_{\phi_\ell}\mathrm{diag}(w_j,b_j)R_{\phi_\ell}^\top\\
&=b_jI_2+(w_j-b_j)\sum_{\ell=1}^k\pi_{S_\ell}
\begin{pmatrix}
\cos^2\phi_\ell&\cos\phi_\ell\sin\phi_\ell\\[3pt]
\cos\phi_\ell\sin\phi_\ell&\sin^2\phi_\ell
\end{pmatrix}.
\end{align*}
The mixed covariance in block $j$ is real symmetric.
Choose the columns of $U_j$ as an orthonormal eigenbasis of this covariance.
Then
\begin{align}
U_j^\top\left(\sum_{S\in\mathcal S}\pi_S\Sigma_S(j;\Phi)\right)U_j
&=\begin{pmatrix}
\lambda_{j,1}(\Phi,\pi)&0\\[3pt]
0&\lambda_{j,2}(\Phi,\pi)
\end{pmatrix}.
\label{eqn:mixed_eigenvalues}
\end{align}
We use the ordering
$\lambda_{j,1}(\Phi,\pi)=\lambda_{j,+}(\Phi,\pi)$ and
$\lambda_{j,2}(\Phi,\pi)=\lambda_{j,-}(\Phi,\pi)$.
The source eigenvalue bounds give
\begin{align*}
b_jI_2 \preceq\sum_{S\in\mathcal S}\pi_S\Sigma_S(j;\Phi) \preceq w_jI_2,
\end{align*}
thus
\begin{align*}
b_j \le\lambda_{j,r}(\Phi,\pi)\le w_j.
\end{align*}
We keep $\theta_j$, $\hat\theta_j$, and $x_{S,t,j}$ in the original coordinates, and use primes to denote their coordinates in the mixed covariance eigenbasis:
\begin{align*}
& \theta'_j := U_j^\top \theta_j, && \theta'_{j,r} := (\theta'_j)_r, \\
& \hat\theta'_j := U_j^\top \hat\theta_j, && \hat\theta'_{j,r} := (\hat\theta'_j)_r, \\
& x'_{S,t,j} := U_j^\top x_{S,t,j}, && x'_{S,t,j,r} := (x'_{S,t,j})_r.
\end{align*}
We write $\theta':=(\theta'_j)_{j\ge1}$ and $x'_{S,t}:=(x'_{S,t,j})_{j\ge1}$.
The prior and test covariance satisfy
\begin{align}
& ~ p(U_ju)=p(u),\quad |\det U_j|=1 \implies \theta'_j \overset{\mathrm d}{=}\theta_j,
\annot{By \eqref{eqn:task_prior} and $|\det U_j|=1$}\\
& ~ U_j^\top Q(j)U_j =w_jU_j^\top U_j=w_jI_2.
\label{eqn:test_cov_invariance}
\end{align}
Therefore,
\begin{align*}
\|\hat\theta-\theta\|_Q^2
&=\sum_{j\ge1}(\hat\theta_j-\theta_j)^\top Q(j)(\hat\theta_j-\theta_j)\\
&=\sum_{j\ge1} \bigl(U_j^\top(\hat\theta_j-\theta_j)\bigr)^\top \bigl(U_j^\top Q(j)U_j\bigr) \bigl(U_j^\top(\hat\theta_j-\theta_j)\bigr)\\
&=\sum_{j\ge1}\sum_{r=1}^2w_j(\hat\theta'_{j,r}-\theta'_{j,r})^2.
\annot{By \eqref{eqn:test_cov_invariance} and the definition of $\theta'_j,\hat\theta'_j$}
\end{align*}

\paragraph{Coordinatewise Error Bounds.}
The rotated block $\theta'_j$ has the same density $p_j$ as $\theta_j$.
Thus,
\begin{align}
& ~ p_j(u):=\tau_j^{-2}p\left(\frac{u}{\tau_j}\right),\quad u\in\mathbb R^2, \notag\\
& ~ \implies
\begin{cases}
\mathbb E_\Pi[(\theta'_{j,r})^2]
=\frac{3\tau_j^2}{2}\int_0^1v(1-v)^2\,dv
=\frac{\tau_j^2}{8},\\[6pt]
\partial_{\theta'_{j,r}}\log p_j(\theta'_j)
=-\frac{4\theta'_{j,r}}{\tau_j^2-\|\theta'_j\|^2}
\implies \mathbb E_\Pi\left[(\partial_{\theta'_{j,r}}\log p_j)^2\right]
=\frac{48}{\pi\tau_j^2}\int_{\|u\|<1}u_r^2\,du
=12\tau_j^{-2}.\label{eqn:prior_information}
\end{cases}
\end{align}

\begin{itemize}[leftmargin=1.5em,itemsep=1em,topsep=0.5em]
\item \textbf{Lower bound for every estimator.}
Consider any learning algorithm with finite Bayes risk.
Given the training inputs, we write the response likelihood in the rotated coordinates:
\begin{align}
\ell(\theta';\mathcal D^\pi_n)
&:=(2\pi)^{-\frac{n}{2}} \exp\!\left[-\frac{1}{2}\sum_{S\in\mathcal S}\sum_{t=1}^{n\pi_S} \bigl(y_{S,t}-\langle\theta',x'_{S,t}\rangle_{\mathcal H}\bigr)^2\right].	\label{eqn:gaussian_likelihood}
\end{align}
The joint prior-likelihood score is
\begin{align}
J_{j,r}
&:=\partial_{\theta'_{j,r}}\log\bigl[p_j(\theta'_j)\ell(\theta';\mathcal D^\pi_n)\bigr]\label{eqn:score_definition}\\
&=\partial_{\theta'_{j,r}}\log p_j(\theta'_j)+\sum_{S\in\mathcal S}\sum_{t=1}^{n\pi_S} x'_{S,t,j,r}\bigl(y_{S,t}-\langle\theta',x'_{S,t}\rangle_{\mathcal H}\bigr).
\annot{By \eqref{eqn:gaussian_likelihood}}
\end{align}
Set $J_{j,r}=0$ outside the prior support.
The likelihood score has conditional mean zero. Thus
\begin{align*}
\mathbb E[J_{j,r}^2]
&=12\tau_j^{-2} +\sum_{S\in\mathcal S}\sum_{t=1}^{n\pi_S}\mathbb E[(x'_{S,t,j,r})^2]
\annot{By \eqref{eqn:prior_information} and $\varepsilon_{S,t}\sim N(0,1)$}\\
&=12\tau_j^{-2}+n\lambda_{j,r}(\Phi,\pi).
\annot{By \eqref{eqn:mixed_eigenvalues}}
\end{align*}
For fixed data, the estimator does not depend on the task parameter, so
\begin{align*}
\partial_{\theta'_{j,r}}\hat\theta'_{j,r}(\mathcal D^\pi_n) = 0 \implies \partial_{\theta'_{j,r}}(\hat\theta'_{j,r}-\theta'_{j,r}) = -1.
\end{align*}
Since $p_j$ vanishes on the boundary of its support, we also have
\begin{align*}
\left[(\hat\theta'_{j,r}-\theta'_{j,r})p_j\ell\right]_{-\infty}^{\infty} = 0.
\annot{By $p_j|_{\partial B(0,\tau_j)}=0$}
\end{align*}
Write $y=(y_{S,t})_{S,t}$.
Here $\mathbb E_{-j}[\cdot]$ averages the inputs and rotated parameter blocks other than $j$.
Then
\begin{align*}
\mathbb E[(\hat\theta'_{j,r}-\theta'_{j,r})J_{j,r}]
&=\mathbb E_{-j}\left[ \int_{\mathbb R^n}\int_{\mathbb R^2} (\hat\theta'_{j,r}-\theta'_{j,r})J_{j,r}p_j\ell \,\mathrm d\theta'_j\,\mathrm dy \right]\\
&=\mathbb E_{-j}\left[
\int_{\mathbb R^n}\int_{\mathbb R^2} (\hat\theta'_{j,r}-\theta'_{j,r})\partial_{\theta'_{j,r}}(p_j\ell) \,\mathrm d\theta'_j\,\mathrm dy \right]
\annot{By \eqref{eqn:score_definition}}\\
&=0-\mathbb E_{-j}\left[
\int_{\mathbb R^n}\int_{\mathbb R^2} \partial_{\theta'_{j,r}}(\hat\theta'_{j,r}-\theta'_{j,r})p_j\ell \,\mathrm d\theta'_j\,\mathrm dy
\right]
\annot{By integration by parts and $p_j|_{\partial B(0,\tau_j)}=0$}\\
&=-\mathbb E\left[ \partial_{\theta'_{j,r}}(\hat\theta'_{j,r}-\theta'_{j,r}) \right]\\
&=\mathbb E[1]=1.
\annot{Since $\partial_{\theta'_{j,r}}\hat\theta'_{j,r}=0$}
\end{align*}
Finite risk and the score second moment justify the averaging.
Hence,
\begin{align}
\mathbb E[(\hat\theta'_{j,r}-\theta'_{j,r})^2]
&\ge\frac{\bigl(\mathbb E[(\hat\theta'_{j,r}-\theta'_{j,r})J_{j,r}]\bigr)^2}{\mathbb E[J_{j,r}^2]}
\annot{By Cauchy-Schwarz inequality}\\
&=\frac{1}{n\lambda_{j,r}(\Phi,\pi)+12\tau_j^{-2}}\label{eqn:coordinate_bound}.
\end{align}
Sum the nonnegative squared errors over the first $m$ blocks:
\begin{align}
\mathbb E[\|\hat\theta-\theta\|_Q^2]
&=\mathbb E\left[ \lim_{m\to\infty}\sum_{j=1}^m\sum_{r=1}^2 w_j(\hat\theta'_{j,r}-\theta'_{j,r})^2 \right]\notag\\
&=\lim_{m\to\infty}\sum_{j=1}^m\sum_{r=1}^2 w_j\mathbb E[(\hat\theta'_{j,r}-\theta'_{j,r})^2]
\annot{By monotone convergence}\\
&\ge\lim_{m\to\infty}\sum_{j=1}^m\sum_{r=1}^2 \frac{w_j}{n\lambda_{j,r}(\Phi,\pi)+12\tau_j^{-2}}
\annot{By \eqref{eqn:coordinate_bound}}\\
&=\sum_{j\ge1}\sum_{r=1}^2 \frac{w_j}{n\lambda_{j,r}(\Phi,\pi)+12\tau_j^{-2}}. \label{eqn:lower_bound_over_alg}
\end{align}
The denominators satisfy
\begin{align}
n\lambda_{j,r}(\Phi,\pi)+12\tau_j^{-2}
&\le12\bigl(n\lambda_{j,r}(\Phi,\pi)+\tau_j^{-2}\bigr). \label{eqn:denominator_bound}
\end{align}
Thus
\begin{align}
\inf_{\mathrm{Alg}}\mathbb E[\|\hat\theta-\theta\|_Q^2]
&\ge\sum_{j\ge1}\sum_{r=1}^2 \frac{w_j}{n\lambda_{j,r}(\Phi,\pi)+12\tau_j^{-2}}
\annot{By \eqref{eqn:lower_bound_over_alg}}\\
&\ge\frac{1}{12}\sum_{j\ge1}\sum_{r=1}^2 \frac{w_j}{n\lambda_{j,r}(\Phi,\pi)+\tau_j^{-2}}. \annot{By \eqref{eqn:denominator_bound}}
\end{align}

\item \textbf{Upper bound from a single truncated estimator.}
Choose the estimator
\begin{align*}
\hat\theta'_{j,r}
&:=\begin{cases}
\displaystyle
\frac{\sum_{S\in\mathcal S}\sum_{t=1}^{n\pi_S}x'_{S,t,j,r}y_{S,t}}{n\lambda_{j,r}(\Phi,\pi)},
&n\lambda_{j,r}(\Phi,\pi)\tau_j^2\ge1,\\[1ex]
0,&n\lambda_{j,r}(\Phi,\pi)\tau_j^2<1.
\end{cases}
\end{align*}
The retained coordinate set is finite, since
\begin{align*}
\lambda_{j,r}(\Phi,\pi)\tau_j^2
&\le w_j\tau_j^2\longrightarrow0.
\end{align*}
Reconstruct the estimator in the original coordinates:
\begin{align*}
\hat\theta_j:=U_j\begin{pmatrix}\hat\theta'_{j,1}\\[3pt]\hat\theta'_{j,2}\end{pmatrix},\text{ and }  \hat\theta:=(\hat\theta_j)_{j\ge1}\in\mathcal H.
\end{align*}
For each retained coordinate,
\begin{align*}
\mathbb E_{\mathcal D^\pi_n\mid\theta,\Phi}[\hat\theta'_{j,r}]
&=\frac{\bigl(U_j^\top\sum_{S\in\mathcal S}\pi_S\Sigma_S(j;\Phi)\theta_j\bigr)_r}{\lambda_{j,r}(\Phi,\pi)}\\
&=\frac{\bigl[U_j^\top\bigl(\sum_{S\in\mathcal S}\pi_S\Sigma_S(j;\Phi)\bigr)
U_j(U_j^\top\theta_j)\bigr]_r}{\lambda_{j,r}(\Phi,\pi)}\\
&=\theta'_{j,r}.
\annot{By \eqref{eqn:mixed_eigenvalues}}
\end{align*}
For one training pair,
\begin{align*}
\mathrm{Var}(x'_{S,t,j,r}y_{S,t}\mid\theta,\Phi)
&=\mathbb E[(x'_{S,t,j,r})^2\mid\Phi] \bigl(1+\langle\theta,\Sigma_S(\Phi)\theta\rangle_{\mathcal H}\bigr)\\
&\quad +\bigl(\mathbb E[x'_{S,t,j,r}\langle\theta,x_{S,t}\rangle_{\mathcal H}\mid\theta,\Phi]\bigr)^2
\annot{By Gaussian fourth moments}\\
&\le\bigl(1+2\langle\theta,\Sigma_S(\Phi)\theta\rangle_{\mathcal H}\bigr) \mathbb E[(x'_{S,t,j,r})^2\mid\Phi]
\annot{By Cauchy-Schwarz inequality}\\
&\le(1+2L^2)\mathbb E[(x'_{S,t,j,r})^2\mid\Phi].
\annot{By $\|\Sigma_S(\Phi)\|_{\mathrm{op}}\le1$ and $\|\theta\|\le L$}
\end{align*}
Hence each retained coordinate satisfies
\begin{align*}
&~\mathbb E_{\mathcal D^\pi_n\mid\theta,\Phi} \left[(\hat\theta'_{j,r}-\theta'_{j,r})^2\right]
=\mathrm{Var}(\hat\theta'_{j,r}\mid\theta,\Phi)\\
&~\le\frac{(1+2L^2)\sum_{S\in\mathcal S}\sum_{t=1}^{n\pi_S} \mathbb E[(x'_{S,t,j,r})^2\mid\Phi]}{n^2\lambda_{j,r}(\Phi,\pi)^2}
\annot{By independence of samples and noise}\\
&~=\frac{1+2L^2}{n\lambda_{j,r}(\Phi,\pi)}.
\end{align*}
The discarded coordinates contribute $\frac{\tau_j^2}{8}$ each.
Therefore
\begin{align}
\mathbb E[(\hat\theta'_{j,r}-\theta'_{j,r})^2]
&\le(1+2L^2)\min\left\{\tau_j^2,\frac{1}{n\lambda_{j,r}(\Phi,\pi)}\right\}\\&\le\frac{2(1+2L^2)}{n\lambda_{j,r}(\Phi,\pi)+\tau_j^{-2}}.\label{eqn:coordinate_upper_bound}
\end{align}
Summing gives
\begin{align*}
\inf_{\mathrm{Alg}}\mathbb E[\|\hat\theta-\theta\|_Q^2]
&\le\mathbb E[\|\hat\theta-\theta\|_Q^2]\\
&\le2(1+2L^2)\sum_{j\ge1}\sum_{r=1}^2 \frac{w_j}{n\lambda_{j,r}(\Phi,\pi)+\tau_j^{-2}}.
\annot{By \eqref{eqn:coordinate_upper_bound}}
\end{align*}
\end{itemize}

\paragraph{Profile Comparison.}
For $x,y>0$, we have $\max\{x,y\}\le x+y\le2\max\{x,y\}$.
Taking reciprocals with $x=n\lambda_{j,r}(\Phi,\pi)$ and $y=\tau_j^{-2}$ gives
\begin{align*}
\frac{1}{n\lambda_{j,r}(\Phi,\pi)+\tau_j^{-2}}
\le\min\left\{\tau_j^2,\frac{1}{n\lambda_{j,r}(\Phi,\pi)}\right\}\le\frac{2}{n\lambda_{j,r}(\Phi,\pi)+\tau_j^{-2}}.
\end{align*}
Since $p+s>1$,
\begin{align*}
\sum_{j\ge1}\sum_{r=1}^2w_j\tau_j^2
&=\frac{2L^2}{\sum_{m\ge1}m^{-s}}
\sum_{j\ge1}j^{-(p+s)}<\infty,
\end{align*}
so summing the $w_j$-weighted coordinatewise bounds over $(j,r)$ yields bounded sums.

\paragraph{Conclusion.}
\begin{align*}
B_{\mathcal S,\pi}^{\mathrm G}(n\mid\Phi)
&=\inf_{\mathrm{Alg}} \mathbb E_{\theta\sim\Pi} \Bigl[\mathbb E_{\mathcal D^\pi_n\mid\theta,\Phi} \left[\|\hat\theta-\theta\|_Q^2\right]\Bigr]\\
&=\inf_{\mathrm{Alg}} \mathbb E_{\theta\sim\Pi} \Bigl[\mathbb E_{\mathcal D^\pi_n\mid\theta,\Phi} \left[\sum_{j\ge1}\sum_{r=1}^2w_j(\hat\theta'_{j,r}-\theta'_{j,r})^2\right]\Bigr]
\annot{By Spectral Decomposition}\\
&\asymp\sum_{j\ge1}\sum_{r=1}^2 \frac{w_j}{n\lambda_{j,r}(\Phi,\pi)+\tau_j^{-2}}
\annot{By Coordinatewise Error Bounds}\\
&\asymp\sum_{j\ge1}\sum_{r=1}^2w_j \min\left\{\tau_j^2,\frac{1}{n\lambda_{j,r}(\Phi,\pi)}\right\}.
\annot{By Profile Comparison}
\end{align*}
This completes the proof. \end{proof}

\subsection{Proof of \texorpdfstring{\cref{prp:allocation_comparison}}{Limits of Source Reallocation}}
\label{apdix:allocation_comparison}
\vspace{0.3cm}
\begin{proof}
For a source collection $\mathcal S$ with orientations $\Phi$ and an allocation $\pi$, set $d:=\min_{S\in\mathcal S}\pi_S\in(0,1]$.
Fix $j\ge 1$.
For any allocation $\eta$, write $M_\eta(j):=\sum_{S\in\mathcal S}\eta_S\Sigma_S(j;\Phi)$.
Since $\pi_S\ge d\eta_S$ and $\Sigma_S(j;\Phi)\succeq0$ for every $S\in\mathcal S$, we obtain
\begin{align*}
M_\pi(j) \succeq d\,M_\eta(j).
\end{align*}
By positive homogeneity and Weyl's monotonicity, the ordered eigenvalues satisfy $\lambda_{j,r}(\Phi,\pi) \ge d\,\lambda_{j,r}(\Phi,\eta)$ for all $j\ge 1$ and $r\in\{1,2\}$.
Since $d^{-1}\ge 1$, it follows that
\begin{align}
\min\left\{\tau_j^2,\frac{1}{n\lambda_{j,r}(\Phi,\pi)}\right\}
\le \min\left\{\tau_j^2,\frac{1}{d\,n\lambda_{j,r}(\Phi,\eta)}\right\}\le d^{-1}\min\left\{\tau_j^2,\frac{1}{n\lambda_{j,r}(\Phi,\eta)}\right\}.
\label{eqn:profile_term_bound}
\end{align}
Multiplying by $w_j$ and summing over $(j,r)$ gives
\begin{align*}
B_{\mathcal S,\pi}^{\mathrm G}(n\mid\Phi)
&\lesssim \sum_{j\ge1}\sum_{r=1}^2 w_j\min\left\{\tau_j^2,\frac{1}{n\lambda_{j,r}(\Phi,\pi)}\right\}
\annot{By \cref{lem:gaussian_profile}}\\
&\le d^{-1}\sum_{j\ge1}\sum_{r=1}^2 w_j\min\left\{\tau_j^2,\frac{1}{n\lambda_{j,r}(\Phi,\eta)}\right\}\annot{By \eqref{eqn:profile_term_bound}} \\
&\lesssim d^{-1} B_{\mathcal S,\eta}^{\mathrm G}(n\mid\Phi).
\annot{By \cref{lem:gaussian_profile}}
\end{align*}
In \cref{apdix:gaussian_profile}, the lower and upper bounds for the reciprocal form use the factors $\frac{1}{12}$ and $2(1+2L^2)$, and the comparison with the minimum costs at most a factor of two.
Thus, for fixed $\pi$, the comparison above holds with the same constant for every $\eta$ and $\Phi$.
Taking $\eta=\pi^\star$ and using $B_{\mathcal S,\pi^\star}^{\mathrm G}(n\mid\Phi)\le B_{\mathcal S,\pi}^{\mathrm G}(n\mid\Phi)$ gives
\begin{align*}
B_{\mathcal S,\pi^\star}^{\mathrm G}(n\mid\Phi)
\asymp
B_{\mathcal S,\pi}^{\mathrm G}(n\mid\Phi).
\end{align*}
This completes the proof. \end{proof}

\subsection{Proof of \texorpdfstring{\cref{cor:optimal_bayes_scaling}}{Optimal Bayes Learning-Curve Scaling}}
\label{apdix:optimal_bayes_scaling}
\vspace{0.3cm}
\begin{proof}
For a source collection $\mathcal S$ with orientations $\Phi$ and an allocation $\pi$, let $v_\ell=(\cos\phi_\ell,\sin\phi_\ell)^\top$ for each source $S_\ell$ and set
\begin{align*}
F_\pi:=\sum_{\ell=1}^k\pi_{S_\ell}v_\ell v_\ell^\top,
\qquad
Z:=\lambda_{\min}(F_\pi).
\end{align*}
The same directions $v_\ell$ occur in every block. Thus
\begin{align*}
M_\pi(j)=b_jI_2+(w_j-b_j)F_\pi.
\end{align*}
Since $\operatorname{tr}(F_\pi)=1$, its eigenvalues are $Z$ and $1-Z$.
Hence $\lambda_{j,+}(\Phi,\pi)\le w_j$ for every geometry.
If the strong directions span $\mathbb R^2$, then the positive weights $\pi_{S_\ell}$ give $Z>0$, and
\begin{align}
Zw_j
\le \lambda_{j,-}(\Phi,\pi)
\le \lambda_{j,+}(\Phi,\pi)
\le w_j.
\label{eqn:cor_eigen_sandwich}
\end{align}

\paragraph{Lower Bound.}
\begin{align*}
B_{\mathcal S,\pi}^{\mathrm G}(n\mid\Phi)
&\asymp \sum_{j\ge1}\sum_{r\in\{-,+\}} w_j\min\left\{\tau_j^2,\frac{1}{n\lambda_{j,r}(\Phi,\pi)}\right\}
\annot{By \cref{lem:gaussian_profile}}\\
&\gtrsim \sum_{j\ge1} w_j\min\left\{\tau_j^2,\frac{1}{nw_j}\right\}
\annot{Since $\lambda_{j,r}(\Phi,\pi)\le w_j$}
\\
&\asymp \sum_{j\ge1} \min\{j^{-(p+s)}, n^{-1}\}
\annot{By $w_j\asymp j^{-p}$ and $\tau_j^2\asymp j^{-s}$}\\
&\asymp n^{-\frac{p+s-1}{p+s}} = n^{-g}.
\annot{By splitting the sum at $j\asymp n^{\frac{1}{p+s}}$}
\end{align*}

\paragraph{Upper Bound.}
\begin{align*}
B_{\mathcal S,\pi}^{\mathrm G}(n\mid\Phi)
&\asymp \sum_{j\ge1}\sum_{r\in\{-,+\}} w_j\min\left\{\tau_j^2,\frac{1}{n\lambda_{j,r}(\Phi,\pi)}\right\}
\annot{By \cref{lem:gaussian_profile}}\\
&\lesssim \sum_{j\ge1} w_j\min\left\{\tau_j^2,\frac{1}{nZw_j}\right\}
\annot{By \eqref{eqn:cor_eigen_sandwich}}\\
&\asymp  \sum_{j\ge1} \min\{j^{-(p+s)}, n^{-1}\}
\annot{By $w_j\asymp j^{-p}$, $\tau_j^2\asymp j^{-s}$, and $Z>0$}\\
&\asymp n^{-\frac{p+s-1}{p+s}} = n^{-g}.
\annot{By splitting the sum at $j\asymp n^{\frac{1}{p+s}}$}
\end{align*}
The lower bound holds for every choice of source orientations.
When the strong directions span $\mathbb R^2$, the matching upper bound gives $B_{\mathcal S,\pi}^{\mathrm G}(n\mid\Phi)\asymp n^{-g}$, as stated in \eqref{eqn:bayes_optimal_rate}.
\end{proof}

\subsection{Proof of \texorpdfstring{\cref{ex:two_source}}{Two-Source Learning Curves}}
\label{apdix:two_source}
\vspace{0.3cm}
\begin{proof}
Fix $\pi_A,\pi_B>0$ with $\pi_A+\pi_B=1$, and write
\begin{align*}
t:=p+s,\quad \delta:=q-p,\quad
a=\frac{t-1}{t+\delta},\quad g=\frac{t-1}{t}.
\end{align*}
We first analyze uniform allocation for even $n$ across all $\phi\in[0,\frac{\pi}{2}]$, and then transfer both the fixed-angle and source-averaged rates to $\pi$ via \cref{prp:allocation_comparison}.

\paragraph{Standalone Risk.}
For source $A$, the weak eigenvalue is $b_j$.
By \eqref{eqn:risk_mechanism}, with $J_0=n^{\frac{1}{t+\delta}}$,
\begin{align*}
B^{\mathrm G}_{\{A\}}(n\mid0)
&\asymp \frac{1}{n}\sum_{j\le J_0} j^\delta+\sum_{j>J_0}j^{-t}
\asymp J_0^{1-t}=n^{-a}.
\end{align*}
In each block, the weak direction contributes at least as much as the strong direction to the Bayes risk bound in \eqref{eqn:risk_mechanism}.
Rotational symmetry gives identical standalone curves.

\paragraph{Risk at a Fixed Angle.}
For the pair $\{A,B\}$, under uniform allocation, the average of the two strong-direction projectors has trace one and determinant $\frac{1}{4}\sin^2\phi$, so its smaller eigenvalue equals $\frac{1-\cos\phi}{2}$.
Define
\begin{align*}
Z_2
:=
\sin^2\left(\frac{\phi}{2}\right).
\end{align*}
The two block eigenvalues are
\begin{align*}
\lambda_{j,-}(\phi)= b_j+(w_j-b_j)Z_2, \quad
\lambda_{j,+}(\phi)= b_j+(w_j-b_j)(1-Z_2).
\end{align*}
Since $Z_2\in[0,\frac{1}{2}]$,
\begin{align*}
\frac{1}{2}w_j
\le \lambda_{j,+}(\phi)
\le w_j,
\end{align*}
for every $\phi\in[0,\frac{\pi}{2}]$.
Also,
\begin{align*}
\sin^2\left(\frac{\phi}{2}\right)
\asymp \phi^2.
\end{align*}
Put $J=\max\{n^{\frac{1}{t+\delta}},(n\phi^2)^{\frac{1}{t}}\}$.
Since $\frac{\lambda_{j,-}(\phi)}{w_j} = j^{-\delta}+(1-j^{-\delta})Z_2\asymp j^{-\delta}+\phi^2$,
\eqref{eqn:risk_mechanism} gives
\begin{align*}
B^{\mathrm G}_{\{A,B\},\mathrm{uniform}}(n\mid\phi)
&\asymp\sum_{j\ge1}\min\left\{j^{-t},\frac{1}{n(j^{-\delta}+\phi^2)}\right\}.
\end{align*}
At $j=J$, the larger of $nJ^{-\delta}$ and $n\phi^2$ equals $J^t$.
For $j\le J$, the denominator $n(j^{-\delta}+\phi^2)$ is at least $J^t$.
For $j>J$, it is at most $2j^t$. Hence
\begin{align*}
\frac{1}{2}\sum_{j>J}j^{-t}
&\le\sum_{j\ge1}\min\left\{j^{-t},\frac{1}{n(j^{-\delta}+\phi^2)}\right\}
\le J^{1-t}+\sum_{j>J}j^{-t}.
\end{align*}
The tail has order $J^{1-t}$ since $t>1$ and $J\ge1$.
Substituting $J$ gives
\begin{align}
B^{\mathrm G}_{\{A,B\},\mathrm{uniform}}(n\mid\phi)
\asymp \min\left\{n^{-a}, (n\phi^2)^{-g} \right\}.
\label{eqn:two_source_uniform_profile}
\end{align}
Its scaling constants are the same for every $\phi\in[0,\frac{\pi}{2}]$.
At $\phi=0$, we set $(n\phi^2)^{-g}=\infty$, so \eqref{eqn:two_source_uniform_profile} gives the standalone rate $n^{-a}$.
For fixed $\phi>0$, the second branch gives the minimum for all large $n$:
\begin{align}
B^{\mathrm G}_{\{A,B\},\mathrm{uniform}}(n\mid\phi)
\asymp  n^{-g}.
\label{eqn:two_source_conditional_profile}
\end{align}

\paragraph{Averaging over the Angle.}
Equating the two terms in \eqref{eqn:two_source_uniform_profile} gives
\begin{align*}
\phi_*(n)
:=n^{-\frac{g-a}{2g}} =n^{-\frac{\delta}{2(t+\delta)}}, \quad n^{-g}\phi_*(n)^{-2g}
=n^{-a},\quad 2g-1
=\frac{t-2}{t}>0.
\annot{Since $t=p+s>2$}
\end{align*}
Splitting the integral at $\phi_*(n)$ gives
\begin{align}
\bar B^{\mathrm G}_{\{A,B\},\mathrm{uniform}}(n)
&=\frac{2}{\pi}\int_0^{\frac{\pi}{2}} B^{\mathrm G}_{\{A,B\},\mathrm{uniform}}(n\mid\phi)\,\mathrm d\phi
\annot{Since $\phi\sim\mathrm{Unif}(0,\frac{\pi}{2})$}\\
&\asymp\int_0^{\frac{\pi}{2}} \min\{n^{-a},n^{-g}\phi^{-2g}\}\,\mathrm d\phi
\annot{By \eqref{eqn:two_source_uniform_profile}}\\
&=n^{-a}\phi_*(n)+n^{-g}\int_{\phi_*(n)}^{\frac{\pi}{2}}\phi^{-2g}\,\mathrm d\phi\notag\\
&=n^{-a}\phi_*(n)+\frac{n^{-g}}{2g-1}\left[\phi_*(n)^{1-2g}-\left(\frac{\pi}{2}\right)^{1-2g}\right]\notag\\
&\asymp n^{-a}\phi_*(n)
\annot{By $n^{-g}\phi_*(n)^{-2g}=n^{-a}$ and $2g>1$}\\
&=n^{-[a+\frac{g-a}{2g}]}=n^{-\frac{t+\frac{\delta}{2}-1}{t+\delta}}=n^{-c_{\mathrm{avg}}}.
\label{eqn:two_source_avg_uniform}
\end{align}

\paragraph{Conclusion.}
For every fixed $\phi>0$,
\begin{align*}
B_{\{A,B\},\pi}^{\mathrm G}(n\mid\phi)
&\asymp B_{\{A,B\},\mathrm{uniform}}^{\mathrm G}(n\mid\phi)
\annot{By \cref{prp:allocation_comparison}}\\
&\asymp n^{-g}.
\annot{By \eqref{eqn:two_source_conditional_profile}}
\end{align*}
For the source-averaged risk, \cref{prp:allocation_comparison} holds with scaling constants independent of $\phi$, so taking expectations over $\phi$ gives
\begin{align*}
\bar B_{\{A,B\},\pi}^{\mathrm G}(n)
&\asymp \bar B_{\{A,B\},\mathrm{uniform}}^{\mathrm G}(n)
\annot{By \cref{prp:allocation_comparison}}\\
&\asymp n^{-c_{\mathrm{avg}}}.
\annot{By \eqref{eqn:two_source_avg_uniform}}
\end{align*}
This completes the proof.
\end{proof}

\subsection{Proof of \texorpdfstring{\cref{ex:multi_source}}{Multi-Source Learning Curves}}
\label{apdix:multi_source}
\vspace{0.3cm}
\begin{proof}
Fix $k\ge3$ and positive sampling proportions $\pi_\ell:=\pi_{S_\ell}$ for $\ell\in[k]$.
For $\phi_1=0$ and $\phi_\ell\in[0,\frac{\pi}{2}]$, define
\begin{align*}
v_\ell:=(\cos\phi_\ell,\sin\phi_\ell)^\top, \quad F_\pi:=\sum_{\ell=1}^k\pi_\ell v_\ell v_\ell^\top, \quad Z:=\lambda_{\min}(F_\pi).
\end{align*}
The mixed covariance is $b_jI_2+(w_j-b_j)F_\pi$.
Since $\mathrm{tr}(F_\pi)=1$ and $Z=\lambda_{\min}(F_\pi)$, the eigenvalues of $F_\pi$ are $Z$ and $1-Z$ with $0\le Z\le\frac{1}{2}$, so the larger mixed eigenvalue lies between $\frac{w_j}{2}$ and $w_j$ for every $\Phi$.

A determinant expansion gives
\begin{align*}
\det(F_\pi)=\sum_{1\le r<\ell\le k}\pi_r\pi_\ell
\sin^2(\phi_r-\phi_\ell)=Z(1-Z).
\end{align*}
Since $\phi_1=0$ and $\sin\phi\ge\frac{2\phi}{\pi}$ on $[0,\frac{\pi}{2}]$, retaining only the $r=1$ terms yields the lower bound
\begin{align*}
Z(1-Z)
\ge \sum_{\ell=2}^k \pi_1\pi_\ell\sin^2\phi_\ell
\ge \frac{4\pi_1}{\pi^2}\sum_{\ell=2}^k \pi_\ell\phi_\ell^2
\gtrsim \sum_{\ell=2}^k \phi_\ell^2,
\end{align*}
where the last step uses $\pi_\ell>0$ for all $\ell\in[k]$.
For the upper bound, using $\sin^2(\phi_r-\phi_\ell)\le(\phi_r-\phi_\ell)^2\le2(\phi_r^2+\phi_\ell^2)$ and $\sum_{r=1}^k\pi_r=1$ gives
\begin{align*}
Z(1-Z)
\le 2\sum_{1\le r<\ell\le k}\pi_r\pi_\ell(\phi_r^2+\phi_\ell^2)
\le 2\sum_{\ell=2}^k \pi_\ell\phi_\ell^2
\le 2\sum_{\ell=2}^k \phi_\ell^2.
\end{align*}
Since $\frac{1}{2}\le1-Z\le1$, combining the two bounds gives $Z\asymp\sum_{\ell=2}^k\phi_\ell^2$.

We now evaluate the conditional Bayes risk $B_{\mathcal S,\pi}^{\mathrm G}(n\mid\Phi)$ in terms of $r^2:=\sum_{\ell=2}^k\phi_\ell^2$.
Since $j\ge1$ and $Z\asymp r^2\lesssim1$, we have $\frac{\lambda_{j,-}}{w_j}=j^{-\delta}+(1-j^{-\delta})Z\asymp j^{-\delta}+r^2$.
In each block, the weak direction contributes at least as much as the strong direction to the Bayes risk bound in \eqref{eqn:risk_mechanism}.
Set $J_r:=\max\{n^{\frac{1}{t+\delta}},(nr^2)^{\frac{1}{t}}\}\ge1$ with $t:=p+s>1$.
Observe that
\begin{align*}
\begin{cases}
n(j^{-\delta}+r^2)\ge J_r^t & \text{for } 1\le j\le J_r,\\
n(j^{-\delta}+r^2)\lesssim J_r^t & \text{for } \frac{1}{2}J_r\le j\le J_r.
\end{cases}
\end{align*}
Splitting the series at $J_r$ gives
\begin{align*}
B_{\mathcal S,\pi}^{\mathrm G}(n\mid\Phi)
&\asymp \sum_{j\ge1}\min\left\{j^{-t},\frac{1}{n(j^{-\delta}+r^2)}\right\} \\
&\le \sum_{j\le J_r} J_r^{-t} + \sum_{j>J_r} j^{-t}
\asymp J_r^{1-t}.
\annot{Since $n(j^{-\delta}+r^2)\ge J_r^t$ for $j\le J_r$ and $t>1$}
\end{align*}
The interval $[\frac{1}{2}J_r,J_r]$ contains $\asymp J_r$ integer indices, and each corresponding summand is at least a constant times $J_r^{-t}$.
This gives the matching lower bound $\gtrsim J_r^{1-t}$.
Hence,
\begin{align}
B_{\mathcal S,\pi}^{\mathrm G}(n\mid\Phi)
\asymp J_r^{1-t}
= f_n(r) := \begin{cases}
\min\{n^{-a},(nr^2)^{-g}\}, & r>0,\\
n^{-a}, & r=0.
\end{cases}
\label{eqn:conditional_risk_bound}
\end{align}
Its scaling constants are the same for every $\Phi$.
\begin{itemize}[leftmargin=1.5em,itemsep=1em,topsep=0.5em]
\item \textbf{Fixed orientations.}
For fixed orientations with at least two distinct angles, $r>0$ because $\phi_1=0$.
Thus $(nr^2)^{-g}$ is the smaller term in \eqref{eqn:conditional_risk_bound} for all large $n$, giving
\begin{align*}
B_{\mathcal S,\pi}^{\mathrm G}(n\mid\Phi)\asymp n^{-g}.
\end{align*}

\item \textbf{Independent uniform angles.}
For $R>0$, define the positive-orthant ball $B_R^+:=\{v\in[0,\infty)^{k-1}:\|v\|\le R\}$ and set $R_k:=\frac{\pi}{2}\sqrt{k-1}$.
Since $Z\asymp r^2$, the event $\{Z\le z\}$ is sandwiched between positive-orthant balls of radii proportional to $\sqrt z$.
For small $z>0$, both balls lie inside the angle cube $[0,\frac{\pi}{2}]^{k-1}$, so the uniform density and $(k-1)$-dimensional ball volumes give $\Pr(Z\le z)\asymp z^{\frac{k-1}{2}}$ as $z\downarrow0$.

To obtain the source-averaged rate, we bound $\mathbb E_\Phi[f_n(r)]$ from below and above.
For $0<r\le1$, we have $n^{-a}\ge n^{-g}$ and $r^{-2g}\ge1$, so $f_n(r)\ge n^{-g}$.
The uniform angle distribution assigns a fixed positive probability to $0<r\le1$, since $B_1^+$ lies in the angle cube and has positive volume.
Keeping the contribution from this event gives
\begin{align*}
\mathbb E_\Phi[f_n(r)]
&\ge n^{-g}\Pr(0<r\le1)
\gtrsim n^{-g}.
\end{align*}

For the upper bound, $f_n(r)\le n^{-g}r^{-2g}$ for $r>0$.
The angles have constant density on the cube, and the cube lies in $B_{R_k}^+$.
Polar coordinates therefore give
\begin{align*}
\mathbb E_\Phi[r^{-2g}]
&\lesssim \int_0^{R_k} r^{k-2-2g}\,\mathrm d r
<\infty.
\annot{Since $k-2-2g>-1$ for $k\ge3$ and $g<1$}
\end{align*}
Taking expectations in $f_n(r)\le n^{-g}r^{-2g}$ gives
\begin{align*}
\mathbb E_\Phi[f_n(r)]
&\le n^{-g}\mathbb E_\Phi[r^{-2g}]\\
&\lesssim n^{-g}.
\annot{Since $\mathbb E_\Phi[r^{-2g}]<\infty$}
\end{align*}
Together with the lower bound, this gives the source-averaged rate in \eqref{eqn:multi_source_rates}:
\begin{align*}
\bar B_{\mathcal S,\pi}^{\mathrm G}(n)
&\asymp \mathbb E_\Phi[f_n(r)]
\annot{By \eqref{eqn:conditional_risk_bound}, with scaling constants uniform in $\Phi$}\\
&\asymp n^{-g}.
\annot{By the upper and lower bounds on $\mathbb E_\Phi[f_n(r)]$}
\end{align*}
\end{itemize}
\end{proof}

\subsection{Proof of \texorpdfstring{\eqref{eqn:conditional_complementarity_profile}}{}}
\label{apdix:conditional_complementarity_profile}
\vspace{0.3cm}
\begin{proof}
Fix $\pi$ and $\Phi$, and let $Z$ be the complementarity factor in \eqref{eqn:mixed_covariance_eigenvalues}.
Write $t:=p+s$, $\delta:=q-p$, and
\begin{align*}
J:=\max\left\{n^{\frac{1}{t+\delta}},(nZ)^{\frac{1}{t}}\right\}.
\end{align*}
Set $(nZ)^{-g}=\infty$ at $Z=0$.
For every $j\ge1$, \cref{eqn:mixed_covariance_eigenvalues} gives
\begin{align}
\frac{1}{2}(j^{-\delta}+Z)
&\le\frac{\lambda_{j,-}(\Phi,\pi)}{w_j} =j^{-\delta}+(1-j^{-\delta})Z \le j^{-\delta}+Z.
\label{eqn:eigenvalue_inequality}
\end{align}
Since $\lambda_{j,-}\le\lambda_{j,+}$ and $\tau_j^2\asymp j^{-s}$, \cref{lem:gaussian_profile} implies
\begin{align}
B_{\mathcal S,\pi}^{\mathrm G}(n\mid\Phi)
\asymp\sum_{j\ge1} w_j\min\left\{\tau_j^2,\frac{1}{n\lambda_{j,-}(\Phi,\pi)}\right\}\asymp\sum_{j\ge1} \min\left\{j^{-t},\frac{1}{n(j^{-\delta}+Z)}\right\}
\label{eqn:risk_bound}.
\end{align}
The definition of $J\ge1$ gives
\begin{align*}
& ~ \max\left\{nJ^{-(t+\delta)},nZJ^{-t}\right\}=1  \implies
\begin{cases}
n(j^{-\delta}+Z)\ge J^t, & j\le J,\\[3pt]
n(j^{-\delta}+Z)\le 2j^t, & j>J.
\end{cases}
\end{align*}
Hence
\begin{align*}
\frac{1}{2}\sum_{j>J}j^{-t}
\le\sum_{j\ge1} \min\left\{j^{-t},\frac{1}{n(j^{-\delta}+Z)}\right\}\le J^{1-t}+\sum_{j>J}j^{-t}.
\end{align*}
Since $t>1$, we have $\sum_{j>J}j^{-t}\asymp J^{1-t}$.
Therefore,
\begin{align*}
\sum_{j\ge1}\min\left\{j^{-t},\frac{1}{n(j^{-\delta}+Z)}\right\}
\asymp J^{1-t}=\min\left\{n^{-a},(nZ)^{-g}\right\}.
\end{align*}
The eigenvalue bounds in \eqref{eqn:eigenvalue_inequality} hold for every $Z\in[0,\frac{1}{2}]$, and the tail comparison $\sum_{j>J}j^{-t}\asymp J^{1-t}$ uses the same scaling constants for every $J\ge1$.
Combining these bounds with \eqref{eqn:risk_bound} gives \eqref{eqn:conditional_complementarity_profile} with scaling constants independent of $n$ and $\Phi$.
\end{proof}

\subsection{Proof of \texorpdfstring{\cref{prp:source_averaged_bayes_criterion}}{Criterion for Optimal Bayes Scaling}}
\label{apdix:source_average_criterion}
\vspace{0.3cm}
\begin{proof}
Fix an allocation $\pi$ and a joint distribution for the orientations $\Phi$ in \cref{def_source_geometry}.
Set $z_*(n):=n^{-\frac{g-a}{g}}$ and define
\begin{align*}
Y_n := \bigl(\max\{Z,z_*(n)\}\bigr)^{-g} = \min\{Z^{-g}, n^{g-a}\},
\end{align*}
with the convention $Z^{-g}:=\infty$ on $\{Z=0\}$.
By \eqref{eqn:conditional_complementarity_profile} and the definition of $Y_n$,
\begin{align*}
cY_n
\le n^g B_{\mathcal S,\pi}^{\mathrm G}(n\mid\Phi)
\le CY_n.
\end{align*}
The scaling constants $0<c\le C<\infty$ are independent of $n$ and $\Phi$.
Taking expectations over $\Phi$ gives
\begin{align}
c\,\mathbb E_\Phi[Y_n]
\le n^g\bar B_{\mathcal S,\pi}^{\mathrm G}(n)
\le C\,\mathbb E_\Phi[Y_n].
\label{eqn:two_sided_bound}
\end{align}
Since $Z\le\frac{1}{2}$, $g>a>0$, and $n\ge1$, both $Z^{-g}\ge 2^g > 1$ and $n^{g-a}\ge1$, so $Y_n\ge1$ pointwise.

\begin{itemize}[leftmargin=1em,itemsep=.45em,topsep=.35em]
\item \textbf{Sufficiency.}
Suppose $\mathbb E_\Phi[Z^{-g}]<\infty$.
Since $1\le Y_n\le Z^{-g}$ for every $n\ge1$, we have
\begin{align*}
1\le\mathbb E_\Phi[Y_n]\le\mathbb E_\Phi[Z^{-g}]<\infty.
\end{align*}
Combined with \eqref{eqn:two_sided_bound}, this gives $\bar B_{\mathcal S,\pi}^{\mathrm G}(n)\asymp  n^{-g}$.

\item \textbf{Necessity.}
Suppose $\bar B_{\mathcal S,\pi}^{\mathrm G}(n)\asymp  n^{-g}$.
The lower bound $c\,\mathbb E_\Phi[Y_n]\le n^g\bar B_{\mathcal S,\pi}^{\mathrm G}(n)$ forces $\sup_{n\ge1}\mathbb E_\Phi[Y_n]<\infty$.
Because $g>a$, $n^{g-a}\uparrow\infty$ as $n\to\infty$, so $Y_n\uparrow Z^{-g}$ pointwise everywhere, including on $\{Z=0\}$.
By the monotone convergence theorem,
\begin{align*}
\mathbb E_\Phi[Z^{-g}] = \lim_{n\to\infty}\mathbb E_\Phi[Y_n] \le \sup_{n\ge1}\mathbb E_\Phi[Y_n] < \infty.
\end{align*}
\end{itemize}
The two implications establish \eqref{eqn:source_average_optimal_criterion}.
\end{proof}

\subsection{Proof of \texorpdfstring{\cref{thm:power_law_lower_tail}}{Source-Averaged Bayes Learning-Curve Characterization}}
\label{apdix:power_law_lower_tail}
\vspace{0.3cm}
\begin{proof}
Choose $z_0\in(0,\frac{1}{2})$ with $\Pr(Z\le z)\asymp z^\alpha$ for $0<z\le z_0$.
Set $z_*(n):=n^{-\frac{g-a}{g}}$ and take $n$ large enough that $z_*(n)<z_0$.
We integrate the lower-tail probability from $z_*(n)$ to $z_0$ to distinguish the three cases $\alpha<g$, $\alpha=g$, and $\alpha>g$.
The scaling constants in \eqref{eqn:conditional_complementarity_profile} are independent of $\Phi$, so taking expectations gives
\begin{align*}
\bar B_{\mathcal S,\pi}^{\mathrm G}(n)
&=\mathbb E_\Phi\left[B_{\mathcal S,\pi}^{\mathrm G}(n\mid\Phi)\right]\\
&\asymp\mathbb E_\Phi\left[\min\left\{n^{-a},(nZ)^{-g}\right\}\right]
\annot{By \eqref{eqn:conditional_complementarity_profile}}\\
&=n^{-g}\mathbb E_\Phi\left[\max\{Z,z_*(n)\}^{-g}\right]\\
&=n^{-g}\mathbb E_\Phi\left[1+g\int_{\max\{Z,z_*(n)\}}^1z^{-g-1}\,\mathrm d z
\right]\\
&=n^{-g}\left[
1+g\int_{z_*(n)}^1\Pr(Z\le z)z^{-g-1}\,\mathrm d z \right]
\annot{By Tonelli's theorem}\\
&\asymp n^{-g}\left[1+\int_{z_*(n)}^{z_0}z^{\alpha-g-1}\,\mathrm d z \right]
\annot{By $\Pr(Z\le z)\asymp z^\alpha$ and $z_0>0$}\\
&=n^{-g}
\begin{cases}
\displaystyle 1+\frac{z_*(n)^{\alpha-g}-z_0^{\alpha-g}}{g-\alpha},
&0<\alpha<g,\\[9pt]
\displaystyle 1+\log\frac{z_0}{z_*(n)},
&\alpha=g,\\[9pt]
\displaystyle 1+\frac{z_0^{\alpha-g}-z_*(n)^{\alpha-g}}{\alpha-g},
&\alpha>g
\end{cases}\\
&\asymp
\begin{cases}
n^{-[a+\frac{\alpha(g-a)}{g}]},&0<\alpha<g,\\[6pt]
n^{-g}\log n,&\alpha=g,\\[6pt]
n^{-g},&\alpha>g.
\end{cases}
\annot{By $z_*(n)=n^{-\frac{g-a}{g}}$}
\end{align*}
This completes the proof. \end{proof}

\subsection{Proof of \texorpdfstring{\cref{lem:mm_allocation}}{Same Minimax Scaling under Reallocation}}
\label{apdix:mm_allocation}
\vspace{0.3cm}
\begin{proof}
Fix $\mathcal S\in\{\{A\},\{B\},\{A,B\}\}$, the orientation sequence $\varphi$, and an allocation $\pi$.
Let $\pi^\star$ minimize the risk at budget $n$, and set $k:=|\mathcal S|$ and $\pi_*:=\min_{S\in\mathcal S}\pi_S$.
Take $n$ large enough that $h:=\lfloor n\pi_*\rfloor\ge1$.
Uniform allocation at budget $kn$ provides $n$ samples per source, enough to select $n\pi_S$ samples from each source under any allocation $\pi$ at budget $n$:
\begin{align}
R_{\mathcal S,\mathrm{uniform}}^{\mathrm G}(kn\mid\varphi)
\le R_{\mathcal S,\pi^\star}^{\mathrm G}(n\mid\varphi)
\le R_{\mathcal S,\pi}^{\mathrm G}(n\mid\varphi).
\label{eqn:allocation_sandwich}
\end{align}
For the reverse comparison, we construct $H$ such that
$R_{\mathcal S,\pi}^{\mathrm G}(n\mid\varphi)\lesssim H\lesssim R_{\mathcal S,\mathrm{uniform}}^{\mathrm G}(kn\mid\varphi)$.
We distribute $L^2$ across the blocks, with the weak eigenvalue in each block determining the upper bound on its weight $s_j$.

For each block $j$, choose an orthonormal eigenbasis $e_{j,+},e_{j,-}$ of $\sum_{S\in\mathcal S}\Sigma_S(j)$.
Let $\widetilde\lambda_{j,+}\ge\widetilde\lambda_{j,-}>0$ denote the corresponding eigenvalues.
Set $v_j:=\frac{1}{n\widetilde\lambda_{j,-}}$ and let $J:=\min\bigl\{m\ge 1:\sum_{j=1}^m v_j\ge L^2\bigr\}$ (finite since $\widetilde\lambda_{j,-}\le kw_j\to0$ implies $v_j\to\infty$).
Define
\begin{align*}
s_j:=\begin{cases}
v_j,&j<J,\\
L^2-\sum_{i<J}v_i,&j=J,\\
0,&j>J,
\end{cases}
\qquad
H:=\sum_{j=1}^J w_js_j,
\end{align*}
so that $\sum_j s_j=L^2$, $0<s_j\le v_j$ for $j\le J$, and $L^2w_J\le H$ by monotonicity of $w_j$.

\paragraph{Upper Bound for the Fixed Allocation.}
Retaining $h=\lfloor n\pi_*\rfloor\ge\frac{1}{2}n\pi_*$ samples per source, define
\begin{align*}
T_{j,r}
&:=\frac{1}{h\widetilde\lambda_{j,r}}
  \sum_{S\in\mathcal S}\sum_{i=1}^{h} \langle e_{j,r},x_{S,i,j}\rangle y_{S,i},
\quad j<J,\ r\in\{+,-\},
\end{align*}
and set all remaining coordinates to zero.
Then $\mathbb E_\theta[T_{j,r}]=\langle e_{j,r},\theta_j\rangle$ since $\mathbb E_\theta[x_{S,i}y_{S,i}]=\Sigma_S\theta$.
For $X:=\langle e_{j,r},x_j\rangle$ from source $S$,
\begin{align*}
\mathrm{Var}_\theta(Xy)
&=\mathrm{Var}(X)(1+\langle\theta,\Sigma_S\theta\rangle)+\mathrm{Cov}_\theta(X,y)^2
\annot{By Gaussian fourth moments}\\
&\le (1+2w_1L^2)\langle e_{j,r},\Sigma_S(j)e_{j,r}\rangle
\annot{By Cauchy-Schwarz and $\|\Sigma_S\|_{\mathrm{op}}\le w_1$},
\end{align*}
so summing over independent pairs gives $\mathrm{Var}_\theta(T_{j,r})\le\frac{1+2w_1L^2}{h\widetilde\lambda_{j,r}}$.
Hence
\begin{align*}
R_{\mathcal S,\pi}^{\mathrm G}(n\mid\varphi)
&\le \sup_{\theta\in\Theta_L}\left[\sum_{j<J}\sum_{r\in\{+,-\}} w_j\mathrm{Var}_\theta(T_{j,r})+\sum_{j\ge J}w_j\|\theta_j\|^2\right]
\annot{By unbiasedness for $j<J$ and $\hat\theta_j=0$ for $j\ge J$}\\
&\le \frac{4(1+2w_1L^2)}{\pi_*}\sum_{j<J}w_jv_j+L^2w_J
\annot{Since $h\ge\frac{1}{2}n\pi_*$ and $w_j\le w_J$ for $j\ge J$}\\
&\le \left(1+\frac{4(1+2w_1L^2)}{\pi_*}\right)H
\annot{Since $s_j=v_j$ for $j<J$ and $L^2w_J\le H$}.
\end{align*}

\paragraph{Lower Bound for Uniform Allocation at Budget $kn$.}
For $j\le J$, draw independent vectors $u_j$ with density $p(u)=\frac{3}{\pi}(1-\|u\|^2)_+^2$ from \eqref{eqn:task_prior}.
Set $\theta_j=\sqrt{s_j}\,u_j$ for $j\le J$ and $\theta_j=0$ for $j>J$.
Since $\|u_j\|\le1$, every such task satisfies $\|\theta\|^2\le\sum_{j=1}^J s_j=L^2$ and belongs to $\Theta_L$.
Write $\theta_{j,-}:=\langle e_{j,-},\theta_j\rangle$ and let $G_j$ be the sum of the prior and likelihood scores in this coordinate.
For $j\le J$, radial symmetry gives the prior score second moment
\begin{align*}
&\mathbb E\bigl[(\partial_{\theta_{j,-}}\log p(\theta_j/\sqrt{s_j}))^2\bigr]
=\frac{1}{2s_j}\mathbb E\bigl[\|\nabla\log p(u_j)\|^2\bigr]
\annot{By radial symmetry of $p$}\\
&=\frac{1}{2s_j}\int_0^1 \left(\frac{-4r}{1-r^2}\right)^2 \frac{3}{\pi}(1-r^2)^2\,2\pi r\,\mathrm dr
=\frac{48}{s_j}\int_0^1 r^3\,\mathrm dr
=\frac{12}{s_j},
\end{align*}
while the likelihood score has mean zero given the task and training inputs.
Averaging its conditional second moment over the inputs gives $n\sum_{S\in\mathcal S}\langle e_{j,-},\Sigma_S(j)e_{j,-}\rangle=n\widetilde\lambda_{j,-}$.
By integration by parts (with vanishing boundary term since $p=0$ on $\partial\mathbb B_1$) and the Cauchy-Schwarz inequality,
\begin{align*}
\begin{cases}
\mathbb E[G_j^2] = \frac{12}{s_j}+n\widetilde\lambda_{j,-},\\[4pt]
\mathbb E[(\hat\theta_{j,-}-\theta_{j,-})G_j] = 1,
\end{cases}
\implies
\mathbb E[(\hat\theta_{j,-}-\theta_{j,-})^2]
\ge \frac{1}{\frac{12}{s_j}+n\widetilde\lambda_{j,-}}
\ge \frac{s_j}{13}
\annot{Since $n\widetilde\lambda_{j,-}s_j\le1$}.
\end{align*}
For each estimator, the supremum over $\Theta_L$ bounds its risk averaged over the prior above, since this prior has support in $\Theta_L$.
Taking the infimum over estimators gives
\begin{align*}
R_{\mathcal S,\mathrm{uniform}}^{\mathrm G}(kn\mid\varphi)
&\ge \inf_{\mathrm{Alg}}\sum_{j=1}^J w_j
\mathbb E\!\left[(\hat\theta_{j,-}-\theta_{j,-})^2\right]\ge \frac{1}{13}\sum_{j=1}^J w_j s_j
=\frac{H}{13}.
\end{align*}

\paragraph{Conclusion.}
Combining \eqref{eqn:allocation_sandwich} with the upper and lower bounds gives
\begin{align*}
R_{\mathcal S,\pi^\star}^{\mathrm G}(n\mid\varphi)
\le R_{\mathcal S,\pi}^{\mathrm G}(n\mid\varphi)
\lesssim H
\lesssim R_{\mathcal S,\mathrm{uniform}}^{\mathrm G}(kn\mid\varphi)
\le R_{\mathcal S,\pi^\star}^{\mathrm G}(n\mid\varphi),
\end{align*}
and hence $R_{\mathcal S,\pi^\star}^{\mathrm G}(n\mid\varphi) \asymp R_{\mathcal S,\pi}^{\mathrm G}(n\mid\varphi)$.
This completes the proof. \end{proof}

\subsection{Proof of \texorpdfstring{\cref{lem:minimax_gaussian}}{Minimax Risk Characterization}}
\label{apdix:minimax_gaussian}
\vspace{0.3cm}
\begin{proof}
Fix $\mathcal S\in\{\{A\},\{B\},\{A,B\}\}$ and an orientation sequence $\varphi$, and set $k:=|\mathcal S|$.
Take a sample budget $n$, with $\frac{n}{k}$ independent pairs per source.

Choose orthonormal eigenvectors $e_{j,1},e_{j,2}$ with
\begin{align}
& ~ \left(\frac{1}{k}\sum_{S\in\mathcal S}\Sigma_S(j)\right)e_{j,r}
=\lambda_{j,r}(\varphi)e_{j,r},
\quad r\in\{1,2\},
\label{eqn:eigenvector identity}\\
& ~ b_j\le\lambda_{j,2}(\varphi)\le\lambda_{j,1}(\varphi)\le w_j,\quad\lambda_{j,-}(\varphi):=\lambda_{j,2}(\varphi),\notag\\
& ~ V_{\mathcal S}(m\mid\varphi) =\sum_{j=1}^m\frac{w_j}{\lambda_{j,-}(\varphi)},
\quad V_{\mathcal S}(0\mid\varphi)=0.\notag
\end{align}
For the singleton and pair cases,
\begin{align*}
\lambda_{j,-}(\varphi)
&=\begin{cases}
b_j,&\mathcal S\in\{\{A\},\{B\}\},\\[6pt]
b_j+(w_j-b_j)\sin^2(\frac{\varphi_j}{2}),&\mathcal S=\{A,B\}.
\end{cases}
\end{align*}
Write $\theta_{j,r}:=e_{j,r}^\top\theta_j$ and $x_{S,t,j,r}:=e_{j,r}^\top x_{S,t,j}$.

\paragraph{Upper Bound.}
For each $m\ge1$, define
\begin{align*}
\hat\theta_{j,r}
&:=\frac{1}{n\lambda_{j,r}(\varphi)} \sum_{S\in\mathcal S}\sum_{t=1}^{\frac{n}{k}}x_{S,t,j,r}y_{S,t},
\quad j\le m,\\
\hat\theta_j
&:=\begin{cases}
\displaystyle\sum_{r=1}^2\hat\theta_{j,r}e_{j,r},&j\le m,\\[6pt]
0,&j>m.
\end{cases}
\end{align*}
For $j\le m$,
\begin{align*}
\mathbb E_{\mathcal D^{\mathrm{uniform}}_n\mid\theta,\varphi}[\hat\theta_{j,r}]
&=\frac{e_{j,r}^\top\left(k^{-1}\sum_{S\in\mathcal S}\Sigma_S(j)\right)\theta_j}{\lambda_{j,r}(\varphi)}\\
&=\theta_{j,r}.
\annot{By \eqref{eqn:eigenvector identity}}
\end{align*}
For one source-$S$ pair $(x,y)$,
\begin{align*}
\mathrm{Var}_{\theta,\varphi}(y\,e_{j,r}^\top x_j\mid S)&=\left(1+\langle\theta,\Sigma_S\theta\rangle_{\mathcal H}\right)
e_{j,r}^\top\Sigma_S(j)e_{j,r}+\left(e_{j,r}^\top\Sigma_S(j)\theta_j\right)^2
\annot{By Gaussian fourth moments}\\
&\le (1+2L^2)e_{j,r}^\top\Sigma_S(j)e_{j,r}.
\annot{By Cauchy-Schwarz inequality and $\|\Sigma_S\|_{\mathrm{op}}\le1$}
\end{align*}
Hence
\begin{align*}
\mathrm{Var}_{\theta,\varphi}^{\mathrm{uniform}}(\hat\theta_{j,r})
&\le \frac{1+2L^2}{n^2\lambda_{j,r}(\varphi)^2}
\sum_{S\in\mathcal S}\sum_{t=1}^{\frac{n}{k}}
e_{j,r}^\top\Sigma_S(j)e_{j,r}
\annot{By independence of training pairs}\\
& = \frac{1+2L^2}{n\lambda_{j,r}(\varphi)}.
\end{align*}
Therefore
\begin{align*}
R_{\mathcal S,\mathrm{uniform}}^{\mathrm G}(n\mid\varphi)
&= \inf_{\mathrm{Alg}}\sup_{\theta\in\Theta_L}
\mathbb E_{\mathcal D^{\mathrm{uniform}}_n\mid\theta,\varphi}
\left[\|\hat\theta-\theta\|_Q^2\right]\\
& \le \sup_{\theta\in\Theta_L}\left[ \sum_{j\le m}\sum_{r=1}^2w_j \mathrm{Var}_{\theta,\varphi}^{\mathrm{uniform}}(\hat\theta_{j,r}) +\sum_{j>m}w_j\|\theta_j\|^2
\right]
\annot{By unbiasedness for $j\le m$ and $\hat\theta_j=0$ for $j>m$}\\
&\le \frac{1+2L^2}{n}
\sum_{j\le m}\sum_{r=1}^2\frac{w_j}{\lambda_{j,r}(\varphi)}
+L^2w_{m+1}\\
&\le \frac{2+4L^2}{n}V_{\mathcal S}(m\mid\varphi)+L^2w_{m+1}.
\annot{Since $\lambda_{j,r}(\varphi)\ge\lambda_{j,-}(\varphi)$}
\end{align*}
The zero estimator covers $m=0$.
Taking the infimum gives
\begin{align}
R_{\mathcal S,\mathrm{uniform}}^{\mathrm G}(n\mid\varphi)
\lesssim \inf_{m\in\{0,1,\ldots\}}
\left\{L^2w_{m+1}+\frac{V_{\mathcal S}(m\mid\varphi)}{n}\right\}.
\label{eqn:mm_uniform_upper}
\end{align}

\paragraph{Lower Bound.}
\textit{A Family of Hard Tasks.}
We choose the squared amplitudes to sum to $L^2$ and keep the training distributions close in total variation when one sign changes.
Set $\kappa:=\frac{1}{16}$ and choose
\begin{align*}
& ~ m_*:=\max\left\{m\in\{0,1,\ldots\}:
\frac{\kappa}{n}\sum_{j=1}^m\lambda_{j,-}(\varphi)^{-1}\le L^2\right\},\\
& ~ u_j^{\rm amp}
:=\begin{cases}
\displaystyle\frac{\kappa}{n\lambda_{j,-}(\varphi)},&j\le m_*,\\[9pt]
\displaystyle L^2-\frac{\kappa}{n}\sum_{\ell=1}^{m_*}\lambda_{\ell,-}(\varphi)^{-1},&j=m_*+1,\\[9pt]
0,&j>m_*+1.
\end{cases}
\end{align*}
The cutoff is finite since $\lambda_{j,-}(\varphi)\le w_j\to0$.
By construction,
\begin{align*}
u_j^{\rm amp}&\ge0,\quad
\sum_j u_j^{\rm amp}=L^2, \quad\text{and}\quad n\lambda_{j,-}(\varphi)u_j^{\rm amp}\le\kappa.
\annot{By maximality of $m_*$}
\end{align*}
Set $\mathcal I:=\{j:u_j^{\rm amp}>0\}\subseteq\{1,\ldots,m_*+1\}$.
For $\epsilon\in\{-1,1\}^{\mathcal I}$, define
\begin{align*}
\theta_j^\epsilon
&:=\begin{cases}
\epsilon_j\sqrt{u_j^{\rm amp}}\,e_{j,2},&j\in\mathcal I,\\[6pt]
0,&j\notin\mathcal I,
\end{cases}
\quad\text{with}\quad
\|\theta^\epsilon\|_{\mathcal H}^2=\sum_j u_j^{\rm amp}=L^2.
\end{align*}

\textit{Probability of a Sign Error.}
Write $\mathbb P_\epsilon$ for the uniform-allocation training-data distribution at $\theta^\epsilon$ and $\mathbb E_\epsilon[\cdot]$ for its expectation.
Let $\epsilon^{(j)}$ flip sign $j$.
Then
\begin{align*}
D_{\mathrm{KL}}(\mathbb P_\epsilon\|\mathbb P_{\epsilon^{(j)}})
&=\frac{1}{2}\mathbb E_\epsilon\left[
\sum_{S\in\mathcal S}\sum_{t=1}^{\frac{n}{k}}
\langle\theta^\epsilon-\theta^{\epsilon^{(j)}},x_{S,t}\rangle_{\mathcal H}^2
\right]
\annot{By the Gaussian response densities}\\
&=2u_j^{\rm amp}\sum_{S\in\mathcal S}\sum_{t=1}^{\frac{n}{k}} e_{j,2}^\top\Sigma_S(j)e_{j,2}\\
&=2n\lambda_{j,-}(\varphi)u_j^{\rm amp} \le\frac{1}{8}.
\end{align*}
Let $\hat\epsilon_j$ be the sign of $e_{j,2}^\top\hat\theta_j$, with zero ties assigned to $+1$.
Every sign test satisfies
\begin{align}
\frac{1}{2}\left[
\mathbb P_\epsilon(\hat\epsilon_j\ne\epsilon_j)
+\mathbb P_{\epsilon^{(j)}}(\hat\epsilon_j\ne-\epsilon_j)
\right]
&\ge\frac{1}{2}\left[1-\mathrm{TV}(\mathbb P_\epsilon,\mathbb P_{\epsilon^{(j)}})\right]\\
&\ge\frac{1}{2}\left[1-\sqrt{\frac{1}{2}D_{\mathrm{KL}}(\mathbb P_\epsilon\|\mathbb P_{\epsilon^{(j)}})}\right]
\annot{By Pinsker's inequality}\\
&\ge\frac{3}{8}.
\label{eqn:sign_test}
\end{align}
For fixed $j$, the flip $\epsilon\mapsto\epsilon^{(j)}$ partitions the sign vectors into disjoint pairs.
Averaging \eqref{eqn:sign_test} over these pairs gives a mean error probability of at least $\frac{3}{8}$ for coordinate $j$.

\textit{From Sign Errors to Prediction Risk.}
By monotonicity of $w_j$ and the definition of $u_j^{\rm amp}$, the amplitudes satisfy
\begin{align}
&
\begin{cases}
\sum_{j\in\mathcal I}w_ju_j^{\rm amp}
=\sum_{j=1}^{m_*+1}w_ju_j^{\rm amp}
\ge\frac{\kappa}{n} V_{\mathcal S}(m_*\mid\varphi),\notag\\[4pt]
\sum_{j\in\mathcal I}w_ju_j^{\rm amp}
=\sum_{j=1}^{m_*+1}w_ju_j^{\rm amp}
\ge w_{m_*+1}\sum_{j=1}^{m_*+1} u_j^{\rm amp}
=L^2w_{m_*+1},
\end{cases} \\&\implies L^2w_{m_*+1}+\frac{V_{\mathcal S}(m_*\mid\varphi)}{n}
\le(1+\kappa^{-1})\sum_{j\in\mathcal I}w_ju_j^{\rm amp}.
\label{eqn:amp_lower}
\end{align}
Thus
\begin{align*}
R_{\mathcal S,\mathrm{uniform}}^{\mathrm G}(n\mid\varphi)
&=\inf_{\mathrm{Alg}}\sup_{\theta\in\Theta_L} \mathbb E_{\mathcal D^{\mathrm{uniform}}_n\mid\theta,\varphi} \left[\|\hat\theta-\theta\|_Q^2\right]\\
&\ge\inf_{\mathrm{Alg}}2^{-|\mathcal I|} \sum_{\epsilon\in\{-1,1\}^{\mathcal I}} \mathbb E_\epsilon\left[\|\hat\theta-\theta^\epsilon\|_Q^2\right]
\annot{Since every $\theta^\epsilon\in\Theta_L$}\\
&\ge\inf_{\mathrm{Alg}}\sum_{j\in\mathcal I}w_ju_j^{\rm amp} 2^{-|\mathcal I|}\sum_{\epsilon\in\{-1,1\}^{\mathcal I}} \mathbb P_\epsilon(\hat\epsilon_j\ne\epsilon_j)
\annot{Since $\|\hat\theta_j-\theta_j^\epsilon\|^2 \ge u_j^{\rm amp}\,\mathbf 1_{\{\hat\epsilon_j\ne\epsilon_j\}}$}\\
&\ge\frac{3}{8}\sum_{j\in\mathcal I}w_ju_j^{\rm amp}
\annot{By \eqref{eqn:sign_test}}\\
&\ge\frac{3}{8(1+\kappa^{-1})} \left[L^2w_{m_*+1}+\frac{V_{\mathcal S}(m_*\mid\varphi)}{n}\right].
\annot{By \eqref{eqn:amp_lower}}
\end{align*}
The infimum over all cutoffs is at most the value at $m_*$, so
\begin{align}
R_{\mathcal S,\mathrm{uniform}}^{\mathrm G}(n\mid\varphi) \gtrsim\inf_{m\in\{0,1,\ldots\}} \left\{L^2w_{m+1}+\frac{V_{\mathcal S}(m\mid\varphi)}{n}\right\}.
\label{eqn:mm_uniform_lower}
\end{align}

\paragraph{Conclusion.}
Applying \cref{lem:mm_allocation} to $\pi$ and to uniform allocation compares both $R_{\mathcal S,\pi}^{\mathrm G}(n\mid\varphi)$ and $R_{\mathcal S,\mathrm{uniform}}^{\mathrm G}(n\mid\varphi)$ with $R_{\mathcal S,\pi^\star}^{\mathrm G}(n\mid\varphi)$, giving
\begin{align*}
R_{\mathcal S,\pi}^{\mathrm G}(n\mid\varphi)
&\asymp R_{\mathcal S,\mathrm{uniform}}^{\mathrm G}(n\mid\varphi)
\annot{By \cref{lem:mm_allocation}}\\
&\asymp\inf_{m\in\{0,1,\ldots\}} \left\{L^2w_{m+1}+\frac{V_{\mathcal S}(m\mid\varphi)}{n}\right\}.
\annot{By \eqref{eqn:mm_uniform_upper} and \eqref{eqn:mm_uniform_lower}}
\end{align*}
This completes the proof. \end{proof}

\subsection{Proof of \texorpdfstring{\cref{prp:mm_optimal_scaling_criterion}}{Criterion for Optimal Minimax Scaling}}
\label{apdix:mm_optimal_scaling_criterion}
\vspace{0.3cm}
\begin{proof}
Fix an allocation $\pi$ and any orientation sequence $\varphi\in[0,\frac{\pi}{2}]^{\mathbb N}$.
Write
\begin{align*}
F_\varphi(n):=\inf_{m\in\{0,1,\ldots\}}
\left\{L^2w_{m+1}+\frac{V_{\{A,B\}}(m\mid\varphi)}{n}\right\}.
\end{align*}
Then
\begin{align*}
R_{\{A,B\},\pi}^{\mathrm G}(n\mid\varphi)
\asymp
F_{\varphi}(n).
\annot{By \cref{lem:minimax_gaussian}}
\end{align*}
Since $\lambda_{j,-}(\varphi)\le w_j$,
\begin{align*}
V_{\{A,B\}}(m\mid\varphi)
&= \sum_{j=1}^{m}
\frac{w_j}{\lambda_{j,-}(\varphi)}
\ge m.
\end{align*}
Therefore,
\begin{align*}
F_{\varphi}(n)
&\ge
\inf_{m\in\{0,1,\ldots\}} \left\{L^2(m+1)^{-p}+\frac{m}{n}\right\}\\
&\asymp n^{-\frac{p}{p+1}}.
\annot{By balancing the two terms}
\end{align*}

\begin{itemize}[leftmargin=1em,itemsep=.45em,topsep=.35em]
\item \textbf{Sufficiency.}
Suppose $V_{\{A,B\}}(m\mid\varphi)=O(m)$.
Choose $m=\lceil n^{\frac{1}{p+1}}\rceil$. Then
\begin{align*}
F_{\varphi}(n)
&\le
L^2(m+1)^{-p}+\frac{V_{\{A,B\}}(m\mid\varphi)}{n}\\
&\lesssim
m^{-p}+\frac{m}{n}
\annot{By $V_{\{A,B\}}(m\mid\varphi)=O(m)$}\\
&\asymp
n^{-\frac{p}{p+1}}.
\annot{By $m=\lceil n^{\frac{1}{p+1}}\rceil$}
\end{align*}
Together with the lower bound,
\begin{align*}
R_{\{A,B\},\pi}^{\mathrm G}(n\mid\varphi)
\asymp n^{-\frac{p}{p+1}}.
\end{align*}

\item \textbf{Necessity.}
Suppose $R_{\{A,B\},\pi}^{\mathrm G}(n\mid\varphi)
\asymp n^{-\frac{p}{p+1}}$.
Then, for some $C>0$,
\begin{align}
F_{\varphi}(n)
\le Cn^{-\frac{p}{p+1}}.
\label{eqn:upper_bound}
\end{align}
Fix a large integer $m$.
We choose the budget so every cutoff below $m$ has truncation error greater than $F_\varphi(n_m)$.
Choose $K>0$ with $CK^{-\frac{p}{p+1}}<L^2$ and take an admissible budget $n_m$ with
\begin{align*}
Km^{p+1}\le n_m\le 2Km^{p+1}.
\end{align*}
For every cutoff $\ell<m$,
\begin{align*}
L^2w_{\ell+1}
&\ge L^2m^{-p}
\annot{Since $\ell<m$}\\
&> Cn_m^{-\frac{p}{p+1}}
\annot{Since $n_m\ge Km^{p+1}$ and $CK^{-\frac{p}{p+1}}<L^2$}\\
&\ge
F_{\varphi}(n_m).
\annot{By \eqref{eqn:upper_bound}}
\end{align*}
Since $V_{\{A,B\}}(\ell\mid\varphi)\ge\ell$, a minimizing cutoff exists.
Denote a minimizing cutoff by $m_*(n_m)$. The bound $L^2w_{\ell+1}>F_{\varphi}(n_m)$ for $\ell<m$ forces $m_*(n_m)\ge m$.
Monotonicity gives
\begin{align*}
V_{\{A,B\}}(m\mid\varphi)
&\le V_{\{A,B\}}(m_*(n_m)\mid\varphi)
\annot{By monotonicity}\\
&\le n_mF_{\varphi}(n_m)
\annot{By the definition of $F_{\varphi}$}\\
&\le Cn_m^{\frac{1}{p+1}}
\annot{By \eqref{eqn:upper_bound}}\\
&= O(m).
\annot{By $n_m\asymp m^{p+1}$}
\end{align*}
\end{itemize}
Together the two implications establish \eqref{eqn:mm_optimal_criterion}.
\end{proof}

\subsection{Proof of \texorpdfstring{\cref{thm:mm_sparsity_criterion}}{Optimal Minimax Scaling with Information Gaps}}
\label{apdix:mm_sparsity_criterion}
\vspace{0.3cm}
\begin{proof}
Fix an allocation $\pi$ and an orientation sequence $\varphi\in\{0,\frac{\pi}{2}\}^{\mathbb N}$, and set $\delta:=q-p>0$.
Fix an arbitrary constant $c\in(0,1)$.
We write $K_m:=|\mathcal C_m|$ and use $\Delta_c(m)$ from \cref{eqn:mm_local_deficiency_count}.

\paragraph{Cumulative Estimation Difficulty.}
For each block,
\begin{align*}
\frac{w_j}{\lambda_{j,-}(\varphi)}
&=\begin{cases}
j^\delta,&j\in\mathcal C,\\[3pt]
\displaystyle\frac{2}{1+j^{-\delta}},&j\notin\mathcal C,
\end{cases} \quad \text{with }
1\le\frac{2}{1+j^{-\delta}}\le2.
\end{align*}
Write $W(m):=\sum_{j\in\mathcal C_m}j^\delta$.
Each gap block contributes $j^\delta$, and each remaining
block contributes between $1$ and $2$.
Thus
\begin{align*}
V_{\{A,B\}}(m\mid\varphi) \ge \max\{W(m), m\}, \text{and} \quad V_{\{A,B\}}(m\mid\varphi) \le W(m) + 2m.
\end{align*}
Hence,
\begin{align}
\frac{1}{2}\bigl[m+W(m)\bigr]
\le V_{\{A,B\}}(m\mid\varphi)
\le 2\bigl[m+W(m)\bigr].
\label{eqn:mm_deficiency_cost}
\end{align}
These bounds give
\begin{align*}
V_{\{A,B\}}(m\mid\varphi)=O(m) \iff W(m)=O(m).
\end{align*}

\paragraph{Local Gap Count Criterion.}
Suppose $W(m)=O(m)$.
Every gap index in $(cm,m]$ has weight at least $(cm)^\delta$.
Thus
\begin{align*}
(cm)^\delta\Delta_c(m)
&\le\sum_{\substack{j\in\mathcal C\\cm<j\le m}}j^\delta\le W(m)=O(m)\implies
\Delta_c(m)=O(m^{1-\delta}).
\end{align*}

For the reverse implication, suppose $\Delta_c(m)=O(m^{1-\delta})$.
Enlarge $C>0$ to include the initial indices. Then $\Delta_c(m)\le C m^{1-\delta}$ for all $m\ge1$.
For fixed $m$, set $m_0:=m$, $m_{r+1}:=\lfloor c m_r\rfloor$, and let $J$ be the first index with $m_J=0$.
The intervals $(m_{r+1},m_r]$ partition $\{1,\ldots,m\}$, so
\begin{align*}
W(m)
&=\sum_{r=0}^{J-1}
\sum_{\substack{j\in\mathcal C\\m_{r+1}<j\le m_r}}j^\delta\\
&\le\sum_{r=0}^{J-1}m_r^\delta\Delta_c(m_r)
\annot{Since $j\le m_r$ on each interval}\\
&\le C\sum_{r=0}^{J-1}m_r
\annot{Since $\Delta_c(m_r)\le C m_r^{1-\delta}$}\\
&\le Cm\sum_{r\ge0}c^r=\frac{Cm}{1-c}.
\annot{Since $m_r\le c^r m$}
\end{align*}
Combining both directions with \cref{prp:mm_optimal_scaling_criterion} gives
\begin{align*}
R_{\{A,B\},\pi}^{\mathrm G}(n\mid\varphi)\asymp n^{-g^\star}
\iff W(m)=O(m)\iff\Delta_c(m)=O(m^{1-\delta}).
\end{align*}
If $\Delta_{c_0}(m)=O(m^{1-\delta})$ for one fixed $c_0\in(0,1)$, the equivalence above gives $W(m)=O(m)$.
Since $W(m)$ does not depend on $c$, the same equivalence gives $\Delta_c(m)=O(m^{1-\delta})$ for every fixed $c\in(0,1)$.

\paragraph{The Three Severity Regimes.}
We now apply \eqref{eqn:mm_sharp_sparsity} to the three ranges of $\delta$.
\begin{itemize}[leftmargin=1em,itemsep=.45em,topsep=.35em]
\item \textbf{Case $0<\delta<1$.}
The count bound and the same partition give
\begin{align*}
K_m=\sum_{r=0}^{J-1}\Delta_c(m_r)\le C\sum_{r=0}^{J-1}m_r^{1-\delta}\le C m^{1-\delta}\sum_{r\ge0}c^{r(1-\delta)}=O(m^{1-\delta}).
\end{align*}
In the other direction, $K_m=O(m^{1-\delta})$ implies
$\Delta_c(m)\le K_m=O(m^{1-\delta})$.
Since $\alpha_m=\frac{K_m}{m}$, this is equivalent to $\alpha_m=O(m^{-\delta})$.

\item \textbf{Case $\delta=1$.}
The criterion reduces to $\Delta_c(m)=O(1)$.
Thus the optimal risk scaling holds iff a common constant bounds the number of information gaps in each interval $(cm,m]$.

\item \textbf{Case $\delta>1$.}
The integer count bound $\Delta_c(m)=O(m^{1-\delta})$ forces $\Delta_c(m)=0$ for all large $m$.
Every $j\in\mathcal C$ satisfies $\Delta_c(j)\ge1$, so $\mathcal C$ is finite.
In the other direction, a finite $\mathcal C$ gives $\Delta_c(m)=0$ for all large $m$, and therefore satisfies the criterion.
\end{itemize}
This completes the proof. \end{proof}

\subsection{Proof of \texorpdfstring{\cref{cor:mm_polynomial_sparsity}}{Minimax Scaling under Polynomial Sparsity for Mild Gaps}}
\label{apdix:mm_polynomial_sparsity}
\vspace{0.3cm}
\begin{proof}
Fix an allocation $\pi$ and an orientation sequence $\varphi\in\{0,\frac{\pi}{2}\}^{\mathbb N}$.
Suppose $0<\delta=q-p<1$ and $\alpha_m\asymp m^{-\beta}$ with $0<\beta<1$.
Then $K_m=m\alpha_m\asymp m^{1-\beta}$. Set $W(m):=\sum_{j\in\mathcal C_m}j^\delta$.
By \cref{eqn:mm_deficiency_cost}, $V_{\{A,B\}}(m\mid\varphi)\asymp m+W(m)$.
Choose $c_0,C_0>0$ with
\begin{align*}
c_0m^{1-\beta}\le K_m\le C_0m^{1-\beta}
\end{align*}
for all large $m$.
Choose a fixed $\eta\in(0,1)$ with $C_0\eta^{1-\beta}\le \frac{c_0}{2}$.
For all large $m$,
\begin{align*}
K_m-K_{\lfloor\eta m\rfloor}
&\ge K_m-C_0(\eta m)^{1-\beta}\\
&\ge K_m-\frac{c_0}{2}m^{1-\beta}
\ge \frac{K_m}{2}
\ge \frac{c_0}{2}m^{1-\beta}.
\end{align*}
Thus at least half of the $K_m$ gaps lie in $(\eta m,m]$.
Each gap in this interval contributes at least $(\eta m)^\delta$ to $W(m)$.
\begin{align*}
W(m)
&\le m^\delta K_m
\le C_0m^{1-\beta+\delta}, \quad\text{and}\\
W(m)
&\ge(\eta m)^\delta
\bigl[K_m-K_{\lfloor\eta m\rfloor}\bigr]
\ge\frac{c_0\eta^\delta}{2}m^{1-\beta+\delta}.
\end{align*}
Set $\nu:=\max\{1,1-\beta+\delta\}=1+(\delta-\beta)_+$.
We obtain
\begin{align*}
V_{\{A,B\}}(m\mid\varphi)
&\asymp m+m^{1-\beta+\delta}\asymp m^\nu, \text{ and }\\
R_{\{A,B\},\pi}^{\mathrm G}(n\mid\varphi)
&\asymp\inf_{m\in\{0,1,\ldots\}}\left\{L^2(m+1)^{-p}+\frac{m^\nu}{n}\right\}
\annot{By \cref{lem:minimax_gaussian}}\\
&\asymp n^{-\frac{p}{p+\nu}}
\annot{By balancing at $m\asymp n^{\frac{1}{p+\nu}}$}\\
&=n^{-\frac{p}{p+1+(\delta-\beta)_+}}.
\end{align*}
For the infimum above, set $M=n^{\frac{1}{p+\nu}}$.
For $m<M$, the truncation term is at least $L^2(M+1)^{-p}\asymp M^{-p}$.
For $m\ge M$, the estimation term is at least $\frac{M^\nu}{n}=M^{-p}$.
The cutoff $m=\lceil M\rceil$ gives the matching upper bound of order $M^{-p}$.
Since $g^\star=\frac{p}{p+1}$, the rate above equals $n^{-g^\star}$ if and only if $\beta\ge\delta$.
\end{proof}

\subsection{Proof of \texorpdfstring{\cref{cor:mm_logarithmic_sparsity}}{Minimax Scaling under Logarithmic Sparsity for Critical Gaps}}
\label{apdix:mm_logarithmic_sparsity}
\vspace{0.3cm}
\begin{proof}
Fix an allocation $\pi$, take $\delta=1$ and $\gamma>0$, and let $\varphi\in\{0,\frac{\pi}{2}\}^{\mathbb N}$ have gap set $\mathcal C=\{\lceil\exp(r^{\frac{1}{\gamma}})\rceil:r\in\mathbb N\}$.
Set
\begin{align*}
a_r:=\exp(r^{\frac{1}{\gamma}}),
\quad
j_r:=\lceil a_r\rceil,\quad
W(m):=\sum_{j\in\mathcal C_m}j,
\quad
h:=(\gamma-1)_+.
\end{align*}
We first use the growth of $j_r$ to estimate the local gap counts, their cumulative contribution $W(m)$, and hence $V_{\{A,B\}}(m\mid\varphi)$.
We then balance the estimation cost $\frac{V_{\{A,B\}}(m\mid\varphi)}{n}$ against the truncation error in \cref{lem:minimax_gaussian} to obtain the risk for all $\gamma>0$.

\paragraph{Counting Gaps up to Block $m$.}
For real $x>0$,
\begin{align*}
\frac{\mathrm d}{\mathrm d x}\exp(x^{\frac{1}{\gamma}})
&=\frac{1}{\gamma}\exp(x^{\frac{1}{\gamma}})x^{\frac{1}{\gamma}-1}
\longrightarrow\infty.
\end{align*}
Thus $a_{r+1}-a_r>1$ for all large $r$, so $j_{r+1}>j_r$ throughout this range.
Any repeated indices affect the count by a fixed integer $d_\gamma\ge0$.
For integer $m$, we have $j_r\le m$ iff $a_r\le m$.
Hence, for all large $m$,
\begin{align*}
K_m = \lfloor(\log m)^\gamma\rfloor - d_\gamma &\implies K_m \asymp (\log m)^\gamma \\
&\implies \alpha_m = \frac{K_m}{m} \asymp \frac{(\log m)^\gamma}{m} \longrightarrow 0.
\end{align*}

\paragraph{Cumulative Estimation Difficulty.}
At $\delta=1$, every gap index $j$ contributes $j$ to the cumulative estimation difficulty, and each orthogonal block contributes between one and two.
The cumulative difficulty bound in \cref{apdix:mm_sparsity_criterion} gives
\begin{align*}
V_{\{A,B\}}(m\mid\varphi)&\asymp m+W(m).
\end{align*}

\begin{itemize}[leftmargin=1em,itemsep=.45em,topsep=.35em]
\item \textbf{Case $0<\gamma\le1$.}
Since $\frac{1}{\gamma}\ge1$, the increments satisfy
\begin{align*}
(r+1)^{\frac{1}{\gamma}} - r^{\frac{1}{\gamma}} \ge 1 \implies a_{r+1} \ge e a_r.
\end{align*}
For large integer $m$, put
$N_m:=\lfloor(\log m)^\gamma\rfloor$.
Using $j_r\le a_r+1\le2a_r$, we obtain
\begin{align*}
W(m)
&\le\sum_{r=1}^{N_m}j_r\le2\sum_{r=1}^{N_m}a_r\\
&\le2a_{N_m}\sum_{k\ge0}e^{-k}
\annot{Since $a_{r+1}\ge e a_r$}\\
&\le\frac{2m}{1-e^{-1}}.
\annot{Since $a_{N_m}\le m$}
\end{align*}
Together with $V_{\{A,B\}}(m\mid\varphi)\ge m$, this gives
$V_{\{A,B\}}(m\mid\varphi)\asymp m$.

\item \textbf{Case $\gamma>1$.}
Fix $c\in(0,1)$.
The count formula gives
\begin{align*}
\Delta_c(m)
&=K_m-K_{\lfloor cm\rfloor}\\
&=(\log m)^\gamma-(\log\lfloor cm\rfloor)^\gamma+O(1)\\
&=\gamma\xi_m^{\gamma-1}
\log\frac{m}{\lfloor cm\rfloor}+O(1),
\annot{By the mean value theorem}
\end{align*}
where $\log\lfloor cm\rfloor\le\xi_m\le\log m$.
Since $\frac{\xi_m}{\log m}\to1$ and
$\log(\frac{m}{\lfloor cm\rfloor})\to\log(\frac{1}{c})>0$,
\begin{align*}
\Delta_c(m)
&\sim\gamma\log(\frac{1}{c})(\log m)^{\gamma-1}.
\end{align*}
The $O(1)$ term is negligible because $\gamma>1$.
Every gap index in $(cm,m]$ has weight at least $cm$, so
\begin{align*}
W(m)&\ge cm\Delta_c(m)
\gtrsim m(\log m)^{\gamma-1}.
\end{align*}

For the upper bound, choose $C>0$ with $\Delta_c(m)\le C[\log(e m)]^{\gamma-1}$ for every integer $m\ge1$.
Set $m_0:=m$, $m_{\ell+1}:=\lfloor c m_\ell\rfloor$, and let $J$ be the first index with $m_J=0$.
Then
\begin{align*}
W(m)
&=\sum_{\ell=0}^{J-1} \sum_{\substack{j\in\mathcal C\\m_{\ell+1}<j\le m_\ell}}j\\
&\le\sum_{\ell=0}^{J-1}m_\ell\Delta_c(m_\ell)
\annot{Since $j\le m_\ell$ on each interval}\\
&\le C\sum_{\ell=0}^{J-1} m_\ell[\log(e m_\ell)]^{\gamma-1}\\
&\le Cm[\log(e m)]^{\gamma-1}\sum_{\ell\ge0}c^\ell
\annot{Since $m_\ell\le c^\ell m$ and $\gamma>1$}\\
&=\frac{C}{1-c}m[\log(e m)]^{\gamma-1}.
\end{align*}
\end{itemize}
Combining the two cases and adjusting scaling constants for small $m$ gives
\begin{align*}
V_{\{A,B\}}(m\mid\varphi)&\asymp m[\log(e m)]^h,
\quad m\ge1.
\end{align*}

\paragraph{Minimax Risk.}
For large $n$, define the real cutoff scale
\begin{align*}
M_n:=\left(\frac{n}{(\log n)^h}\right)^{\frac{1}{p+1}}, \quad
\log M_n =\frac{\log n-h\log\log n}{p+1}
\asymp\log n.
\end{align*}
Write
\begin{align*}
A_n&:=n^{-g^\star}(\log n)^{g^\star h},
\quad g^\star=\frac{p}{p+1}.
\end{align*}
The truncation error and estimation cost at this scale satisfy
\begin{align*}
\begin{cases}
M_n^{-p} = A_n,\\[4pt]
\frac{M_n[\log(e M_n)]^h}{n} \asymp A_n,
\end{cases}  \implies M_n^{-p} + \frac{M_n[\log(e M_n)]^h}{n} \asymp A_n.
\end{align*}
Choose the integer cutoff $m_n:=\lceil M_n\rceil$.
The minimax characterization yields
\begin{align*}
R_{\{A,B\},\pi}^{\mathrm G}(n\mid\varphi)
&\lesssim L^2(m_n+1)^{-p}+\frac{V_{\{A,B\}}(m_n\mid\varphi)}{n}
\annot{By \cref{lem:minimax_gaussian}}\\
&\lesssim A_n.
\annot{Since $V_{\{A,B\}}(m_n\mid\varphi)\asymp m_n[\log(em_n)]^h$ and $m_n\asymp M_n$}
\end{align*}

For the matching lower bound, consider any integer cutoff $m\ge0$.
If $m<M_n$, then
\begin{align*}
L^2(m+1)^{-p}+\frac{V_{\{A,B\}}(m\mid\varphi)}{n}
&\ge L^2(M_n+1)^{-p}\asymp A_n.
\end{align*}
If $m\ge M_n$, then
\begin{align*}
L^2(m+1)^{-p}+\frac{V_{\{A,B\}}(m\mid\varphi)}{n}
&\gtrsim\frac{m[\log(e m)]^h}{n}\\
&\ge\frac{M_n[\log(e M_n)]^h}{n}
\annot{By monotonicity and $h\ge0$}\\
&\asymp A_n.
\end{align*}
Taking the infimum over all cutoffs and applying
\cref{lem:minimax_gaussian} gives the lower bound of scaling $A_n$.
Therefore
\begin{align*}
R_{\{A,B\},\pi}^{\mathrm G}(n\mid\varphi)
&\asymp n^{-g^\star}
(\log n)^{g^\star(\gamma-1)_+}.
\end{align*}
The logarithm of the factor $(\log n)^{g^\star(\gamma-1)_+}$ is $o(\log n)$, so the exponent is $g^\star$ for every $\gamma>0$.
The factor equals one for $0<\gamma\le1$ and diverges for $\gamma>1$.
Hence \eqref{eqn:mm_logarithmic_sparsity_rate} gives the optimal scaling $n^{-g^\star}$ if and only if $0<\gamma\le1$.
\end{proof}

\subsection{Proof of \texorpdfstring{\cref{cor:mm_recurring_deficiencies}}{Infinitely Many Severe Gaps Prevent Minimax Scaling}}
\label{apdix:mm_recurring_deficiencies}
\vspace{0.3cm}
\begin{proof}
Fix an allocation $\pi$ and an orientation sequence $\varphi\in\{0,\frac{\pi}{2}\}^{\mathbb N}$ with $\delta>1$ and an infinite gap set $\mathcal C$.
Take admissible budgets $n_j\asymp j^q$ for $j\in\mathcal C$.
Since $b_j=j^{-q}$, we have $n_jb_j\asymp1$.
Fix a gap index $j\in\mathcal C$ and consider any cutoff $m$.
\begin{itemize}[leftmargin=1em,itemsep=.35em,topsep=.3em]
\item If $m<j$, the truncation error satisfies
$L^2w_{m+1}\ge L^2j^{-p}$.
\item If $m\ge j$, the estimation cost includes the contribution from block $j$, so
\begin{align*}
\frac{V_{\{A,B\}}(m\mid\varphi)}{n_j}
&\ge \frac{j^\delta}{n_j}
\asymp j^{\delta-q}
= j^{-p}.
\end{align*}
\end{itemize}
Every cutoff therefore has cost at least a constant times $j^{-p}$.
By \cref{lem:minimax_gaussian},
\begin{align*}
R_{\{A,B\},\pi}^{\mathrm G}(n_j\mid\varphi)
&\gtrsim\inf_{m\in\{0,1,\ldots\}}
\left\{L^2w_{m+1}+\frac{V_{\{A,B\}}(m\mid\varphi)}{n_j}\right\}\\
&\gtrsim j^{-p}\asymp n_j^{-\frac{p}{q}}.
\end{align*}
Since $\mathcal C$ is infinite, its indices and the corresponding budgets have an unbounded subsequence.
Taking logarithms gives
\begin{align*}
& ~ \frac{-\log R_{\{A,B\},\pi}^{\mathrm G}(n_j\mid\varphi)}{\log n_j}
\le \frac{p}{q} + O\!\left(\frac{1}{\log n_j}\right) \\
& ~ \implies \liminf_{n\to\infty} \frac{-\log R_{\{A,B\},\pi}^{\mathrm G}(n\mid\varphi)}{\log n}
\le \frac{p}{q} < \frac{p}{p+1} = g^\star,
\end{align*}
where the strict inequality uses $q=p+\delta>p+1$.
This completes the proof. \end{proof}

\subsection{Proof of \texorpdfstring{\cref{prp:binary_transfer}}{Bayes Learning-Curve Equivalence}}
\label{apdix:binary_transfer}
\vspace{0.3cm}
\begin{proof}
Fix a source collection $\mathcal S$, its orientations $\Phi$, and an allocation $\pi$.
Set $k:=|\mathcal S|$ and first use uniform allocation.
All expectations condition on $\Phi$.
The subscript $\theta$ also conditions on the task.
Unsubscripted expectations average $\theta\sim\Pi$ and $\mathcal D^{\mathrm{uniform}}_n\mid\theta,\Phi$.

\paragraph{Spectral Decomposition.}
For each source and training pair,
\begin{align*}
x_{S,t}&\sim N(0,\Sigma_S(\Phi)),\quad
\Pr_\theta(y_{S,t}=1\mid x_{S,t})=\sigma(\langle\theta,x_{S,t}\rangle_{\mathcal H}),\quad
x_{\rm test}\sim N(0,Q).
\end{align*}
The training pairs and test input are independent given $\theta$.
The mixture covariance under uniform allocation and its ordered block eigenvalues are defined by
\begin{align*}
& ~ M := \frac{1}{k}\sum_{S\in\mathcal S}\Sigma_S(\Phi), \quad
M(j) := \frac{1}{k}\sum_{S\in\mathcal S}\Sigma_S(j;\Phi), \quad \lambda_{j,r} := \lambda_{j,r}(\Phi,\mathrm{uniform}),
\end{align*}
and satisfy $b_j \le \lambda_{j,r} \le w_j$.
Each $M(j)$ is real symmetric.
Choose a blockwise orthonormal eigenbasis $e_i$ of $M$, indexed by $i=(j,r)$.
Write
\begin{align*}
\lambda_i&:=\lambda_{j,r},
\quad w_i:=w_j,
\quad \tau_i:=\tau_j,\\
\theta_i&:=\langle e_i,\theta\rangle\implies \mathbb E_\Pi[\theta_i^2]=\frac{\tau_i^2}{8}.
\end{align*}
Rotational symmetry preserves these prior variances and test weights.
\begin{align*}
\|\hat\theta-\theta\|_Q^2
&=\sum_i w_i(\hat\theta_i-\theta_i)^2.
\end{align*}

\paragraph{Moment Calibration.}
Set $V=L^2$.
Since $\|\Sigma_S\|_{\mathrm{op}}=1$ and $\|\theta\|\le L$,
\begin{align*}
v_S:=\langle\theta,\Sigma_S\theta\rangle\le V.
\end{align*}
For $G\sim N(0,1)$ and $v\in[0,V]$, define
\begin{align*}
& h(v)=\mathbb E[\sigma'(\sqrt{v}G)],\quad h_2(v)=\mathbb E[G^2\sigma'(\sqrt{v}G)], \quad F(v)=v h(v)^2.
\end{align*}
Continuity and positivity on $[0,V]$ give
\begin{align*}
h_*:=\min_{0\le v\le V}h(v)>0.
\end{align*}
Gaussian integration by parts over finite coordinate sets gives
\begin{align}
& \mathbb E_\theta[(y-\frac{1}{2})x\mid S]
   =h(v_S)\Sigma_S\theta.
\label{eqn:binary_proof_moment}
\end{align}
Finite trace and $|y-\frac{1}{2}|=\frac{1}{2}$ place both sides in $\mathcal H$.
Dividing each source moment by $h(v_S)$ and averaging gives $M\theta$.

To estimate the unknown factor $h(v_S)$, we first estimate $F(v_S)$ from the calibration data.
We project this estimate onto $[0,F(V)]$, apply $F^{-1}$ to estimate $v_S$, and then apply $h$.
To invert $F$, use Gaussian integration by parts for $v>0$:
\begin{align*}
\sqrt{v}h(v)
 &= \mathbb E[G(\sigma(\sqrt{v}G)-\frac{1}{2})].
\annot{By Gaussian integration by parts}
\end{align*}
Differentiating the square of this expression gives
\begin{align*}
F'(v)
&= 2\sqrt{v}h(v) \frac{\mathbb E[G^2\sigma'(\sqrt{v}G)]}{2\sqrt{v}}\\
&= h(v)h_2(v).
\annot{By the definitions of $h$ and $h_2$}
\end{align*}
Continuity extends this identity to $v=0$.
The positive minimum of $F'$ makes $F^{-1}$ Lipschitz on $[0,F(V)]$.

To bound the change in $h$, differentiate for $v>0$:
\begin{align*}
h'(v)
&=\frac{1}{2\sqrt v}\mathbb E_G[G\sigma''(\sqrt v G)]
\annot{By differentiation under the expectation}\\
&=\frac{1}{2}\mathbb E_G[\sigma'''(\sqrt v G)].
\annot{By Gaussian integration by parts}
\end{align*}
Since $\sigma'''$ is bounded, $h'$ is bounded on $(0,V]$.
Continuity at zero extends the Lipschitz bound to $[0,V]$.

\paragraph{Prediction Risk Bounds.}
\begin{itemize}[leftmargin=1.5em,itemsep=1em,topsep=0.5em]
\item \textbf{Lower Bound.}\par
\textit{From Prediction Risk to Errors in the Prediction Coefficients.}
Consider any learning algorithm and set $\widehat p=p_{\hat\theta}$.
Define the standardized test coordinates and prediction coefficients:
\begin{align*}
& ~ Z_i := \frac{\langle e_i,x_{\mathrm{test}}\rangle}{\sqrt{w_i}},
\,\,\,\, b_i(\theta) := \mathbb E_{x_{\mathrm{test}}}\!\left[\left(p_\theta(x_{\mathrm{test}})-\frac{1}{2}\right)Z_i\right], \,\,\,\,
\widehat b_i := \mathbb E_{x_{\mathrm{test}}}\!\left[\left(\widehat p(x_{\mathrm{test}})-\frac{1}{2}\right)Z_i\right].
\end{align*}
The $Z_i$ are orthonormal in $L^2(N(0,Q))$.
Both coefficients have absolute value at most $\frac{1}{2}\mathbb E[|Z_i|]$.

For $m\ge1$, let $\mathcal J_m:=\{1,\ldots,m\}\times\{1,2\}$.
Then
\begin{align*}
\mathbb E[\ell_{\mathrm N}(\hat\theta,\theta)]
&\ge 2\mathbb E\left[\mathbb E_{x_{\rm test}}\left[(\widehat p(x_{\rm test})-p_\theta(x_{\rm test}))^2\right]\right]
\annot{By Pinsker's inequality at each test context}\\
&\ge 2\sum_{i\in\mathcal J_m}\mathbb E[(\widehat b_i-b_i(\theta))^2].
\annot{By Bessel's inequality}
\end{align*}

\textit{A Lower Bound on the Derivative of the Prediction Coefficient.}
Set
\begin{align*}
T:=\langle\theta,x_{\rm test}\rangle,\quad
v:=\langle\theta,Q\theta\rangle\le V.
\end{align*}
Since $\sigma'\le\frac{1}{4}$, Gaussian second moments justify differentiation under the expectation:
\begin{align*}
\partial_i b_i(\theta)
&= \sqrt{w_i}\mathbb E_{x_{\rm test}}[Z_i^2\sigma'(T)].
\annot{By differentiating with respect to $\theta_i$}
\end{align*}
Fix $\theta$ in the support of $\Pi$.
For $v>0$, set $\omega_i:=\frac{w_i\theta_i^2}{v}\in[0,1]$.
Under the test distribution, $(Z_i,T)$ is a centered Gaussian pair with $\mathrm{Cov}_\theta(Z_i,T)=\sqrt{w_i}\theta_i$.
Thus
\begin{align*}
\mathbb E_\theta[Z_i^2\mid T]
&=\mathrm{Var}_\theta(Z_i\mid T)
  +\bigl(\mathbb E_\theta[Z_i\mid T]\bigr)^2\\
&=1-\omega_i+\omega_i\frac{T^2}{v}.
\annot{By Gaussian conditioning}
\end{align*}
It follows that
\begin{align*}
\mathbb E_{x_{\mathrm{test}}}[Z_i^2\sigma'(T)]
&=\mathbb E_{x_{\mathrm{test}}}\!\left[
\left(1-\omega_i+\omega_i\frac{T^2}{v}\right)\sigma'(T)
\right]
\annot{By conditioning on $T$}\\
&=(1-\omega_i)h(v)+\omega_i h_2(v)
\annot{Since $\frac{T}{\sqrt v}\sim N(0,1)$}\\
&\ge c_*,
\end{align*}
where $c_*:=\min_{0\le u\le V}\min\{h(u),h_2(u)\}>0$ by positivity and continuity of $h,h_2$ on $[0,V]$.
At $v=0$, the expectation is $\frac{1}{4}$.
Thus $\partial_i b_i(\theta)\ge c_*\sqrt{w_i}$ throughout the prior support.

\textit{A Lower Bound on the Mean Squared Error of $\widehat b_i$.}
For $i=(j,r)$, \eqref{eqn:prior_information} gives
$\mathbb E_\Pi[(\partial_i\log p_j)^2]=12\tau_j^{-2}$.
Let $L_i$ be the coordinate score of the conditional training likelihood. For the independent binary observations,
\begin{align*}
\mathbb E_\theta[L_i^2]
&= \sum_{S\in\mathcal S}\sum_{t=1}^{\frac{n}{k}} \mathbb E_\theta\left[\sigma'(\langle\theta,x_{S,t}\rangle)\langle e_i,x_{S,t}\rangle^2\right]
\\
&\le \frac{1}{4}\sum_{S\in\mathcal S}\frac{n}{k}\langle e_i,\Sigma_Se_i\rangle
\annot{Since $\sigma'\le\frac{1}{4}$}\\
&= \frac{n \lambda_i}{4}.
\end{align*}
The likelihood score has conditional mean zero.
Hence
\begin{align*}
J_i:=\partial_i\log p_j+L_i\implies\mathbb E[J_i^2]\le12\tau_j^{-2}+\frac{n\lambda_i}{4}.
\end{align*}

Fix the other blocks and integrate by parts in $\theta_i$ over block $j$.
The boundary term vanishes because the block density is zero on the boundary.
For fixed training data, $\widehat b_i$ does not depend on $\theta_i$.
Averaging over the other blocks gives
\begin{align*}
\mathbb E[(\widehat b_i-b_i(\theta))J_i]
&= \mathbb E[\partial_i b_i(\theta)].
\annot{By integration by parts in block $j$}
\end{align*}
Hence
\begin{align*}
\mathbb E[(\widehat b_i-b_i(\theta))^2]
&\ge \frac{(\mathbb E[\partial_i b_i(\theta)])^2}{\mathbb E[J_i^2]}
\annot{By Cauchy-Schwarz inequality}\\
&\ge \frac{c_*^2w_i}{\frac{n \lambda_i}{4}+12\tau_i^{-2}}.
\annot{Since $\partial_i b_i(\theta)\ge c_*\sqrt{w_i}$ and $\mathbb E[J_i^2]\le \frac{n\lambda_i}{4}+12\tau_i^{-2}$}
\end{align*}
The argument uses the joint block density and permits dependence between coordinates.
For every algorithm and every $m$, summing the coordinate bounds over $i\in\mathcal J_m$ and applying Bessel's inequality gives a lower bound independent of the algorithm.
Taking the infimum over algorithms and then letting $m\to\infty$ gives
\begin{align*}
B_{\mathcal S,\mathrm{uniform}}^{\mathrm N}(n\mid\Phi)
&=\inf_{\mathrm{Alg}}\mathbb E[\ell_{\mathrm N}(\hat\theta,\theta)]\\
&\ge2c_*^2\lim_{m\to\infty}\sum_{i\in\mathcal J_m}\frac{w_i}{\frac{n\lambda_i}{4}+12\tau_i^{-2}}
\annot{Since $\mathbb E[(\widehat b_i-b_i(\theta))^2]\ge\frac{c_*^2w_i}{\frac{n\lambda_i}{4}+12\tau_i^{-2}}$}\\
&=2c_*^2\sum_i\frac{w_i}{\frac{n\lambda_i}{4}+12\tau_i^{-2}}\\
&\ge\frac{c_*^2}{6}\sum_i\frac{w_i}{n\lambda_i+\tau_i^{-2}}.
\annot{By $\frac{n\lambda_i}{4}+12\tau_i^{-2}\le12(n\lambda_i+\tau_i^{-2})$}
\end{align*}

\item \textbf{Upper Bound.}\par
\textit{Calibration Estimate.}
Take an admissible uniform-allocation budget $n\ge4k$.
For each source, use
\begin{align*}
& ~ \begin{cases}
N_S:=\lfloor \frac{n}{2k}\rfloor\ge2
&\text{for calibration},\\[4pt]
T_S:=\frac{n}{k}-N_S
&\text{for fitting}.
\end{cases}
\end{align*}
We split $\mathcal D^{\mathrm{uniform}}_n$ into the calibration and fitting subsets:
\begin{align*}
\mathcal D_{\mathrm{cal}}
&:=\{(x_{S,t},y_{S,t}):S\in\mathcal S,\ 1\le t\le N_S\},\\
\mathcal D_{\mathrm{fit}}
&:=\{(x_{S,t},y_{S,t}):S\in\mathcal S,\ N_S<t\le N_S+T_S\}.
\end{align*}
Given $\theta$, these datasets are independent.
For fixed $k$, each source contributes $N_S\asymp n$ calibration samples and $T_S\asymp n$ fitting samples.
Set $K=\lceil n^{\frac{1}{2p}}\rceil$; the subscript $\le K$ retains the first $K$ blocks.

\begin{align}
& W_{S,t}:=(y_{S,t}-\frac{1}{2})\Sigma_{S,\le K}^{-\frac{1}{2}}x_{S,t,\le K},
\quad 1\le t\le N_S,\notag
\\
& U_S:=\frac{1}{N_S(N_S-1)}
\sum_{t\ne u}\langle W_{S,t},W_{S,u}\rangle.
\label{eqn:binary_calibration_statistic}
\end{align}
For $t\ne u$, independence given $\theta$ gives $\mathbb E_\theta[\langle W_{S,t},W_{S,u}\rangle]=\|\mathbb E_\theta[W_{S,t}]\|^2$.
Set $v_{S,K}:=\theta_{\le K}^\top\Sigma_{S,\le K}\theta_{\le K}$.
\begin{itemize}
\item \textbf{Truncation Bias.}
The moment identity and independence give $\mathbb E_\theta[U_S]=h(v_S)^2v_{S,K}$.
Since $F(v_S)=h(v_S)^2v_S$, the truncation bias satisfies
\begin{align*}
0\le F(v_S)-\mathbb E_\theta[U_S]
&=h(v_S)^2(v_S-v_{S,K})\\
&\le \frac{L^2}{16}(K+1)^{-p}.
\annot{Since $h(v_S)\le\frac{1}{4}$ and $v_S-v_{S,K}\le L^2(K+1)^{-p}$}
\end{align*}
\item \textbf{Variance.}
Set
\begin{align*}
\mu_S:=\mathbb E_\theta[W_{S,t}],\quad\Xi_S:=\mathrm{Cov}_\theta(W_{S,t}).
\end{align*}
Since $(y-\frac{1}{2})^2=\frac{1}{4}$,
\begin{align*}
& ~ \begin{cases}
\mathbb E_\theta[W_{S,t}W_{S,t}^\top] = \frac{I_{2K}}{4}
\implies \Xi_S \preceq \frac{I_{2K}}{4}, \\[4pt]
\|\mu_S\|^2 = h(v_S)^2v_{S,K} \le \frac{V}{16}.
\end{cases}
\end{align*}
Write $N=N_S$ and $\xi_t=W_{S,t}-\mu_S$.
Expanding the statistic gives
\begin{align*}
U_S-\|\mu_S\|^2
&=\frac{2}{N}\sum_{t=1}^N\langle\mu_S,\xi_t\rangle
+\frac{2}{N(N-1)}\sum_{1\le t<u\le N}\langle\xi_t,\xi_u\rangle.
\end{align*}
For two distinct pairs, at least one centered vector appears once in the product of the two inner products.
Conditioning on the other vectors gives expectation zero.
The same argument gives zero covariance between the linear and quadratic sums.
Since $\mathbb E_\theta[\langle\xi_t,\xi_u\rangle^2]=\mathrm{tr}(\Xi_S^2)$ for $t\ne u$, we obtain
\begin{align*}
\mathrm{Var}_\theta(U_S)&= \frac{4\mu_S^\top\Xi_S\mu_S}{N_S} +\frac{2\mathrm{tr}(\Xi_S^2)}{N_S(N_S-1)}\\
&\le C\left(N_S^{-1}+K N_S^{-2}\right).
\annot{Since $\|\mu_S\|^2\le\frac{V}{16}$, $\Xi_S\preceq\frac{I_{2K}}{4}$, and $N_S\ge 2$}
\end{align*}
\end{itemize}
Combining the two bounds gives
\begin{align*}
\mathbb E_\theta[|U_S-F(v_S)|^2]
&=\mathrm{Var}_\theta(U_S)
  +\bigl(\mathbb E_\theta[U_S]-F(v_S)\bigr)^2\\
&\lesssim n^{-1}+Kn^{-2}+K^{-2p}
\annot{Since $N_S\asymp n$}\\
&\lesssim \frac{1}{n}.
\annot{Since $K=\lceil n^{\frac{1}{2p}}\rceil$ and $p>1$}
\end{align*}
Project $U_S$ onto $[0,F(V)]$ to obtain $\widetilde U_S$.
Set $\widehat h_S=h(F^{-1}(\widetilde U_S))$.

Since $F(v_S)\in[0,F(V)]$, projection gives $|\widetilde U_S-F(v_S)|\le|U_S-F(v_S)|$.
The Lipschitz bound for $h\circ F^{-1}$ and $\widehat h_S\ge h_*$ give
\begin{align*}
\left|\frac{h(v_S)}{\widehat h_S}-1\right|
&\le \frac{|h(v_S)-\widehat h_S|}{h_*}
\le C|U_S-F(v_S)|.
\end{align*}
Squaring and taking expectations gives
\begin{align}
\widehat h_S\ge h_*,\quad
\sup_{\|\theta\|\le L}\mathbb E_\theta[\Delta_S^2]\le \frac{C}{n}, \quad
\Delta_S:=\frac{h(v_S)}{\widehat h_S}-1.
\label{eqn:binary_calibration_bound}
\end{align}
For every $\Phi$, whitening $x_{S,t,\le K}$ by $\Sigma_{S,\le K}^{-\frac{1}{2}}$ in \eqref{eqn:binary_calibration_statistic} gives $\Xi_S\preceq\frac{1}{4}I_{2K}$, and the spectral bound gives $v_S-v_{S,K}\le L^2(K+1)^{-p}$.
The lower bound $h_*$ and the Lipschitz constants for $h$ and $F^{-1}$ depend on $L$ alone, so the constant $C$ in \eqref{eqn:binary_calibration_bound} is independent of $\Phi$.

\textit{Coordinate Estimation.}
Retain
\begin{align}
\mathcal I_n=\{i:n \lambda_i\tau_i^2\ge1\}.
\label{eqn:binary_retained}
\end{align}
For $i=(j,r)$, we have $\lambda_i\le j^{-p}$ and $\tau_i^2=c_\tau j^{-s}$ with $c_\tau=\frac{L^2}{\zeta(s)}$.
Thus $\mathcal I_n$ is finite.
The fitting pairs define
\begin{align*}
& \widehat u_S=\frac{1}{T_S}\sum_{t=N_S+1}^{N_S+T_S}\left(y_{S,t}-\frac{1}{2}\right)x_{S,t},
\\
& \hat\theta_i
=\frac{1}{k \lambda_i}\sum_{S\in\mathcal S} \frac{\langle e_i,\widehat u_S\rangle}{\widehat h_S} \quad(i\in\mathcal I_n),\quad
\hat\theta_i=0\quad(i\notin\mathcal I_n).
\end{align*}

Since $(y-\frac{1}{2})^2=\frac{1}{4}$ and the fitting pairs are independent given $\theta$, we obtain
\begin{align*}
\mathrm{Cov}_\theta(\widehat u_S)
\preceq\frac{\Sigma_S}{4T_S}.
\end{align*}
Fix $i\in\mathcal I_n$.
Conditioning on $\mathcal D_{\mathrm{cal}}$ fixes every $\widehat h_S$.
\begin{itemize}[leftmargin=1em,itemsep=.25em,topsep=.25em]
\item \textbf{Conditional Variance.}
\begin{align*}
\mathrm{Var}_\theta(\hat\theta_i\mid\mathcal D_{\mathrm{cal}})
&\le \frac{1}{2h_*^2 n k \lambda_i^2}\sum_{S\in\mathcal S}\langle e_i,\Sigma_Se_i\rangle
\annot{By independence, $\widehat h_S\ge h_*$, and $T_S\ge\frac{n}{2k}$}\\
&= \frac{1}{2h_*^2 n \lambda_i}.
\annot{Since $\frac{1}{k}\sum_S\Sigma_S=M$}
\end{align*}

\item \textbf{Squared Calibration Bias.}
The conditional bias is
$b_i^{\mathrm{cal}}=(k \lambda_i)^{-1}\sum_S \Delta_S\langle e_i,\Sigma_S\theta\rangle$.
Applying Cauchy-Schwarz to $\Sigma_S^{1/2}e_i$ and $\Sigma_S^{1/2}\theta$ gives
$|\langle e_i,\Sigma_S\theta\rangle|^2\le V\langle e_i,\Sigma_Se_i\rangle$.
Hence
\begin{align*}
\mathbb E_\theta[|b_i^{\mathrm{cal}}|^2]
&\le \frac{1}{k \lambda_i^2}\sum_{S\in\mathcal S}
\mathbb E_\theta[\Delta_S^2]|\langle e_i,\Sigma_S\theta\rangle|^2 \annot{By convexity of the squared absolute value}\\
&\le \frac{CV}{n k \lambda_i^2}
\sum_{S\in\mathcal S}\langle e_i,\Sigma_Se_i\rangle
\annot{By \eqref{eqn:binary_calibration_bound} and Cauchy-Schwarz inequality}\\
&\le \frac{C}{n\lambda_i}.
\annot{Since $\frac{1}{k}\sum_{S\in\mathcal S}\langle e_i,\Sigma_Se_i\rangle=\lambda_i$}
\end{align*}
\end{itemize}
Combining the conditional variance and squared bias bounds gives
\begin{align}
\sup_{\|\theta\|\le L}
\mathbb E_\theta[(\hat\theta_i-\theta_i)^2]
\le \frac{C}{n\lambda_i},
\qquad i\in\mathcal I_n.
\label{eqn:binary_coord_mse}
\end{align}

Let $\ell(u)=\log(1+e^u)$ and predict
$\widehat p(x)=\sigma(\langle\hat\theta,x\rangle)$.
The Bernoulli likelihood identity and Taylor's theorem with $\ell''\le\frac{1}{4}$ give
\begin{align}
D_{\mathrm{KL}}\bigl(\mathrm{Bernoulli}(\sigma(u))\,\|\,\mathrm{Bernoulli}(\sigma(v))\bigr)
&=\ell(v)-\ell(u)-\ell'(u)(v-u)\notag\\
&\le\frac{(v-u)^2}{8}.
\label{eqn:bernoulli_kl_quadratic}
\end{align}
Write $\|v\|_Q^2=\langle v,Qv\rangle$.
Averaging this bound over the test context, training pairs,
and prior yields
\begin{align*}
B_{\mathcal S,\mathrm{uniform}}^{\mathrm N}(n\mid\Phi)
&\le \frac{1}{8}\mathbb E_\Pi\left[\mathbb E_\theta
\left[\|\hat\theta-\theta\|_Q^2\right]\right]
\annot{By \eqref{eqn:bernoulli_kl_quadratic} and the test covariance $Q$}\\
&\le C\sum_{i\in\mathcal I_n}\frac{w_i}{n \lambda_i}+\frac{1}{64}\sum_{i\notin\mathcal I_n}w_i\tau_i^2 \annot{By \eqref{eqn:binary_coord_mse} and $\mathbb E_\Pi[\theta_i^2]=\frac{\tau_i^2}{8}$}\\
&\le C\sum_i\frac{w_i}{n \lambda_i+\tau_i^{-2}}.
\annot{Since $n\lambda_i\tau_i^2\ge 1$ on $\mathcal I_n$ and $<1$ on $\mathcal I_n^c$}
\end{align*}
For admissible $n<4k$, the constant predictor $\widehat p(x)=\frac{1}{2}$ has excess log loss at most $\log 2$.
Since $\lambda_{1,1}\le w_1$, the $i=(1,1)$ term gives $\sum_i\frac{w_i}{n\lambda_i+\tau_i^{-2}}\ge\frac{w_1}{4kw_1+\tau_1^{-2}}>0$ for all $n<4k$ and all $\Phi$, so a larger constant $C$ covers these budgets.

\end{itemize}

\paragraph{Profile Comparison.}
To express the binary risk bound in the form used in \cref{lem:gaussian_profile}, we apply the same comparison to each coordinate:
\begin{align*}
\frac{1}{n\lambda_{j,r}(\Phi,\pi)+\tau_j^{-2}}
\le\min\left\{\tau_j^2,\frac{1}{n\lambda_{j,r}(\Phi,\pi)}\right\}\le\frac{2}{n\lambda_{j,r}(\Phi,\pi)+\tau_j^{-2}}.
\end{align*}
The sums converge because $\sum_j w_j\tau_j^2<\infty$.

\paragraph{Allocation Comparison.}
Set
\begin{align*}
\pi_*:=\min_{S\in\mathcal S}\pi_S,\quad n_-:=k\lfloor\frac{\pi_*n}{2}\rfloor\asymp n.
\end{align*}
For large admissible $n$,
\begin{align*}
B_{\mathcal S,\mathrm{uniform}}^{\mathrm N}(kn\mid\Phi)
&\le B_{\mathcal S,\pi}^{\mathrm N}(n\mid\Phi)\\
&\le B_{\mathcal S,\mathrm{uniform}}^{\mathrm N}(n_-\mid\Phi).
\annot{By subsampling}
\end{align*}
For every $c>0$,
\begin{align}
\min\{1,c^{-1}\}\sum_i\frac{w_i}{n\lambda_i+\tau_i^{-2}}
\le\sum_i\frac{w_i}{cn\lambda_i+\tau_i^{-2}}\le\max\{1,c^{-1}\}\sum_i\frac{w_i}{n\lambda_i+\tau_i^{-2}}.
\label{eqn:binary_budget_profile}
\end{align}
We compare the uniform-allocation risks at budgets $n_-$ and $kn$.
\begin{align*}
B_{\mathcal S,\mathrm{uniform}}^{\mathrm N}(n_-\mid\Phi)
&\lesssim \sum_i \frac{w_i}{n_-\lambda_i+\tau_i^{-2}}
\annot{By the uniform-allocation upper bound}\\
&\lesssim \sum_i \frac{w_i}{kn\lambda_i+\tau_i^{-2}}
\annot{By \eqref{eqn:binary_budget_profile} with $c=\frac{kn}{n_-}\asymp1$}\\
&\lesssim B_{\mathcal S,\mathrm{uniform}}^{\mathrm N}(kn\mid\Phi).
\annot{By the uniform-allocation lower bound}
\end{align*}
Combining this comparison with the subsampling bounds above gives
\begin{align*}
B_{\mathcal S,\pi}^{\mathrm N}(n\mid\Phi)
&\asymp B_{\mathcal S,\mathrm{uniform}}^{\mathrm N}(kn\mid\Phi).
\end{align*}
The mixed covariances satisfy
\begin{align*}
k\pi_*M(j)
&\preceq\sum_{S\in\mathcal S}\pi_S\Sigma_S(j;\Phi)
\preceq kM(j),\\
k\pi_*\lambda_{j,r}
&\le\lambda_{j,r}(\Phi,\pi)\le k\lambda_{j,r}.
\annot{By Weyl's monotonicity}
\end{align*}
Hence
\begin{align*}
\sum_i\frac{w_i}{n\lambda_i+\tau_i^{-2}}
&\asymp\sum_{j\ge1}\sum_{r=1}^2
\frac{w_j}{n\lambda_{j,r}(\Phi,\pi)+\tau_j^{-2}}.
\annot{Since $k\pi_*\lambda_{j,r}\le\lambda_{j,r}(\Phi,\pi)\le k\lambda_{j,r}$}
\end{align*}
The constant predictor $\widehat p(x)=\frac{1}{2}$ and first-block lower bound cover small budgets.

\paragraph{Conclusion.}
\begin{align*}
B_{\mathcal S,\pi}^{\mathrm N}(n\mid\Phi)
&=\inf_{\mathrm{Alg}}
\mathbb E_{\theta\sim\Pi}
\Bigl[\mathbb E_{\mathcal D^\pi_n\mid\theta,\Phi}
\left[\ell_{\mathrm N}(\hat\theta,\theta)\right]\Bigr]\\
&\asymp B_{\mathcal S,\mathrm{uniform}}^{\mathrm N}(kn\mid\Phi)
\annot{By Allocation Comparison}\\
&\asymp \sum_i\frac{w_i}{kn\lambda_i+\tau_i^{-2}}
\annot{By the uniform-allocation risk bounds at budget $kn$}\\
&\asymp \sum_i\frac{w_i}{n\lambda_i+\tau_i^{-2}}
\annot{By \eqref{eqn:binary_budget_profile} with $c=k$}\\
&\asymp\sum_{j\ge1}\sum_{r=1}^2
\frac{w_j}{n\lambda_{j,r}(\Phi,\pi)+\tau_j^{-2}}
\annot{By Allocation Comparison}\\
&\asymp\sum_{j\ge1}\sum_{r=1}^2w_j
\min\left\{\tau_j^2,\frac{1}{n\lambda_{j,r}(\Phi,\pi)}\right\}
\annot{By Profile Comparison}\\
&\asymp B_{\mathcal S,\pi}^{\mathrm G}(n\mid\Phi).
\annot{By \cref{lem:gaussian_profile}}
\end{align*}
For fixed $\pi$, the binary and Gaussian Bayes risk comparison holds with the same scaling constants for every $\Phi$.
Taking expectations over $\Phi$ gives $\bar B_{\mathcal S,\pi}^{\mathrm N}(n)\asymp\bar B_{\mathcal S,\pi}^{\mathrm G}(n)$.
This completes the proof. \end{proof}

\subsection{Proof of \texorpdfstring{\cref{prp:minimax_binary}}{Minimax Learning-Curve Equivalence}}
\label{apdix:minimax_binary}
\vspace{0.3cm}
\begin{proof}
Fix $\mathcal S=\{A,B\}$, a block orientation sequence $\varphi\in[0,\frac{\pi}{2}]^{\mathbb N}$, and an allocation $\pi$.
We first consider uniform allocation.
The expectation $\mathbb E_\theta[\cdot]$ conditions on the task $\theta$ and the orientation sequence $\varphi$.

\paragraph{Spectral Decomposition.}
The mixture covariance under uniform allocation in block $j$ is
\begin{align*}
M(j):=\frac{1}{2}\sum_{S\in\mathcal S}\Sigma_S(j).
\end{align*}
Since each $M(j)$ is real symmetric, the spectral theorem yields orthonormal eigenvectors $e_{j,1},e_{j,2}$ such that
\begin{align*}
M(j)e_{j,r}
= \lambda_{j,r}(\varphi)e_{j,r},
\quad r\in\{1,2\},
\quad \text{with } b_j \le \lambda_{j,2}(\varphi)
\le \lambda_{j,1}(\varphi) \le w_j.
\end{align*}
The smaller eigenvalue satisfies
\begin{align*}
\lambda_{j,-}(\varphi)
:= \lambda_{j,2}(\varphi)
= b_j+(w_j-b_j)\sin^2\!\left(\frac{\varphi_j}{2}\right).
\end{align*}
Write $\theta_{j,r}:=e_{j,r}^\top\theta_j$, and define the cumulative estimation difficulty
\begin{align*}
V_{\{A,B\}}(m\mid\varphi)
:= \sum_{j=1}^m\frac{w_j}{\lambda_{j,-}(\varphi)},
\quad V_{\{A,B\}}(0\mid\varphi):=0.
\end{align*}
\paragraph{Moment Calibration.}
For $\theta\in\Theta_L$, set
\begin{align*}
v_S:=\langle\theta,\Sigma_S\theta\rangle_{\mathcal H}\le L^2,\quad
h(v):=\mathbb E_{G\sim N(0,1)}[\sigma'(\sqrt v\,G)],\quad h_*:=\min_{0\le v\le L^2}h(v)>0.
\end{align*}
For an admissible uniform-allocation budget $n\ge8$, use the first $N_S:=\lfloor\frac{n}{4}\rfloor\ge2$ pairs from each source for calibration and the remaining $T_S:=\frac{n}{2}-N_S\ge\frac{n}{4}$ pairs for fitting.
Given $\theta$, the calibration data $\mathcal D_{\mathrm{cal}}$ and the fitting data $\mathcal D_{\mathrm{fit}}$ are independent.
Use $\mathcal D_{\mathrm{cal}}$ to compute $\widehat h_S$ as in \cref{apdix:binary_transfer}, with $K=\lceil n^{\frac{1}{2p}}\rceil$.
Set $\Delta_S:=\frac{h(v_S)}{\widehat h_S}-1$.
Since $\|\theta\|\le L$ and $\Sigma_S(j)\preceq w_jI_2$ for every $j$, \eqref{eqn:binary_calibration_bound} gives
\begin{align*}
\widehat h_S\ge h_*,
\qquad
\sup_{\theta\in\Theta_L}
\mathbb E_\theta[\Delta_S^2]
\lesssim\frac{1}{n}.
\end{align*}
These bounds are uniform in $\varphi$.

\paragraph{Minimax Risk Bounds.}
\begin{itemize}[leftmargin=1.5em,itemsep=1em,topsep=0.5em]
\item \textbf{Upper Bound.}
For each $m\ge1$, use the fitting pairs to define
\begin{align*}
\widehat u_{S,j}
&:=\frac{1}{T_S}\sum_{t=N_S+1}^{N_S+T_S}(y_{S,t}-\frac{1}{2})x_{S,t,j},\\
\hat\theta_{j,r}
&:=\frac{1}{2\lambda_{j,r}(\varphi)}
\sum_{S\in\mathcal S}\frac{e_{j,r}^\top\widehat u_{S,j}}{\widehat h_S},
\quad j\le m,\\
\hat\theta_j
&:=\begin{cases}
\displaystyle\sum_{r=1}^2\hat\theta_{j,r}e_{j,r},&j\le m,\\[6pt]
0,&j>m.
\end{cases}
\end{align*}
Conditioning on $\mathcal D_{\mathrm{cal}}$ fixes every $\widehat h_S$.
\begin{itemize}[leftmargin=1em,itemsep=.25em,topsep=.25em]
\item \textbf{Conditional Variance.}
Since the fitting pairs are independent given $\theta$ and $(y-\frac{1}{2})^2=\frac{1}{4}$,
\begin{align*}
\mathrm{Cov}_\theta(\widehat u_{S,j})
\preceq \frac{\Sigma_S(j)}{4T_S}.
\end{align*}
The fitting data are independent of $\mathcal D_{\mathrm{cal}}$ given $\theta$, so
\begin{align*}
\mathrm{Var}_\theta(\hat\theta_{j,r}\mid\mathcal D_{\mathrm{cal}})
&=\frac{1}{4\lambda_{j,r}(\varphi)^2}
  \sum_{S\in\mathcal S}
  \frac{\mathrm{Var}_\theta(e_{j,r}^\top\widehat u_{S,j})}{\widehat h_S^2}
\annot{By independence across sources}\\
&\le \frac{1}{16\lambda_{j,r}(\varphi)^2}
  \sum_{S\in\mathcal S}
  \frac{e_{j,r}^\top\Sigma_S(j)e_{j,r}}{T_S\widehat h_S^2}
\annot{By the covariance bound above}\\
&\le \frac{1}{4nh_*^2\lambda_{j,r}(\varphi)^2}
  \sum_{S\in\mathcal S}e_{j,r}^\top\Sigma_S(j)e_{j,r}
\annot{Since $T_S\ge\frac{n}{4}$ and $\widehat h_S\ge h_*$}\\
&=\frac{1}{2nh_*^2\lambda_{j,r}(\varphi)}.
\annot{Since $\frac{1}{2}\sum_{S\in\mathcal S}\Sigma_S(j)=M(j)$}
\end{align*}

\item \textbf{Squared Calibration Bias.}
The conditional bias satisfies
\begin{align*}
\mathbb E_\theta[\hat\theta_{j,r}\mid\mathcal D_{\mathrm{cal}}]-\theta_{j,r}
&=\frac{1}{2\lambda_{j,r}(\varphi)}
\sum_{S\in\mathcal S}\Delta_S e_{j,r}^\top\Sigma_S(j)\theta_j.
\annot{By \eqref{eqn:binary_proof_moment}}
\end{align*}
Also,
\begin{align*}
|e_{j,r}^\top\Sigma_S(j)\theta_j|^2
&\le L^2 e_{j,r}^\top\Sigma_S(j)e_{j,r}.
\annot{By Cauchy-Schwarz inequality and $\theta_j^\top\Sigma_S(j)\theta_j\le L^2$}
\end{align*}
Therefore
\begin{align*}
\mathbb E_\theta\left[
\bigl(\mathbb E_\theta[\hat\theta_{j,r}\mid\mathcal D_{\mathrm{cal}}]-\theta_{j,r}\bigr)^2
\right]&\le\frac{1}{2\lambda_{j,r}(\varphi)^2}
\sum_{S\in\mathcal S}\mathbb E_\theta[\Delta_S^2]
|e_{j,r}^\top\Sigma_S(j)\theta_j|^2
\annot{Since $(a+b)^2\le 2(a^2+b^2)$}\\
&\lesssim\frac{L^2}{2n\lambda_{j,r}(\varphi)^2}
\sum_{S\in\mathcal S}e_{j,r}^\top\Sigma_S(j)e_{j,r}
\annot{Since $\mathbb E_\theta[\Delta_S^2]\lesssim\frac{1}{n}$}\\
&\lesssim\frac{1}{n\lambda_{j,r}(\varphi)}.
\annot{Since $\frac{1}{2}\sum_{S\in\mathcal S}e_{j,r}^\top\Sigma_S(j)e_{j,r}=\lambda_{j,r}(\varphi)$}
\end{align*}
\end{itemize}
Combining conditional variance and squared bias gives
\begin{align*}
\sup_{\theta\in\Theta_L}
\mathbb E_\theta[(\hat\theta_{j,r}-\theta_{j,r})^2]
&\lesssim\frac{1}{n\lambda_{j,r}(\varphi)},
\quad j\le m.
\end{align*}
Apply \eqref{eqn:bernoulli_kl_quadratic} with $u=\langle\theta,x_{\mathrm{test}}\rangle$ and $v=\langle\hat\theta,x_{\mathrm{test}}\rangle$.
Taking the expectation over the test context gives the following risk bound for the cutoff estimator.
\begin{align*}
R_{\mathcal S,\mathrm{uniform}}^{\mathrm N}(n\mid\varphi)
&=\inf_{\mathrm{Alg}}\sup_{\theta\in\Theta_L}
\mathbb E_\theta[\ell_{\mathrm N}(\hat\theta,\theta)]\\
&\le\sup_{\theta\in\Theta_L}
\mathbb E_\theta[\ell_{\mathrm N}(\hat\theta,\theta)]
\annot{By the cutoff estimator above}\\
&\le\frac{1}{8}\sup_{\theta\in\Theta_L}
\mathbb E_\theta[\|\hat\theta-\theta\|_Q^2]
\annot{By \eqref{eqn:bernoulli_kl_quadratic} and the test covariance $Q$}\\
&\lesssim L^2w_{m+1}
+\frac{1}{n}\sum_{j=1}^m\sum_{r=1}^2
\frac{w_j}{\lambda_{j,r}(\varphi)}
\annot{Since $\mathbb E_\theta[(\hat\theta_{j,r}-\theta_{j,r})^2]\lesssim\frac{1}{n\lambda_{j,r}(\varphi)}$ ($j\le m$) and $\|\theta\|\le L$}\\
&\lesssim L^2w_{m+1}+\frac{V_{\{A,B\}}(m\mid\varphi)}{n}.
\annot{Since $\lambda_{j,1}(\varphi)\ge\lambda_{j,2}(\varphi)=\lambda_{j,-}(\varphi)$}
\end{align*}
The zero estimator covers $m=0$.
Taking the infimum over $m$ gives
\begin{align*}
R_{\mathcal S,\mathrm{uniform}}^{\mathrm N}(n\mid\varphi)
&\lesssim\inf_{m\in\{0,1,\ldots\}}
\left\{L^2w_{m+1}+\frac{V_{\{A,B\}}(m\mid\varphi)}{n}\right\}.
\end{align*}

\item \textbf{Lower Bound.}\par
\textit{A Family of Hard Tasks.}
As in \cref{apdix:minimax_gaussian}, we construct tasks along the weak directions by fixing the amplitudes and varying their signs.
Set $\kappa:=\frac{1}{16}$ and define
\begin{align*}
m_*:=\max\left\{m\in\{0,1,\ldots\}:
\frac{\kappa}{n}\sum_{j=1}^m\frac{1}{\lambda_{j,-}(\varphi)}
\le L^2\right\}.
\end{align*}
This cutoff is finite since $\lambda_{j,-}(\varphi)\le j^{-p}$.
Define the nonnegative amplitudes $d_j$ by
\begin{align*}
d_j^2:=
\begin{cases}
\displaystyle\frac{\kappa}{n\lambda_{j,-}(\varphi)},
&1\le j\le m_*,\\[8pt]
\displaystyle L^2-\frac{\kappa}{n}
\sum_{i=1}^{m_*}\frac{1}{\lambda_{i,-}(\varphi)},
&j=m_*+1,\\[8pt]
0,&j>m_*+1.
\end{cases}
\end{align*}
The residual at $j=m_*+1$ gives $\sum_j d_j^2=L^2$.
By maximality of $m_*$, this residual is less than
$\frac{\kappa}{n\lambda_{m_*+1,-}(\varphi)}$.
Hence $n\lambda_{j,-}(\varphi)d_j^2\le\kappa$ for every $j$.
Set $\mathcal J:=\{j:d_j>0\}$.
For $\epsilon\in\{-1,1\}^{\mathcal J}$, define
\begin{align*}
\theta_j^\epsilon
&:=\begin{cases}
d_j\epsilon_j e_{j,2},&j\in\mathcal J,\\[3pt]
0,&j\notin\mathcal J.
\end{cases}
\end{align*}
Every $\theta^\epsilon$ belongs to $\Theta_L$.

\textit{Probability of a Sign Error.}
Let $\mathbb P_\epsilon$ denote the binary training-data distribution under task $\theta^\epsilon$.
Write $\mathbb E_\epsilon$ for expectation under $\mathbb P_\epsilon$.
Fix $j\in\mathcal J$ and let $\epsilon^{(j)}$ denote $\epsilon$ with sign $j$ reversed.
The two tasks differ in block $j$ alone, so
\begin{align*}
D_{\mathrm{KL}}(\mathbb P_\epsilon\|\mathbb P_{\epsilon^{(j)}})
&\le\frac{nd_j^2}{4}
\sum_{S\in\mathcal S}e_{j,2}^\top\Sigma_S(j)e_{j,2}
\annot{By \eqref{eqn:bernoulli_kl_quadratic} and independence of the training pairs}\\
&=\frac{1}{2}n\lambda_{j,-}(\varphi)d_j^2
\annot{Since $\frac{1}{2}\sum_{S\in\mathcal S}e_{j,2}^\top\Sigma_S(j)e_{j,2}=\lambda_{j,-}(\varphi)$}\\
&\le\frac{1}{8}.
\annot{Since $n\lambda_{j,-}(\varphi)d_j^2\le\kappa=\frac{1}{16}$}
\end{align*}
Pair each $\epsilon$ with $\epsilon^{(j)}$.
Pinsker's inequality gives $\mathrm{TV}(\mathbb P_\epsilon,\mathbb P_{\epsilon^{(j)}})\le\frac{1}{4}$.
As in \eqref{eqn:sign_test}, every sign estimate $\hat\epsilon_j$ has mean error probability at least $\frac{1}{2}(1-\frac{1}{4})=\frac{3}{8}$ on each pair.
Averaging over the pairs gives
\begin{align*}
\frac{1}{2^{|\mathcal J|}}
\sum_{\epsilon\in\{-1,1\}^{\mathcal J}}
\mathbb P_\epsilon(\hat\epsilon_j\ne\epsilon_j)
&\ge\frac{3}{8}.
\end{align*}

\textit{From Sign Errors to Prediction Risk.}
We use the predictor's coefficient along $\psi_j$ to estimate $\epsilon_j$.
A wrong sign contributes at least $2h_*^2w_jd_j^2$ to the lower bound on excess log loss.
For $x_{\rm test}\sim N(0,Q)$, define
\begin{align*}
\psi_j(x_{\rm test})
:=\frac{e_{j,2}^\top x_{{\rm test},j}}{\sqrt{w_j}}, \quad
v_*:=\sum_{j\in\mathcal J}w_jd_j^2\le L^2.
\end{align*}
The functions $\psi_j$ are orthonormal under the test distribution.
Gaussian integration by parts gives
\begin{align}
\mathbb E_{x_{\rm test}}\!\left[
\left(p_{\theta^\epsilon}(x_{\rm test})-\frac{1}{2}\right)\psi_j(x_{\rm test})
\right]
&=h(v_*)d_j\epsilon_j\sqrt{w_j}.
\label{eqn:mm_binary_signed_projection}
\end{align}
For any learning algorithm, set $\widehat p=p_{\hat\theta}$.
Let $\hat\epsilon_j$ be the sign of
\begin{align*}
\mathbb E_{x_{\rm test}}\left[
(\widehat p(x_{\rm test})-\frac{1}{2})\psi_j(x_{\rm test})
\right],
\end{align*}
with zero ties set to $+1$.
A wrong sign gives coefficient error at least $h_*d_j\sqrt{w_j}$.
Thus
\begin{align*}
\ell_{\mathrm N}(\hat\theta,\theta^\epsilon)
&\ge2\mathbb E_{x_{\rm test}}\left[
(\widehat p(x_{\rm test})-p_{\theta^\epsilon}(x_{\rm test}))^2
\right]
\annot{By Bernoulli Pinsker}\\
&\ge2\sum_{j\in\mathcal J}
\left(\mathbb E_{x_{\rm test}}\left[
(\widehat p(x_{\rm test})-p_{\theta^\epsilon}(x_{\rm test}))
\psi_j(x_{\rm test})
\right]\right)^2
\annot{By Bessel's inequality}\\
&\ge2h_*^2\sum_{j\in\mathcal J}w_jd_j^2
\mathbf 1_{\{\hat\epsilon_j\ne\epsilon_j\}}.
\annot{By \eqref{eqn:mm_binary_signed_projection}, $h(v_*)\ge h_*$, and the definition of $\hat\epsilon_j$}
\end{align*}
Since $d_j=0$ for $j>m_*+1$ and $\sum_jd_j^2=L^2$, the decrease of $w_j$ gives $\sum_jw_jd_j^2\ge L^2w_{m_*+1}$.
Substituting $d_j^2=\frac{\kappa}{n\lambda_{j,-}(\varphi)}$ for $1\le j\le m_*$ gives $\sum_jw_jd_j^2\ge\frac{\kappa}{n}V_{\{A,B\}}(m_*\mid\varphi)$.
Combining these bounds gives
\begin{align}
\sum_jw_jd_j^2
&\ge\frac{\kappa}{1+\kappa}
\left\{L^2w_{m_*+1}+\frac{V_{\{A,B\}}(m_*\mid\varphi)}{n}\right\}.
\label{eqn:mm_binary_amp_bound}
\end{align}
Hence,
\begin{align*}
R_{\mathcal S,\mathrm{uniform}}^{\mathrm N}(n\mid\varphi)
&=\inf_{\mathrm{Alg}}\sup_{\theta\in\Theta_L}
\mathbb E_\theta[\ell_{\mathrm N}(\hat\theta,\theta)]\\
&\ge\inf_{\mathrm{Alg}}\frac{1}{2^{|\mathcal J|}}
\sum_{\epsilon\in\{-1,1\}^{\mathcal J}}
\mathbb E_\epsilon[\ell_{\mathrm N}(\hat\theta,\theta^\epsilon)]
\annot{By averaging over the hard tasks}\\
&\ge\frac{3h_*^2}{4}\sum_jw_jd_j^2
\annot{Since $\frac{1}{2^{|\mathcal J|}}\sum_\epsilon\mathbb P_\epsilon(\hat\epsilon_j\ne\epsilon_j)\ge\frac{3}{8}$ and $2\cdot\frac{3}{8}=\frac{3}{4}$}\\
&\ge\frac{3h_*^2\kappa}{4(1+\kappa)}
\left\{L^2w_{m_*+1}+\frac{V_{\{A,B\}}(m_*\mid\varphi)}{n}\right\}
\annot{By \eqref{eqn:mm_binary_amp_bound}}\\
&\ge\frac{3h_*^2\kappa}{4(1+\kappa)}
\inf_{m\in\{0,1,\ldots\}}
\left\{L^2w_{m+1}+\frac{V_{\{A,B\}}(m\mid\varphi)}{n}\right\}.
\end{align*}
\end{itemize}

For admissible uniform-allocation budgets $n<8$, the constant predictor $\widehat p(x)=\frac{1}{2}$ has excess log loss at most $\log2$.
Also,
\begin{align*}
\inf_{m\in\{0,1,\ldots\}}
\left\{L^2w_{m+1}+\frac{V_{\{A,B\}}(m\mid\varphi)}{n}\right\}
&\ge\min\{L^2,n^{-1}\}.
\annot{Since $w_1=1$ and $V_{\{A,B\}}(1\mid\varphi)=\frac{w_1}{\lambda_{1,-}(\varphi)}\ge 1$}
\end{align*}
A larger constant extends the upper bound to these budgets.
The lower bound already applies.

\paragraph{Profile Comparison.}
At a fixed cutoff $m$, multiplying the budget by $c$ divides the estimation cost by $c$, while the truncation error depends on $m$ alone.
For every $c>0$ and $m\ge0$,
\begin{align*}
\min\{1,c^{-1}\}
\left\{L^2w_{m+1}+\frac{V_{\{A,B\}}(m\mid\varphi)}{n}\right\}
&\le L^2w_{m+1}+\frac{V_{\{A,B\}}(m\mid\varphi)}{cn}\\
&\le\max\{1,c^{-1}\}
\left\{L^2w_{m+1}+\frac{V_{\{A,B\}}(m\mid\varphi)}{n}\right\}.
\end{align*}
Taking the infimum over $m$ preserves these inequalities.

\paragraph{Allocation Comparison.}
Set
\begin{align*}
\pi_*:=\min\{\pi_A,\pi_B\},\quad n_-:=2\lfloor\frac{\pi_*n}{2}\rfloor\asymp n.
\end{align*}
For large admissible $n$ and either model
$\mathrm M\in\{\mathrm G,\mathrm N\}$,
\begin{align*}
R_{\mathcal S,\mathrm{uniform}}^{\mathrm M}(2n\mid\varphi)
\le R_{\mathcal S,\pi}^{\mathrm M}(n\mid\varphi)\le R_{\mathcal S,\mathrm{uniform}}^{\mathrm M}(n_-\mid\varphi).
\annot{By subsampling}
\end{align*}
Since $n_-\asymp 2n$, Profile Comparison gives the same order for the infimum over cutoffs at both budgets.
The uniform-allocation risk bounds therefore give
\begin{align*}
R_{\mathcal S,\mathrm{uniform}}^{\mathrm M}(n_-\mid\varphi)
&\asymp R_{\mathcal S,\mathrm{uniform}}^{\mathrm M}(2n\mid\varphi).
\end{align*}
Combining this comparison with the subsampling bounds gives
\begin{align*}
R_{\mathcal S,\pi}^{\mathrm M}(n\mid\varphi)
&\asymp R_{\mathcal S,\mathrm{uniform}}^{\mathrm M}(2n\mid\varphi).
\end{align*}
The zero estimator $\hat\theta=0$ and first-block lower bound cover the remaining budgets.

\paragraph{Conclusion.}
\begin{align*}
R_{\mathcal S,\pi}^{\mathrm N}(n\mid\varphi)
&=\inf_{\mathrm{Alg}}\sup_{\theta\in\Theta_L}
\mathbb E_{\mathcal D^\pi_n\mid\theta,\varphi}
\left[\ell_{\mathrm N}(\hat\theta,\theta)\right]\\
&\asymp R_{\mathcal S,\mathrm{uniform}}^{\mathrm N}(2n\mid\varphi)
\annot{By Allocation Comparison with $\mathrm M=\mathrm N$}\\
&\asymp \inf_{m\in\{0,1,\ldots\}}
\left\{L^2w_{m+1}+\frac{V_{\{A,B\}}(m\mid\varphi)}{2n}\right\}
\annot{By the binary minimax bounds at budget $2n$}\\
&\asymp R_{\mathcal S,\mathrm{uniform}}^{\mathrm G}(2n\mid\varphi)
\annot{By \eqref{eqn:mm_uniform_upper} and \eqref{eqn:mm_uniform_lower} at budget $2n$}\\
&\asymp R_{\mathcal S,\pi}^{\mathrm G}(n\mid\varphi).
\annot{By Allocation Comparison with $\mathrm M=\mathrm G$}
\end{align*}
This proves \eqref{eqn:mm_binary_profile} for the two-source collection and every fixed positive allocation.
\end{proof}
\begingroup
\setlength{\intextsep}{\baselineskip}
\setlength{\textfloatsep}{\baselineskip}

\section{Experimental Details of \texorpdfstring{\cref{sec:experiment}}{Numerical Studies}}
\label{app:gaussian-simulation}

We describe how we estimate Bayes and worst-task risk, fit learning curves, and evaluate ridge regression and the nonlinear single-head Transformer in \cref{sec:experiment}.

We use NumPy and SciPy for the Gaussian simulations and train the Transformer on CPUs with a custom C++ implementation of softmax attention and AdamW.

\subsection{Sample Generation and Mixing Designs}
\label{app:sim-designs}

We generate data as in \cref{sec:experiment} with $p=2$ and $L=4$.
In block $j$, source $A$ has covariance $\Sigma_A(j)=\mathrm{diag}(w_j,b_j)$, where $w_j=j^{-p}$ and $b_j=j^{-q}$.
A source at angle $\phi$ has covariance $R_\phi\Sigma_A(j)R_\phi^\top$.
With $k=|\mathcal S|$ sources, uniform allocation gives $\pi_S=\frac{1}{k}$ and $n_S=\frac{n}{k}$ pairs per source.
We round each requested budget down to a multiple of $k$ and plot the resulting $n$.

\begin{itemize}
    \item \textbf{Bayes Experiments.}
    We set $q=8$ and $s=2$.
    Each source has one orientation across all blocks, independent of the task and budget.
    To sample the prior in \eqref{eqn:task_prior}, we draw independent $V_j\sim\mathrm{Beta}(1,3)$ and $U_j\sim\mathrm{Unif}[0,1]$ across blocks and set
    \begin{align*}
        u_j
        &=\sqrt{V_j}
        \bigl(\cos(2\pi U_j),\sin(2\pi U_j)\bigr)^\top,
        &
        \theta_j&=\tau_j u_j,
        &
        \tau_j^2&=\frac{L^2j^{-s}}{\zeta(s)}.
    \end{align*}
    Here $\zeta(s)=\sum_{r\ge1}r^{-s}$ gives the normalization in \eqref{eqn:task_prior}.
    The squared-radius density $3(1-v)^2$ and uniform angle give the prior density $\frac{3}{\pi}(1-\|u\|_2^2)^2$ on the unit disk.

    \item \textbf{Worst-Task Experiments.}
    We keep source $A$ at angle $0$ and assign source $B$ the block-dependent orientation sequence $\varphi$.
    We evaluate the estimator in \eqref{eqn:cutoff_estimator} and maximize its expected prediction error over $\Theta_L=\{\theta\in\mathcal H: \|\theta\|_{\mathcal H}\le L\}$.
\end{itemize}

All sources in the sample-pair set $\mathcal D_n^\pi$ share the same task $\theta$.
Given the task and source orientations, we draw independent sample pairs with noise independent of the inputs and task:
\begin{align*}
x_{S,i}\sim N(0,\Sigma_S),\quad
y_{S,i}=f_\theta(x_{S,i})+\epsilon_{S,i},\quad
\epsilon_{S,i}&\sim N(0,1).
\end{align*}
In all six numerical Bayes and worst-task experiments, $Q(j)=w_jI_2$ gives the test-weighted error $\|\hat\theta-\theta\|_Q^2=\sum_jw_j\|\hat\theta_j-\theta_j\|_2^2$ in \eqref{eqn:test_weighted_error}.

\subsection{Block Truncation for Bayes Risk Estimation}
\label{app:sim-dimension}

To approximate the source-conditional Bayes risk in \eqref{eqn:bayes_risk}, we keep the first $J$ input and task blocks ($d=2J$) with their original prior scales $\tau_j$.
Let $T_J$ denote the mean squared test signal from the omitted blocks, averaged over tasks and test inputs.
Since $\mathbb E[\|u_j\|_2^2]=\frac{1}{4}$,
\begin{align}
    T_J
    =\frac{1}{4}\sum_{j>J}w_j\tau_j^2
    \le
    \frac{L^2}{4\zeta(s)(p+s-1)}J^{-(p+s-1)}.
    \label{eq:sim-tail-energy}
\end{align}
Let $\eta_{j,r}$, $r=1,2$, denote the eigenvalues of $\tau_j^2\sum_S\pi_S\Sigma_S(j)$.
The Bayesian information inequality gives a lower bound on the Bayes risk of the infinite-dimensional model:
\begin{align}
    B_{\rm low}
    &=
    \sum_{j=1}^{50000}\sum_{r=1}^2
    \frac{w_j\tau_j^2}{12+n\eta_{j,r}}.
    \label{eq:sim-bayes-risk-lower-bound}
\end{align}
In the scaled coordinates $u_j=\frac{\theta_j}{\tau_j}$, the prior contributes information $12$ and the samples contribute expected information $n\eta_{j,r}$.
For posterior integration, we use $J=64$ at small budgets (\cref{app:sim-bayes}).
At other budgets, we choose the smallest $J\ge64$ such that the tail bound in \eqref{eq:sim-tail-energy} is at most $0.01B_{\rm low}$.
\Cref{tab:sim-blocks} gives representative block counts.

\begin{table}[htbp]
    \centering
    \caption{\small\textbf{Block Counts for Bayes Risk Estimation.}
    We retain the first $J$ blocks at total sample budget $n$.
    Column headings show rounded sample budgets.
    Ranges cover the sampled source orientations.}
    \label{tab:sim-blocks}
    \begin{tabular}{lrrrr}
        \toprule
        Source design
        & $10$-$12$
        & $\simeq10^6$
        & $\simeq10^9$
        & $\simeq10^{12}$\\
        \midrule
        Standalone
        &64&64&64&99\\
        Fixed $5^\circ$ pair
        &64&64&163&890\\
        Fixed $90^\circ$ pair
        &64&92&509&2840\\
        Random pair
        &64&64-91&64-504&99-2808\\
        Random trio
        &64&64-90&64-496&99-2766\\
        Pair, $\alpha=0.1$
        &64&64-92&64-507&99-2829\\
        Pair, $\alpha=0.75$
        &64&64-92&64-509&99-2836\\
        Pair, $\alpha=1.5$
        &64&64-92&64-509&99-2839\\
        \bottomrule
    \end{tabular}
\end{table}

\paragraph{Truncation Error.}
Let $B_J$ and $B_\infty$ denote the truncated and full Bayes risks at a fixed source design and sample budget.
Revealing the omitted task components gives $B_J\le B_\infty$.
Conditional on these components, the omitted inputs contribute independent centered Gaussian noise with variance at most $4T_J$.
In coordinates $u_j=\frac{\theta_j}{\tau_j}$, let $C_{S,J}$ and $Q_J$ denote the source and test covariances.
For $\varepsilon=10^{-18}$, set $t=\sqrt{2\log(\frac{2k}{\varepsilon})}$ and define
\begin{align*}
    H&=\sum_S(\sqrt{n_S}-\sqrt d-t)_+^2 C_{S,J},\\
    \kappa
    &=
    \lambda_{\max}\left(
    (4I+H)^{-\frac{1}{2}}Q_J(4I+H)^{-\frac{1}{2}}
    \right).
\end{align*}
Gaussian singular-value concentration gives a lower bound $H$ on the sample Gram matrix with probability at least $1-\varepsilon$.
Inside the prior support, the negative log prior has Hessian at least $4I$.
The resulting posterior covariance bound gives
\begin{align*}
    0\le B_\infty-B_J
    &\le \Delta_G
    :=T_J+4T_J\min\{d,n\}\kappa
      +4L^2\varepsilon\,\mathbf 1_{\{H\ne0\}}.
\end{align*}
When $H=0$, the sample Gram matrix is positive semidefinite, so the Gram matrix bound holds for every sample.

For a second bound, set $v=4T_J$ and compare Gaussian noise of variance $1$ with noise of variance at most $1+v$.
The truncated posterior mean and the retained task vector have norm at most $L$, so their squared $Q$-distance is at most $M:=4L^2$ since $\|Q\|_{\mathrm{op}}=1$.
For $1<r<1+\frac{1}{v}$, the Gaussian likelihood ratio and H\"older's inequality give
\begin{align*}
    \psi_r
    &:=-\frac{n}{2r}\left[(r-1)\log(1+v)+\log(1-(r-1)v)\right],\\
    B_\infty
    &\le T_J+M^{\frac{1}{r}}B_J^{1-\frac{1}{r}}\exp(\psi_r).
\end{align*}
Let $\underline B_m$ denote the sum in \eqref{eq:sim-bayes-risk-lower-bound} over the first $m$ blocks.
Dividing by $B_J$ and using $B_J\ge\underline B_J$ gives
\begin{align*}
    \frac{B_\infty}{B_J}-1
    &\le D_r
    :=\exp\!\left(
        \frac{1}{r}\log\frac{M}{\underline B_J}+\psi_r
    \right)-1+\frac{T_J}{\underline B_J}.
\end{align*}
The bound $\frac{B_\infty}{B_J}\le1+D_r$ gives $1-\frac{B_J}{B_\infty}\le\frac{D_r}{1+D_r}$.
Combining this with the Gram matrix bound and $B_\infty\ge\underline B_m$ gives
\begin{align*}
    \frac{B_\infty-B_J}{B_\infty}
    &\le
    \min\left\{
        \frac{\Delta_G}{\underline B_m},
        \min_{r\in\mathcal R}\frac{D_r}{1+D_r}
    \right\}.
\end{align*}

We use $m=J$ for the small-budget runs and $m=50{,}000$ for the runs with budget-dependent $J$.
Set $r_0=\frac{2}{v}\sqrt{\frac{1}{n}\log\frac{M}{\underline B_J}}$.
To form $\mathcal R$, we clip each value in $\{1.001,2,4,10,\frac{r_0}{4},\frac{r_0}{2},r_0,2r_0,4r_0\}$ to $[1.001,1+\frac{0.95}{v}]$.
Across all budgets and source configurations in each group, the relative bound on block truncation error stays below $0.23\%$ for the small-budget runs and $1.01\%$ for the runs with budget-dependent $J$.

\subsection{Sufficient-Statistic Sampling for Bayes Risk Estimation}
\label{app:sim-statistics}

At large budgets, we draw sufficient statistics from their exact finite-sample distribution.

\paragraph{Sufficient Statistics.}
We fix $\theta\in\mathbb R^d$ and a source $S$ with $d\times d$ covariance $C_S$.
The $n_S\times d$ matrix $X_S$ has one input per row, and $y_S$ contains the $n_S$ responses.
We define
\begin{align*}
    G_S=X_S^\top X_S,
    \qquad
    h_S=X_S^\top y_S.
\end{align*}
We set $G=\sum_S G_S$ and $h=\sum_S h_S$.
For a candidate task $v$,
\begin{align}
    \log p(y\mid X,v)
    =
    v^\top h-\frac{1}{2}v^\top Gv+c(X,y).
    \label{eq:sim-likelihood}
\end{align}
Since $c(X,y)$ does not depend on $v$,
$(G,h)$ determines the posterior.

\begin{itemize}
    \item \textbf{Sampling Inputs and Responses.}
    For the low-budget sample prefixes and any source with $n_S<d$, we draw the inputs and responses and compute $(G_S,h_S)$.

    \item \textbf{Sampling a Factor of the Gram Matrix.}
    For the experiments with budget-dependent block counts and $n_S\ge d$, we factor $C_S=D_SD_S^\top$.
    We draw a lower triangular $d\times d$ matrix $A$ with independent entries on and below the diagonal.
    The entries below the diagonal follow $N(0,1)$, and the positive diagonal entries satisfy $A_{ii}^2\sim\chi^2_{n_S-i+1}$.
    We set $F_S=A^\top D_S^\top$, draw an independent $e_S\sim N(0,I_d)$, and form
    \begin{align}
        \widetilde G_S
        &=F_S^\top F_S,
        \qquad
        \widetilde h_S
        =F_S^\top(F_S\theta+e_S).
        \label{eq:sim-factor-draw}
    \end{align}
    To compute $\widetilde G_Sv$ for a vector $v$, we store $F_S$ and evaluate $F_S^\top(F_Sv)$.
\end{itemize}

\paragraph{Equivalence of the Sampling Procedures.}
Write $X_S=ZD_S^\top$, where $Z$ has independent standard normal entries.
By the Bartlett decomposition, the upper triangular factor with positive diagonal in the thin QR decomposition of $Z$ has the same distribution as $A^\top$.
Thus $X_S^\top X_S$ has the same distribution as $\widetilde G_S=D_SAA^\top D_S^\top$.

Under the data model, $h_S=G_S\theta+X_S^\top\epsilon_S$.
Given the Gram matrix and the task, both procedures give the following Gaussian distributions.
\begin{align*}
    h_S\mid G_S,\theta
    &\sim N(G_S\theta,G_S),\\
    \widetilde h_S\mid\widetilde G_S,\theta
    &\sim N(\widetilde G_S\theta,\widetilde G_S).
\end{align*}
Independence across sources given $\theta$ preserves the joint distribution of $(G,h)$ and hence the posterior at fixed $J,n$ by \eqref{eq:sim-likelihood}.

\subsection{Bayes Risk Estimation}
\label{app:sim-bayes}

We use importance sampling to estimate the posterior mean and its expected test-weighted error.

\paragraph{Posterior Integration.}
We scale the input columns by $\tau_j$, so $G,h$ refer to $u_j=\frac{\theta_j}{\tau_j}$.
With $\mu=(G+8I)^{-1}h$, $r=h-G\mu$, and $v=u-\mu$, the log posterior up to a constant is
\begin{align*}
    \log p(u\mid G,h)
    =
    \sum_j\log p(u_j)+r^\top v-\frac{1}{2}v^\top Gv.
\end{align*}
For each block $j$, we use rejection sampling on the unit disk with proposal density proportional to $p(u_j)\exp(r_j^\top v_j-\frac{1}{2}v_j^\top G_{jj}v_j)$.
To include terms involving different blocks, we use weights proportional to $\exp[-\frac{1}{2}(v^\top Gv-\sum_jv_j^\top G_{jj}v_j)]$ and normalize them within each batch.
The posterior mean minimizes posterior expected test-weighted error and attains
\begin{align*}
    \ell(G,h)
    =
    \sum_{j=1}^{J}w_j\tau_j^2
    \left(
    \mathbb E[\|u_j\|_2^2\mid G,h]
    -
    \|\mathbb E[u_j\mid G,h]\|_2^2
    \right).
\end{align*}
To estimate $\|\mathbb E[u_j\mid G,h]\|_2^2$, we average inner products of posterior mean estimates from distinct batches.

\paragraph{Reusing Samples at Small Budgets.}
For fixed orientations and the source-averaged experiment in \cref{sec:exp_A_tail}, each replicate uses one set of $3960$ sample pairs.
At budget $n=60,120,\ldots,3960$, we take the first $n$ pairs, with equal counts from each source.
Among the $J=64$ blocks, we draw the last $52$ from the compact prior and the first $12$ from a conditional Gaussian proposal.
We weight each draw by the posterior-to-proposal density ratio, with zero weight outside the prior support.
We average the estimated posterior variances across independent Sobol scrambles.

\begin{center}
    \normalsize
    \begin{tabular}{@{}lcc@{}}
        \toprule
        Integration check
        & Variable $J$
        & Fixed $J=64$\\
        \midrule
        Integration batches per sample-pair set
        & $4$ & $4$ Sobol scrambles\\
        Minimum effective sample size per batch
        & $100$ & $100$\\
        Maximum normalized weight
        & $0.05$ & $0.10$\\
        Maximum standard error / posterior expected error
        & $1\%$ & $2\%$\\
        \bottomrule
    \end{tabular}
\end{center}

When $J$ varies, we start with $128$ draws per batch and double the count until all precision checks pass.
If the checks still fail at $32{,}768$ draws, we keep the same sample-pair set and allow up to $262{,}144$ draws.
These checks measure Monte Carlo precision but give no bound on importance-sampling bias.

\paragraph{Source-Conditional and Source-Averaged Bayes Risk.}
At each budget, we average posterior expected error over tasks and sample-pair sets at fixed $\Phi$ to estimate $B_{\mathcal S,\pi}^{\mathrm G}(n\mid\Phi)$ in \eqref{eqn:bayes_risk}.
For $\bar B_{\mathcal S,\pi}^{\mathrm G}(n)$ in \eqref{eqn:source_averaged_risk}, we fix $A$ at $0^\circ$ and also average over $\Phi$.
Each source collection keeps its angles across budgets within a grid.

\begin{itemize}
    \item \textbf{Standalone and Fixed-Pair Mixing.}
    We use relative angles $0^\circ$, $5^\circ$, or $90^\circ$.
    The $0^\circ$ pair and standalone source share the same data distribution.
    We use $32$ sample-pair sets per design at each small budget and $8$ at each budget on the grid with variable $J$.

    \item \textbf{Random Pairs and Trios.}
    For $k=2,3$, the $k-1$ added angles are independent and uniform on $[0,\frac{\pi}{2}]$.
    Let $R$ be their maximum divided by $\frac{\pi}{2}$.
    Since $\Pr(R\le r)=r^{k-1}$ for $0\le r\le1$, stratum $[a,b]$ has probability $b^{k-1}-a^{k-1}$.
    Within a stratum, we draw $R$ from its conditional distribution and choose one added source at random, with equal probabilities, to have normalized angle $R$.
    Given $R$, the remaining normalized angles are independent and uniform on $[0,R]$.
    Each of four orientation batches contains $25$ pairs or $14$ trios, for $100$ or $56$ sample-pair sets per sample budget.

    \item \textbf{Pairs with Different Probabilities of Near Alignment.}
    Following \cref{sec:exp_A_tail}, we draw $U\sim\mathrm{Unif}[0,1]$ and set $\phi=\frac{\pi}{2}U^{\frac{1}{2\alpha}}$ for $\alpha\in\{0.1,0.75,1.5\}$.
    A stratum $[a,b]$ of the normalized angle $\frac{2\phi}{\pi}$ has probability $b^{2\alpha}-a^{2\alpha}$.
    For each $\alpha$ and each budget $n=60,120,\ldots,3960$, we use four batches of $16$ sample-pair sets ($64$ in total).
    At each remaining budget, the four batches contain $8$ sets each for $\alpha=0.1$ ($32$ total), $29$ each for $\alpha=0.75$ ($116$ total), and $11$ each for $\alpha=1.5$ ($44$ total).
\end{itemize}

We oversample collections near alignment.
Within each orientation batch, we average risk over collections, tasks, and sample-pair sets in each stratum, then weight each mean by the stratum probability.
We average the resulting risk estimates across orientation batches.
Posterior-integration batches estimate moments for a single sample-pair set.

\subsection{Worst-Task Risk Estimation}
\label{app:sim-worst}

We evaluate \eqref{eqn:cutoff_estimator} for the gap designs in \cref{sec:exp_B_mild,sec:exp_B_critical,sec:exp_B_severe}.
The sources align at gap blocks ($\varphi_j=0$) and are orthogonal elsewhere ($\varphi_j=\frac{\pi}{2}$).
The table lists the value of $q$ and the gap sets used in the worst-task experiments for each severity level.

\begin{center}
    \normalsize
    \begin{tabular}{@{}lcl@{}}
        \toprule
        Severity & $q$ & Gap set $\mathcal C$\\
        \midrule
        Mild & $2.75$
        & $\lceil r^{\frac{1}{1-\beta}}\rceil$, $r\ge2$,
        $\beta\in\{0.1,0.85\}$\\
        Critical & $3$
        & $\lceil\exp(r^{\frac{1}{\gamma}})\rceil$, $r\ge1$,
        $\gamma\in\{0.5,3\}$\\
        Severe & $8$
        & $\varnothing$, $\{2,4\}$, $\{2^r:r\ge1\}$,
        or $\{2^{2^r}:r\ge0\}$\\
        \bottomrule
    \end{tabular}
\end{center}

\paragraph{Exact Risk at a Fixed Cutoff.}
The estimator keeps the first $m$ blocks and sets all remaining coefficients to zero.
At $m=0$, its worst-task risk is $L^2w_1$.
In \cref{app:sim-dimension}, $J$ counts the blocks used to approximate Bayes risk.
All gap designs in this experiment have diagonal covariances.
For coordinate $\ell=(j,r)$, let $c_{S\ell}$ denote the input variance under source $S$.
Under uniform allocation, the mixed input variance is $\lambda_\ell=\frac{c_{A\ell}+c_{B\ell}}{2}$.
At task $\theta$, the response variance under source $S$ is $v_S=1+\sum_t c_{St}\theta_t^2$.
Gaussian fourth moments give
\begin{align*}
    \mathbb E[x_\ell y\mid S,\theta]
    &=c_{S\ell}\theta_\ell,
    &
    \mathrm{Var}(x_\ell y\mid S,\theta)
    &=c_{S\ell}v_S+c_{S\ell}^2\theta_\ell^2.
\end{align*}
Independence across sample pairs and zero bias on the first $m$ blocks give the expected test-weighted prediction error at a fixed task:
\begin{align}
    r_m(\theta)
    &=
    \sum_{j>m}w_j\|\theta_j\|_2^2
    +
    \frac{1}{2n}
    \sum_{\ell=(j,r):\,j\le m}
    \frac{w_j}{\lambda_\ell^2}
    \sum_{S\in\{A,B\}}
    (c_{S\ell}v_S+c_{S\ell}^2\theta_\ell^2).
    \label{eq:sim-task-risk}
\end{align}
Setting both source covariances to $\Sigma_A$ gives the standalone case.
For each design, the risk has the form $a_m+\sum_t b_{m,t}\theta_t^2$ with $b_{m,t}\ge0$.
Choose $t_*$ with the largest $b_{m,t}$.
The task with $\theta_{t_*}=L$ and all other coordinates zero attains the maximum $a_m+L^2b_{m,t_*}$ over $\Theta_L$.

\paragraph{Cutoff Choice.}
We minimize worst-task risk over $0\le m\le M$ with $M=60{,}000$, then check cutoffs and coordinates outside the search.
For $D_m:=\sum_{\ell=(j,r):\,j\le m}\frac{w_j}{\lambda_\ell}$, the two eigenvalues per block give $V_{\{A,B\}}(m\mid\varphi)\le D_m\le2V_{\{A,B\}}(m\mid\varphi)$ in the notation of \eqref{eqn:mm_cumulative_difficulty}.
We check that larger cutoffs do not reduce the risk and that omitted coordinates do not increase the maximum at the selected cutoff.

\begin{itemize}
    \item \textbf{Cutoffs $m>M$.}
    Block $1$ has unit variance in both directions.
    A task on block $1$ gives the lower bound $\frac{(1+L^2)D_{M+1}}{n}$ for every $m>M$.
    We verify that this bound exceeds the best candidate risk.

    \item \textbf{Omitted Coordinates.}
    For each cutoff $m$, we check the first omitted gap block and the first omitted orthogonal block, when they exist.
    Within each group, the coefficient $b_{m,t}$ decreases with the block index.
    At the selected cutoff, $(M+2)^{-p}(1+\frac{D_m}{n})$ bounds the coefficients beyond block $M+1$.
    We check that this bound lies below the largest coefficient among the coordinates we examine.
\end{itemize}

\paragraph{Simulated Risk at the Maximizing Task.}
We fix the selected cutoff and a maximizing task.
For source $S$, let $z$ contain the first $m$ input blocks, $C=\mathrm{Cov}(z)$, and $c=\mathrm{Cov}(z,y)$.
The Gaussian pair $(z,y)$ gives conditional mean $\frac{cy}{v_S}$ and covariance $C-\frac{cc^\top}{v_S}$ for $z\mid y$.
For the response sum of squares $H$, we draw
\begin{align*}
    \frac{H}{v_S}
    &\sim\chi^2_{n_S},
    &
    \sum_{i=1}^{n_S}z_i y_i\,\bigg|\,H
    &\sim
    N\left(
    \frac{c}{v_S}H,\,
    H\left(C-\frac{cc^\top}{v_S}\right)
    \right).
\end{align*}
We combine the source sums in \eqref{eqn:cutoff_estimator} and average the test-weighted error, including omitted blocks, over $1024$ independent sample-pair sets per design and budget.
We compare this average with \eqref{eq:sim-task-risk} at the same maximizing task.
At its optimal cutoff, this estimator attains the minimax scaling in \eqref{eqn:mm_risk_profile} by \cref{lem:minimax_gaussian}.

\subsection{Exponent Estimation}
\label{app:exponent-estimation}

We plot unadjusted risk against the total sample budget $n$ on log-log axes.
Bayes curves use up to $138$ total sample budgets, with a dense grid at small $n$ and a logarithmic grid at large $n$.
The largest total sample budget is $10^{12}$, or $10^{12}-1$ for three sources under uniform allocation.

For the predicted rate $n^{-c}(\log n)^h$, we divide the estimated risk by $(\log n)^h$ before fitting.
We use $h=0$ for pure power laws, $h=1$ for Bayes risk at $\alpha=g$, and $h=\frac{4}{3}$ for critical gaps at $\gamma=3$.
As in \cref{sec:experiment}, we regress the log of the adjusted risk on $\log n$ over $10^9\le n\le10^{12}$ by ordinary least squares with an intercept.
The negative slope estimates $c$ and, for sparse gaps, summarizes the plateaus and drops over this range.

\subsection{Uncertainty in Gaussian Risk Estimation}
\label{app:sim-mc-precision}

At each budget we compute a pointwise $95\%$ Student $t$ interval for mean risk across independent replicates, as in \cref{sec:experiment}.
For random orientations, each replicate is a stratum-weighted batch mean, so four batches give three degrees of freedom.
For an interval $[\ell,u]$ and estimated mean risk $\widehat R$, \cref{fig:gaussian-mc-precision} plots the relative half-width $100\frac{u-\ell}{2\widehat R}$.
For Bayes risk, these intervals include variation from randomized posterior integration.
Block truncation and importance-sampling bias remain separate sources of error (\cref{app:sim-dimension,app:sim-bayes}).

\begin{figure*}[t!]
    \centering
    \includegraphics[width=\linewidth]{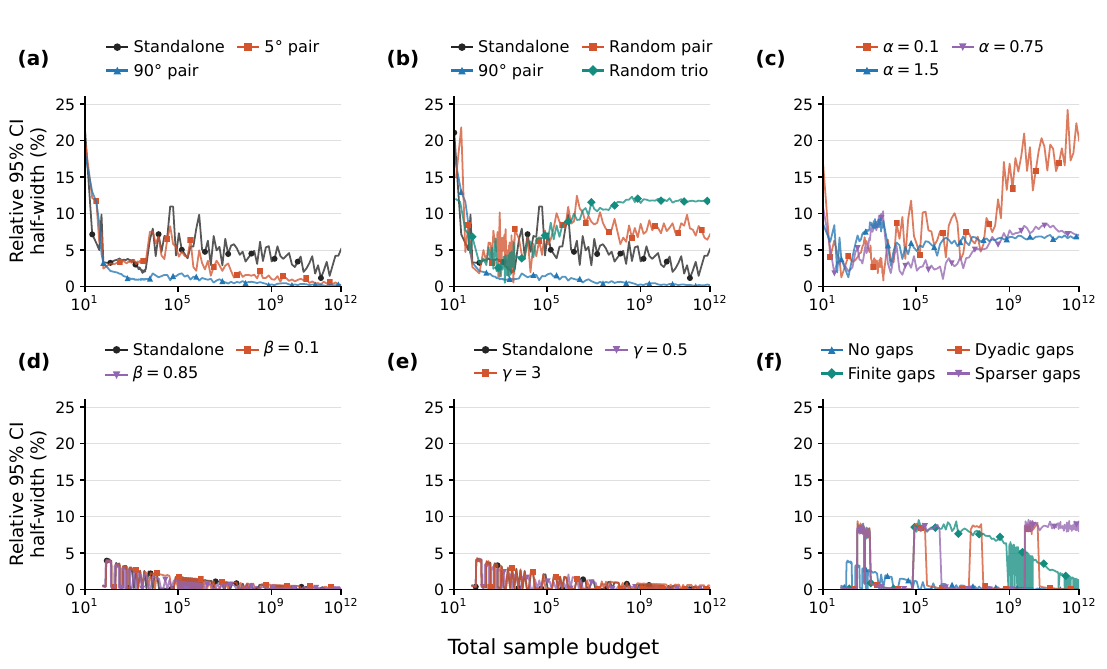}
    \caption{\textbf{Monte Carlo Precision of the Gaussian Risk Estimates.}
    We plot the half-width of the pointwise $95\%$ Monte Carlo confidence interval as a percentage of estimated mean risk against the total sample budget $n$.
    The Bayes panels compare
    (a) standalone and fixed-pair mixing,
    (b) fixed and random source mixing, and
    (c) source-averaged risk at three values of $\alpha$.
    The worst-task panels compare
    (d) mild, (e) critical, and (f) severe information gaps.
    All six panels use the same percentage scale.}
    \label{fig:gaussian-mc-precision}
\end{figure*}

\subsection{Linear Model Training and Evaluation}
\label{app:sim-linear}

\paragraph{Sample Generation.}
Following \cref{app:sim-designs}, we draw $48$ tasks from \eqref{eqn:task_prior} for the ridge experiments in \cref{sec:linear_complementarity}.
We use $J=64$ blocks and uniform allocation, and reuse each task across designs and budgets.
We fix $A$ at $0^\circ$ and keep each added angle fixed across blocks and budgets.

\begin{itemize}
    \item \textbf{Standalone and Fixed-Pair Training.}
    We train on $A$ alone or add a source at $5^\circ$ or $90^\circ$.

    \item \textbf{Random-Source Training.}
    We draw the pair's second angle from
    $\mathrm{Unif}[0,\frac{\pi}{2}]$ and add an independent angle from the same distribution for the trio.

    \item \textbf{Pairs with Different Probabilities of Near Alignment.}
    To test the effect of near alignment, we set the second angle to $\frac{\pi}{2}U^{\frac{1}{2\alpha}}$ for $U\sim\mathrm{Unif}[0,1]$ and $\alpha\in\{0.1,0.75,1.5\}$.
    Each task uses the same $U$ across these three designs.
\end{itemize}

\paragraph{Model Architecture.}
We use the affine predictor $f_{\beta,b}(x)=b+\sum_{j=1}^{J}\beta_j^\top x_j$ with $\beta_j\in\mathbb R^2$ and intercept $b$ (\cref{sec:linear_complementarity}).
We write $\hat f$ for the fitted predictor.

\paragraph{Training.}
The prior gives each coordinate in block $j$ variance $v_j=\frac{\tau_j^2}{8}$.
With unit response-noise variance, we fit the coefficients by minimizing the ridge objective
\begin{align}
    F_n(\beta,b)
    &=
    \sum_{i=1}^{n}
    \bigl(y_i-f_{\beta,b}(x_i)\bigr)^2
    +
    \sum_{j=1}^{J}\frac{\|\beta_j\|_2^2}{v_j}.
    \label{eq:linear-ridge-loss}
\end{align}
The intercept has no penalty.
For the numerical Bayes curves, we compute the posterior mean under the full compact prior.
For the $64$-block runs, we form the empirical Gram matrix and input-response products from the sample-pair set $\mathcal D_n^\pi$.
We solve the resulting system $H\eta=h$ by conjugate gradients with a diagonal preconditioner, starting from $\eta=0$.
We stop when $\|H\eta-h\|_2\le10^{-11}\max\{1,\|h\|_2\}$.

\begin{table*}[htbp]
    \centering
    \caption{\textbf{Linear Model Experiment Settings.}
    The main experiment fixes $J=64$ across source designs and budgets.
    The large-budget experiment increases $J$ for the $5^\circ$ pair.}
    \label{tab:linear-settings}
    \begin{tabular}{@{}p{0.27\linewidth}p{0.67\linewidth}@{}}
        \toprule
        Parameter & Setting \\
        \midrule
        Gaussian data
        & $p=s=2$, $q=8$, $L=4$,
        independent $N(0,1)$ response noise \\

        Main training runs
        & $J=64$, $42$ total sample budgets from $60$ to $63{,}360$,
        uniform allocation within each mixture \\

        Penalty
        & $v_j=\frac{L^2j^{-2}}{8\zeta(2)}$,
        zero penalty on the intercept \\

        Main evaluation
        & $48$ tasks, $2{,}048$ test inputs per task,
        $10{,}000$ stratified bootstrap resamples \\

        Exponent estimation and replication
        & We estimate the exponent as the negative slope on log-log axes over $6{,}336\le n\le63{,}360$.
        At $\alpha=0.75$, we divide risk by $\log n$ before fitting.
        We repeat the experiment on $48$ new tasks. \\

        Large-budget $5^\circ$ pair
        & $48$ additional tasks, $19$ sample budgets from $10^6$ to $10^{12}$,
        $64$ to $1{,}097$ retained blocks \\
        \bottomrule
    \end{tabular}
\end{table*}

\paragraph{Risk Estimation.}
For each task, we reuse the same $2{,}048$ test inputs from $N(0,Q)$ on the retained blocks across designs and budgets.
We average $(\hat f(x)-f_\theta(x))^2$ over test inputs and tasks.
For fixed $(\beta,b,\theta)$, the population test MSE equals
\begin{align*}
    \mathbb E_x\bigl[(\hat f(x)-f_\theta(x))^2\bigr]
    = b^2+\sum_{j=1}^{J}w_j\|\beta_j-\theta_j\|_2^2.
\end{align*}
We divide the uniform variable used to generate the first random angle into eight equal-probability strata, with six tasks per stratum.
In each of $10{,}000$ bootstrap resamples, we draw six tasks with replacement from each stratum.
For each selected task, we keep its test errors together across all budgets and source designs.
The $2.5$th and $97.5$th percentiles give pointwise $95\%$ confidence intervals for mean test MSE.

\paragraph{Exponent Estimation and Replication.}
We estimate exponents over $6{,}336\le n\le63{,}360$ using $14$ sample budgets for ridge regression and the eight available sample budgets for numerical Bayes risk.
For $\alpha=g=0.75$, we divide risk by $\log n$ before regression, following \cref{app:exponent-estimation}.
For each bootstrap resample, we recompute the ridge mean risk curve and its exponent estimate.
We repeat the ridge experiment on $48$ new tasks with the same stratification.
\Cref{tab:linear-exponents} compares both ridge runs with numerical Bayes and theory.
Across the eight source designs, the mean absolute difference between the ridge and numerical Bayes exponent estimates is $0.044$ for the main run and $0.047$ for the replication.
For the $5^\circ$ pair, the main ridge run and numerical Bayes give exponents of $0.362$ and $0.418$ over this budget range.
Both fall below the infinite-dimensional Bayes prediction $g=0.750$.

\begin{table*}[t]
    \centering
    \caption{\textbf{Learning-Curve Exponents by Source Design.}
    The first three numeric columns use $6{,}336\le n\le63{,}360$.
    The final column gives the theoretical Bayes exponent.
    At $\alpha=0.75$, we divide risk by $\log n$ before estimating the exponent.
    The risk plots show the unadjusted means.}
    \label{tab:linear-exponents}
    \begin{tabular}{@{}lrrrr@{}}
        \toprule
        Source design
        & Ridge
        & Ridge replication
        & Numerical Bayes
        & Theory \\
        \midrule
        Standalone
        & $0.243$ & $0.309$ & $0.310$ & $0.300$ \\
        Fixed $5^\circ$ pair
        & $0.362$ & $0.500$ & $0.418$ & $0.750$ \\
        Fixed $90^\circ$ pair
        & $0.740$ & $0.756$ & $0.723$ & $0.750$ \\
        Random pair
        & $0.612$ & $0.623$ & $0.576$ & $0.600$ \\
        Random trio
        & $0.772$ & $0.705$ & $0.679$ & $0.750$ \\
        Pair, $\alpha=0.1$
        & $0.304$ & $0.397$ & $0.358$ & $0.360$ \\
        Pair, $\alpha=0.75$
        & $0.774$ & $0.840$ & $0.751$ & $0.750$ \\
        Pair, $\alpha=1.5$
        & $0.707$ & $0.772$ & $0.714$ & $0.750$ \\
        \bottomrule
    \end{tabular}
\end{table*}

\paragraph{Large-Budget Training for the $5^\circ$ Pair.}
We draw $48$ new tasks with $8{,}192$ blocks and reuse them across budgets.
We minimize \eqref{eq:linear-ridge-loss} with $J=\max\{64,\lceil5(nv_1\sin^2(\frac{\phi}{2}))^{\frac{1}{4}}\rceil\}$ at $\phi=5^\circ$.
For each source, we draw the sample mean and centered Gram matrix for $\frac{n}{2}$ Gaussian inputs from their finite-sample distributions.
Conditional on the task, the omitted blocks contribute independent
Gaussian noise to each training response, with variance $\sum_{j=J+1}^{8192}\theta_j^\top\Sigma_S(j)\theta_j$ for source $S$.
We include this variance when we draw the input-response products and solve the ridge system by conjugate gradients.
We compute test MSE under $Q$ over all $8{,}192$ blocks, including the squared intercept and the test error from blocks beyond $J$.
On eight tasks at $n=10^6,10^9,10^{12}$, doubling $J$ on the same data changes mean test MSE by less than $0.06\%$ at each budget.

\Cref{fig:linear-five-degree} compares the estimated exponents for the $5^\circ$ pair over the two budget ranges.
Over $10^9\le n\le10^{12}$, the ridge estimate is $0.747$ with a $95\%$ task-bootstrap interval of $[0.742,0.752]$.
The numerical Bayes estimate is $0.742$, and the theoretical Bayes exponent is $0.750$.

\begin{figure*}[htbp]
    \centering
    \includegraphics[width=\linewidth]
    {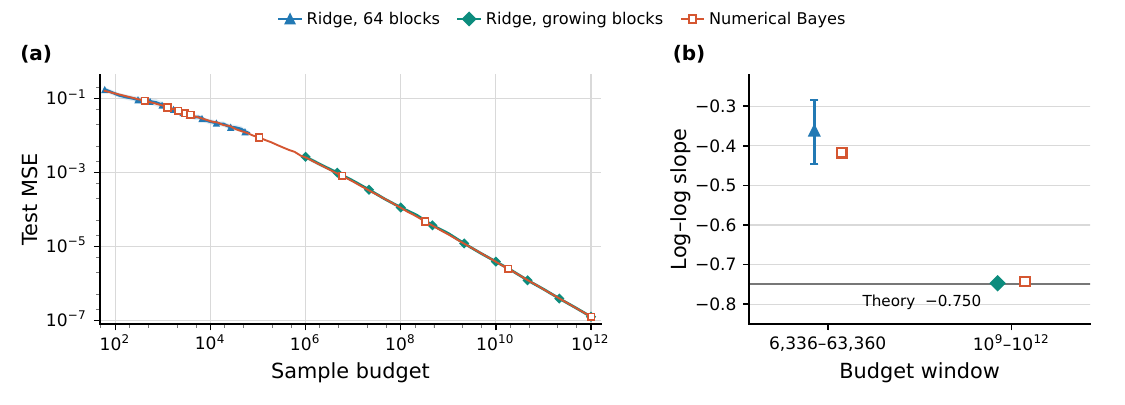}
    \caption{\textbf{Learning-Curve Transition for the $5^\circ$ Pair.}
    Panel~(a) compares ridge test MSE with the numerical Bayes risk.
    The two ridge curves show the experiment with $J=64$ and the large-budget experiment with increasing block counts.
    Shading shows pointwise $95\%$ bootstrap confidence intervals for mean test MSE.
    Panel~(b) shows the fitted slopes on log-log axes for the two budget ranges.
    Each slope equals the negative of the corresponding exponent estimate.
    Solid markers and error bars show ridge slopes with $95\%$ bootstrap confidence intervals.
    Open squares show numerical Bayes slopes.
    The horizontal line marks the theoretical slope $-0.750$.}
    \label{fig:linear-five-degree}
\end{figure*}

\subsection{Nonlinear Single-Head Transformer Training and Evaluation}
\label{app:sim-transformer}

\paragraph{Data and Training.}
We train the nonlinear single-head Transformer in \cref{sec:transformer_complementarity} on the same linear target, tasks, source designs, training samples, and test inputs as the $64$-block ridge experiment in \cref{app:sim-linear}.
We train one model per task, budget, and design, with common initial weights across designs for each task and budget.
\Cref{tab:transformer_settings} gives the architecture, AdamW updates, and weight averaging for evaluation.

\paragraph{Risk Estimation.}
We measure test MSE against the noiseless target $f_\theta$ under $N(0,Q)$ and use the task bootstrap in \cref{app:sim-linear} for pointwise $95\%$ intervals.
To compare two designs at a fixed budget, we compute their MSE difference for each task and average these paired differences in each bootstrap resample.
The $2.5$th and $97.5$th percentiles give a $95\%$ interval for the mean difference.
These finite-budget comparisons test whether source mixing changes Transformer test MSE in the direction predicted by theory.

\begin{table*}[htbp]
    \centering
    \caption{\textbf{Transformer Experiment Settings.}
    At each budget, all source designs use the same number of updates.}
    \label{tab:transformer_settings}
    \begin{tabular}{@{}p{0.28\linewidth}p{0.66\linewidth}@{}}
        \toprule
        Parameter & Setting \\
        \midrule
        Architecture
        & One attention head, token width $d=8$,
        $681$ trainable parameters \\

        Optimizer
        & AdamW, squared loss, batch size $128$,
        constant learning rate $0.002$, weight decay $0.05$ \\

        AdamW coefficients
        & $(\beta_1,\beta_2)=(0.9,0.999)$,
        $\epsilon_{\mathrm{opt}}=10^{-8}$ \\

        Update schedule $T(n)$
        & $8$ pilot tasks.
        Budget-update pairs $(n,T(n))$ are
        $(60,512)$, $(240,1024)$, $(960,4096)$,
        $(3960,8192)$, $(15{,}840,16{,}384)$,
        and $(63{,}360,16{,}384)$.
        Between these budgets we interpolate on log-log axes
        and round to the nearest multiple of $32$. \\

        Weight averaging
        & Exponential moving average every $16$ updates
        with time constant $\min(1024,\frac{t}{8})$
        at update $t$ \\
        \bottomrule
    \end{tabular}
\end{table*}

\endgroup

\endgroup

\bibliographystyle{plainnat}
\bibliography{refs}

\end{document}